\documentclass[10pt]{article} % For LaTeX2e
\usepackage[preprint]{tmlr}

\usepackage{amsmath,amsfonts,bm}

\def\eqref#1{equation~\ref{#1}}
\def\1{\bm{1}}

\DeclareMathAlphabet{\mathsfit}{\encodingdefault}{\sfdefault}{m}{sl}
\SetMathAlphabet{\mathsfit}{bold}{\encodingdefault}{\sfdefault}{bx}{n}

\usepackage[utf8]{inputenc} % allow utf-8 input
\usepackage[T1]{fontenc}    % use 8-bit T1 fonts
\usepackage{hyperref}       % hyperlinks
\usepackage{url}            % simple URL typesetting
\usepackage{booktabs}       % professional-quality tables
\usepackage{amsfonts}       % blackboard math symbols
\usepackage{nicefrac}       % compact symbols for 1/2, etc.
\usepackage{microtype}      % microtypography
\usepackage{xcolor}         % colors
\usepackage{graphicx}
\usepackage{amsmath}
\usepackage{tabularx}
\usepackage{multirow}
\usepackage{makecell}
\usepackage{pifont}
\usepackage{colortbl}
\usepackage{tabularx}
\usepackage{longtable}
\usepackage{enumitem}
\usepackage{mdframed}
\usepackage{caption}
\usepackage{wrapfig}
\usepackage[most]{tcolorbox}
\usepackage[ruled,vlined,linesnumbered]{algorithm2e}
\usepackage{float}

\usepackage{listings}
\lstdefinelanguage{json}{
    basicstyle=\ttfamily\scriptsize,
    morestring=[b]",
    stringstyle=\color{blue!70!black},
    literate=
        *{0}{{{\color{orange!80!black}0}}}{1}
         {1}{{{\color{orange!80!black}1}}}{1}
         {2}{{{\color{orange!80!black}2}}}{1}
         {3}{{{\color{orange!80!black}3}}}{1}
         {4}{{{\color{orange!80!black}4}}}{1}
         {5}{{{\color{orange!80!black}5}}}{1}
         {:}{{{\color{black}{:}}}}{1}
         {,}{{{\color{black}{,}}}}{1}
         {\{}{{{\color{black}{\{}}}}{1}
         {\}}{{{\color{black}{\}}}}}{1}
         {[}{{{\color{black}{[}}}}{1}
         {]}{{{\color{black}{]}}}}{1},
}

\newcommand{\benchmarkname}{\textsc{UrbanAgentBench }}
\newcommand{\benchmarknamenospace}{\textsc{UrbanAgentBench}}

\newcommand{\cmark}{\textcolor{green!80!black}{\ding{51}}}
\newcommand{\xmark}{\textcolor{red}{\ding{55}}}

\title{\benchmarkname: Evaluating Multimodal Agents for Real-world Urban Task Solving in Fragmented Spatial Environments}

\author{\name Tien Anh Nguyen \email tienanh28122000@gmail.com \\
      \addr Independent Researcher
      \AND
      \name Mohammed Eunus Ali \email eunus.ali@monash.edu \\
      \addr Monash University
      \AND
      \name Muhammad Aamir Cheema \email aamir.cheema@monash.edu \\
      \addr Monash University
      \AND
      \name Tanzima Hashem \email tanzimahashem@cse.buet.ac.bd \\
      \addr Bangladesh University of Engineering and Technology
      \AND
      \name Md Rizwan Parvez \email rizwan@ucla.edu \\
      \addr Hamad Bin Khalifa University}

\def\month{MM}  % Insert correct month for camera-ready version
\def\year{YYYY} % Insert correct year for camera-ready version
\def\openreview{\url{https://openreview.net/forum?id=XXXX}} % Insert correct link to OpenReview for camera-ready version

\begin{document}

\maketitle

\begin{abstract}
%We introduce UrbanAgentBench, an interactive benchmark evaluating LLM agents on spatially grounded urban tasks. While existing benchmarks follow a passive observer paradigm with static prompts, UrbanAgentBench requires agents to actively navigate fragmented information across Urban-Map-Web and Urban-Satellite domains. Agents must construct API tool chains, synthesize multimodal evidence, and resolve spatial constraints through multi-turn dialogue. Using a scalable three-phase pipeline, we curated 242 verified scenarios. Evaluation reveals two critical capability gaps. Models show moderate reliability on individual metrics but collapse under strict end-to-end evaluation, with success rates around 50\% on Urban-Map-Web. Furthermore, Urban-Satellite exposes a severe decoupling of process and outcome. Agents frequently invoke correct visual tools yet produce inaccurate perceptual results, leading to a success rate of only 20\%. This indicates a significant perceptual ceiling for current state of the art models.
Urban environments require AI agents to reason over fragmented, multimodal information sources, including maps, web data, and visual observations, under partial observability. However, existing benchmarks evaluate urban reasoning in a passive setting, where all relevant information is pre-assembled into static prompts. This masks a key limitation: real-world deployment demands active information seeking, multi-step tool use, and interactive clarification. We introduce \benchmarknamenospace, a novel interactive benchmark for evaluating agentic reasoning in urban environments. \benchmarkname embeds models in a simulated multimodal ecosystem where they must iteratively retrieve missing information, engage in multi-turn clarification, and construct cross-domain API tool chains to achieve verifiable spatial goals. The benchmark consists of 242 verified long-horizon scenarios across \emph{Urban-Map-Web} and \emph{Urban-Satellite}, constructed via a hybrid pipeline combining expert annotation, LLM-driven synthesis, and multi-stage verification to ensure spatial validity and execution feasibility. Evaluating eight state-of-the-art LLMs and VLMs reveals a significant gap between reasoning and agency. In \emph{Urban-Map-Web} tasks, performance degrades from moderate component accuracy to 50\% end-to-end success due to compounding errors. In \emph{Urban-Satellite} tasks, models frequently fail at perceptual grounding despite correct tool usage, resulting in only 35\% success. \benchmarkname reveals systematic failures in interactive spatial reasoning for agentic urban AI.
\end{abstract}

% Purpose: Set the context. Highlight the gap in current benchmarks (they lack dynamic, multi-step, tool-augmented urban reasoning). Introduce UrbanConvBench, state our core methodology (deterministic evaluation), and list 3-4 key contributions.
\section{Introduction}
\label{sec:intro}

The urban environment requires reasoning across space, time, and fragmented information sources~\cite{li2025urban, zheng2025urban}. Unlike well-structured digital domains such as code repositories or web navigation, navigating cityscapes fundamentally requires synthesising heterogeneous data modalities: rigid topological map structures, unstructured web-based metadata, and rich visual semantics from imagery. With rapid advances in Large Language Models (LLMs) and Vision-Language Models (VLMs), there is growing anticipation for intelligent "Urban Agents" \cite{hasan2026mapagent, zhu2025plangpt, zhao2025cityeqa, feng2025urbanllava, feng2025citygpt}. Ideally, these next-generation assistants should transcend simple instruction following, evolving into autonomous systems capable of grounding human requests within fragmented, multimodal urban contexts.

Despite recent benchmarks evaluating foundational spatial reasoning in large language models -- from map-based geo-spatial reasoning~\cite{dihan2025mapeval} to spatio-temporal analysis~\cite{li2025stbench} and domain-specific urban tasks such as scene perception~\cite{zhou2025urbench} and question answering~\cite{feng2025citybench} -- a critical gap remains in how these assessments are formulated. Current methodologies operate under a passive observer paradigm. All necessary facts are pre-compiled into a static prompt context, meaning models are never required to actively seek out missing information or decide what to retrieve under partial observability. This creates an illusion of capability: models achieve high scores by parsing and reasoning over pre-assembled facts, not by performing the sequential, tool-mediated decision-making that real-world urban deployment demands, where information is never fully available upfront.

In real-world deployment, agents must iteratively acquire information from distributed sources. This requires identifying missing knowledge, formulating retrieval strategies, and executing multi-step tool interactions. Errors propagate and compound. For example, a hallucinated \texttt{place\_id} supplied to a routing API may produce an invalid polyline, silently corrupting all subsequent spatial reasoning grounded on that output.

% Paragraph 3: The Reality (Defining true agentic behavior and the evaluation bottleneck)
Consider a commuter asking an agent to find a highly rated cafe directly along a driving route while fitting a tight lunch window. Resolving this requires more than a single search. The agent must first engage in multi-turn dialogue to clarify under specified constraints, such as the exact route or time buffer. It then executes cross-domain tool chains by querying Map APIs for route geometry and candidate locations, alongside Web tools for current ratings and operating hours, jointly reasoning over these signals to identify a feasible stop that satisfies both spatial and temporal constraints. Without the ability to actively clarify and verify, agents frequently hallucinate spatial answers or provide logically inconsistent recommendations~\cite{wu2025collabllm}. Evaluating such multi-step trajectories introduces a severe bottleneck. While recent general domain benchmarks have pioneered interactive evaluations~\cite{yao2025tau, barres2025tau, shao2026collaborative}, extending them to the urban domain introduces distinct challenges: (1) conversational drift from unverified spatial states, (2) compounding errors from hallucinated geographic parameters, (3) the need for deterministic reproducibility across heterogeneous sources, and (4) fusion of visual, topological, and unstructured data, a requirement absent from standard database-driven benchmarks.

% Paragraph 4: The Solution (Introducing UrbanAgentBench)
To bridge this gap, we introduce \benchmarknamenospace, a novel interactive, multi-turn benchmark specifically engineered to evaluate the agentic capabilities of LLMs and VLMs in complex urban scenarios. Moving beyond passive QA, \benchmarkname embeds models within a simulated urban ecosystem where they must actively retrieve context and interact with a trajectory-driven user simulator to achieve verifiable spatial goals.

Our main contributions are summarized as follows:

\begin{itemize}

    \item We introduce \benchmarknamenospace, a novel interactive multi-turn benchmark for evaluating the agentic capabilities of LLM agents in complex urban spatial reasoning. Unlike existing static urban benchmarks, \benchmarkname places agents within a heterogeneous and fragmented information environment, requiring them to construct cross-domain API tool chains that ground natural-language constraints into spatially valid actions while engaging in clarification dialogue when user intent is underspecified.

    \item We develop a scalable hybrid curation pipeline to construct \textbf{242 verified scenarios} spanning the Urban-Map-Web (130) and Urban-Satellite (112) domains. Combining expert-authored seeds with LLM-driven synthesis and a three-stage verification pipeline: static grounding, semantic diversity filtering, and dynamic oracle execution, we ensure high-fidelity tasks that eliminate spatial hallucinations and infeasible scenarios.

    \item We evaluate eight state-of-the-art LLMs and VLMs and identify two major capability gaps. In Urban-Map-Web, models exhibit stochastic inconsistency: moderate component-level reliability fails to translate into robust end-to-end success, which remains near 50\%. In Urban-Satellite, we observe a sharp disconnect between process and outcome: although agents correctly invoke visual tools, they frequently fail at perceptual grounding, resulting in success rates of only 35\%. Through fine-grained error analysis and targeted ablations, we identify dominant failure modes and validate domain-specific mitigation strategies.

\end{itemize}

% Purpose: Briefly review literature on (1) Tool-Augmented LLM/VLM Agents, (2) Conversational & Interactive Benchmarks (like WebArena, Tau-bench), and (3) AI in Urban Computing/Spatial Reasoning. Differentiate our work from them.
\section{Related Work}

\begin{table*}[htbp]
\vspace{-8pt}
    \centering
    \caption{Comparison of \benchmarkname with existing urban domain benchmarks.}
    \label{tab:urban_benchmark_comparison}
    \resizebox{\textwidth}{!}{%
    \begin{tabular}{@{} l c c c c c c c c c @{}}
        \toprule
        \multirow{2}{*}{\textbf{Benchmark}} & \multicolumn{2}{c}{\textbf{Context \& Modality}} & \multicolumn{2}{c}{\textbf{Evaluation Scope}} & \multicolumn{2}{c}{\textbf{Agentic Paradigm}} & \multicolumn{3}{c}{\textbf{Urban Task Coverage}} \\
        \cmidrule(lr){2-3} \cmidrule(lr){4-5} \cmidrule(lr){6-7} \cmidrule(l){8-10}
        & \textbf{Visual} & \textbf{Textual} & \textbf{Outcome} & \textbf{Process} & \textbf{Env. Interaction} & \textbf{Multi-turn} & \textbf{Spatio-Temporal} & \textbf{Geo-Visual} & \textbf{Service Action} \\
        \midrule
        MapEval \cite{dihan2025mapeval}       & \cmark & \cmark & \cmark & \xmark & \cmark & \xmark & \cmark & \cmark & \xmark \\
        UrBench \cite{zhou2025urbench}        & \cmark & \xmark & \cmark & \xmark & \xmark & \xmark & \xmark & \cmark & \xmark \\
        USTBench \cite{lai2026ustbench}       & \xmark & \cmark & \cmark & \cmark & \xmark & \xmark & \cmark & \xmark & \xmark \\
        STBench \cite{li2025stbench}          & \xmark & \cmark & \cmark & \xmark & \xmark & \xmark & \cmark & \xmark & \xmark \\
        UrbanFeel \cite{he2026urbanfeela}     & \cmark & \xmark & \cmark & \xmark & \xmark & \xmark & \xmark & \cmark & \xmark \\
        CityBench \cite{feng2025citybench}    & \cmark & \cmark & \cmark & \xmark & \xmark & \xmark & \cmark & \cmark & \xmark \\
        \midrule
        \rowcolor{gray!15}
        \textbf{\benchmarkname (Ours)} & \textbf{\cmark} & \textbf{\cmark} & \textbf{\cmark} & \textbf{\cmark} & \textbf{\cmark} & \textbf{\cmark} & \textbf{\cmark} & \textbf{\cmark} & \textbf{\cmark} \\
        \bottomrule
    \end{tabular}%
    }
\vspace{-8pt}
\end{table*}

\textbf{Static Spatial and Urban Benchmarks.} Recent advancements have introduced comprehensive benchmarks evaluating foundation models on different urban tasks. A significant body of work focuses on testing spatial reasoning through massive textual and structured datasets, such as STBench \cite{li2025stbench} and CityBench \cite{feng2025citybench}. To encompass the visual nature of cityscapes, multimodal benchmarks like UrBench \cite{zhou2025urbench} and UrbanFeel \cite{he2026urbanfeela} require models to integrate cross-view imagery for scene perception. Furthermore, frameworks like MapEval \cite{dihan2025mapeval} and USTBench \cite{lai2026ustbench} assess spatial planning utilizing pre-compiled structured data formatted as API outputs or state logs.

As shown in Table~\ref{tab:urban_benchmark_comparison}, we compare \benchmarkname against existing benchmarks across four dimensions. \textbf{Context \& Modality} captures whether a benchmark requires visual and/or textual inputs to resolve tasks, as urban reasoning inherently demands both modalities. \textbf{Evaluation Scope} distinguishes outcome-only assessment from process-level evaluation, where the latter examines the quality of the agent's reasoning trajectory rather than solely its final response. \textbf{Agentic Paradigm} differentiates static settings from those requiring active environment interaction and multi-turn dialogue, reflecting real-world deployment complexity. \textbf{Urban Task Coverage} examines whether a benchmark spans spatio-temporal reasoning, geo-visual perception, and transactional service actions; none of the existing benchmarks support all three. \benchmarkname covers all three dimensions, enabling evaluation of agentic urban workflows beyond static question answering.

% Tool-Augmented and Interactive Agents subsection
\textbf{Tool-Augmented and Interactive Frameworks.} To move beyond static reading comprehension, the community has increasingly focused on interactive evaluations. Frameworks such as WebArena \cite{zhou2024webarena} and WorkArena \cite{drouin2024workarena} pioneered the assessment of autonomous tool execution in web environments. Building upon this, $\tau$-bench \cite{yao2025tau} and $\tau^2$-bench \cite{barres2025tau} unified tool-use and multi-turn dialogue within booking (e.g., retail and airline) and telecom domains. Subsequent extensions like IntellAgent \cite{levi2025intellagent}, UserBench \cite{qian2025userbench}, and Co-Gym \cite{shao2026collaborative} further refined these paradigms by explicitly testing structured policy execution and workflow planning.

While these interactive frameworks have significantly advanced agentic evaluation, applying general-domain methods to urban scenarios introduces distinct challenges. Standard interactive benchmarks often rely on database-driven logic and are typically limited to unimodal inputs or text APIs. Conversely, urban decision-making requires fusion of visual, topological, and unstructured data. \benchmarkname addresses these requirements by providing a multimodal, tool-augmented environment that necessitates cross-domain information synthesis to resolve complex spatial constraints.

% Purpose: Formally define the task structure. Describe the two domains (Urban-Satellite for visual/spatial perception, Urban-Map-Web for temporal/navigational reasoning) and outline the available Tool Space (READ/WRITE/VLM actions).
\section{The \benchmarkname Framework}
\label{sec:framework}

\begin{figure*}[htbp]
\vspace{-8pt}
\centerline{\includegraphics[width=0.9\textwidth]{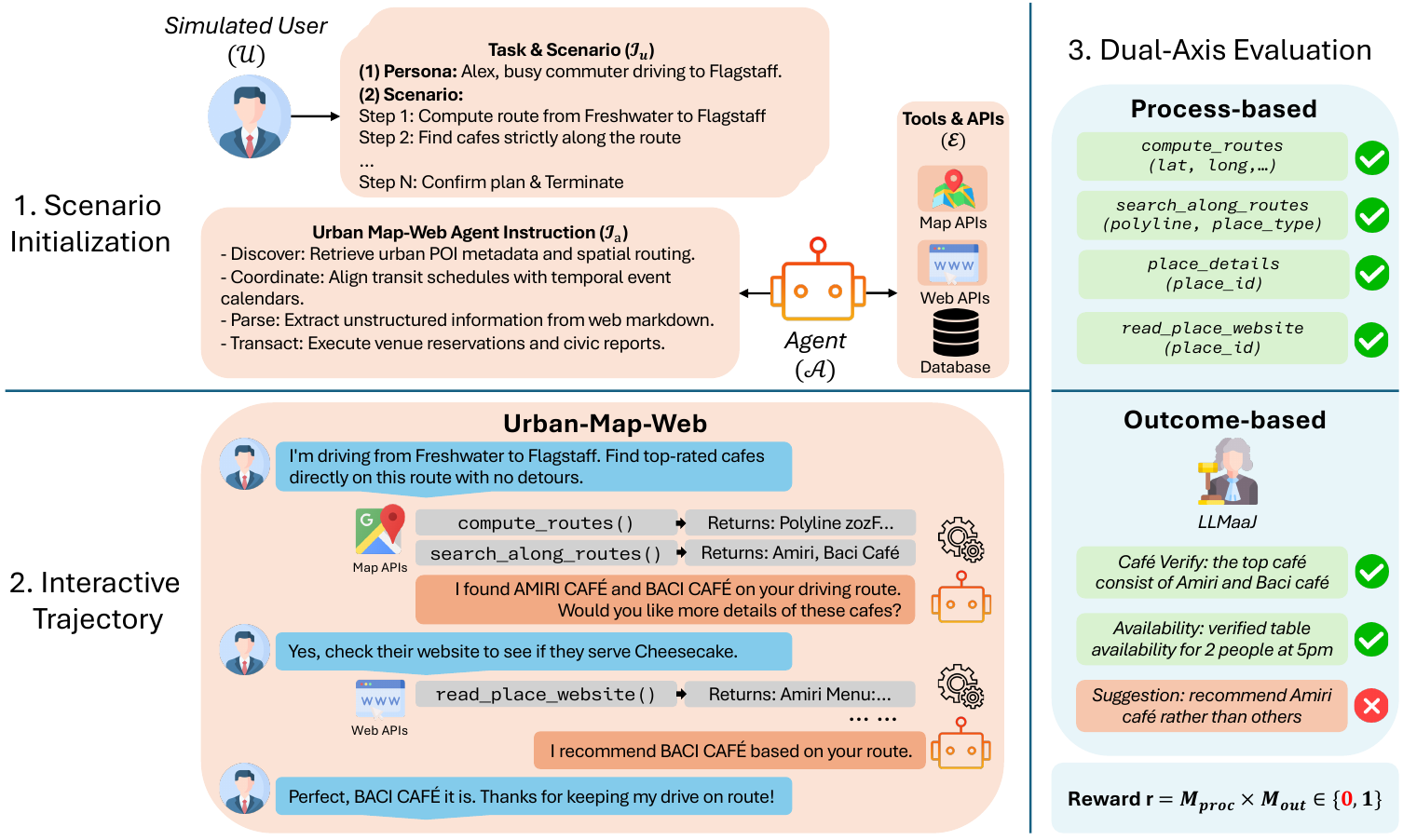}}
\caption{The overall evaluation pipeline of \benchmarknamenospace. The framework consists of three components: (1) Scenario Initialization sets up the simulated user and agent instructions; (2) Interactive Trajectory captures multi-turn, cross-domain tool invocations; (3) Dual-Axis Evaluation measures both process-based accuracy (correct tool execution) and outcome-based accuracy (using LLM-as-a-Judge (LLMaaJ) against grounded assertions). The example shown is from the Urban-Map-Web domain.}
\label{fig:framework}
\vspace{-8pt}
\end{figure*}

\benchmarkname is a multi-turn, interactive testbed where agents reason through spatial, temporal, and unstructured data constraints via cross-domain API retrievals, fundamentally different from existing static urban datasets. As illustrated in Figure~\ref{fig:framework}, an evaluation episode unfolds across three stages: (1) Scenario Initialization, (2) Interactive Trajectory, and (3) Dual-Axis Evaluation. The remainder of this section formally defines the underlying components that govern these stages: the interaction protocol (§\ref{subsec:task_formulation}), the multimodal domains and action spaces (§\ref{subsec:domains_actions}), and the evaluation criteria and metrics (§\ref{subsec:evaluation}).

\subsection{Task Formulation \& Interaction Protocol}
\label{subsec:task_formulation}

We model the multi-turn interaction as a Partially Observable Markov Decision Process (POMDP) for conversational tool-use. Our benchmark comprises a predefined pool of scenarios $\mathcal{C}$, where each scenario $c \in \mathcal{C}$ defines the initial conditions via task instructions $\mathcal{I}_u$ for the user simulator, encompassing persona, goal, and conditional logic. A sampled session is modeled by the tuple $\langle \mathcal{U}, \mathcal{A}, \mathcal{E}, \mathcal{I} \rangle$ (full notation in ~\ref{sec:appendix:notation}), comprising a \textbf{User} ($\mathcal{U}$) simulator driving the conversation with spatiotemporal constraints (e.g., Alex, a commuter needing a cafe directly on a driving route); an \textbf{Agent} ($\mathcal{A}$) resolving urban tasks via multi-turn interaction; a fragmented \textbf{Environment} ($\mathcal{E}$) of spatial mapping interfaces, unstructured web endpoints, and visual APIs; and \textbf{Instructions} ($\mathcal{I}$) comprising $\mathcal{I}_u$ (persona, goal, step-by-step logic) for $\mathcal{U}$ and $\mathcal{I}_a$ (domain instructions and API specifications) for $\mathcal{A}$.

The agent's action space is partitioned into $\mathcal{A}_{chat}$ (natural language responses) and $\mathcal{A}_{tool}$ (structured API calls). Because $\mathcal{E}$ is only partially observable, $\mathcal{A}$ maintains history $\mathcal{H}_t = [u_1, a_1, o_1, \dots, u_t]$ as spatial working memory, where $u_i$, $a_i$, and $o_i$ denote the user utterance, agent action, and environment observation at turn $i$ respectively. At each turn, given $\mathcal{H}_t$, the agent predicts $a_t \in \mathcal{A}_{chat} \cup \mathcal{A}_{tool}$, either a natural language response or a structured function call $f(x)$ against $\mathcal{E}$, which returns observation $o_t$ updating $s_{t+1} = s_t \cup o_t$. Terminal transactional tools are invoked only at the conclusion of the reasoning chain. The session terminates when $\mathcal{U}$ confirms the overarching goal is fulfilled or when the agent exhausts its action budget.

\subsection{Multimodal Domains and Action Space}
\label{subsec:domains_actions}

The environment $\mathcal{E}$ encapsulates two distinct urban domains, each with a partitioned tool-augmented action space $\mathcal{A}_{tool}$ aligned to its specific modalities. Detailed tool schemas are provided in ~\ref{app:construction}.

\textbf{Urban-Map-Web} ($\mathcal{S}_{map}$) is a composite of spatial mapping interfaces, unstructured web endpoints, and structured urban registries. The agent interacts via \textit{Map \& Web APIs} for information retrieval (e.g., \texttt{nearby\_search()}, \texttt{read\_place\_website()} to resolve location queries, compute en-route logistics, and extract web content), and \textit{Transactional APIs} as terminal actions that formally commit the agent's synthesized findings (e.g., confirming a route or submitting a civic report).

\textbf{Urban-Satellite} ($\mathcal{S}_{sat}$) provides top-down static visual context, requiring VLMs to ground abstract constraints (e.g., \textit{``Find a highly dense area with sufficient green coverage''}) into visual verification. The action space comprises \textit{Satellite APIs} for fetching raw tiles, \textit{Visual APIs} that convert pixel observations into structured analytics (classifying land-use types or detecting infrastructure), and \textit{Reporting APIs} as terminal actions to assert urban assessments to the planning database.

\subsection{Evaluation Criteria and Unified Metrics}
\label{subsec:evaluation}

Evaluating autonomous agents in dynamic, multi-turn information spaces requires 
moving beyond static metrics like text-similarity. An agent might hallucinate a 
correct final answer without invoking the necessary tools, or conversely, execute 
the tools perfectly but fail to synthesize the result. \benchmarkname addresses 
this with a binary episode reward $r \in \{0,1\}$ combining two strict criteria: 
\textbf{Process-Based Accuracy} ($\mathcal{M}_{proc}$), which verifies that the 
agent correctly invokes \emph{all} mandatory tools $\mathcal{A}^*_{req}$ with 
valid parameters and refrains from premature terminal actions; and 
\textbf{Outcome-Based Accuracy} ($\mathcal{M}_{out}$), where an LLMaaJ verifies 
each grounded outcome assertion $\mathcal{O}^*$ against the full conversation 
history $\mathcal{H}_T$, without brittle string matching. An episode succeeds only 
when both are jointly satisfied: $r = \mathcal{M}_{proc}(\tau, \mathcal{A}^*_{req}) 
\times \mathcal{M}_{out}(\mathcal{H}_T, \mathcal{O}^*)$. To measure whether an 
agent reliably solves a scenario across independent runs, we report 
pass\^{}k~\cite{yao2025tau}, the probability that all $k$ trials succeed ($r=1$), 
as our primary reliability metric, and $AvgStep_{succ}$, the average number of 
actions taken in successful episodes, as an efficiency signal.

% Purpose: Explain HOW the benchmark was built. Detail the real-world data crawling (Google Maps, Jina) mixed with simulated states. Explain the deterministic design (e.g., MD5 hashing for IDs). Finally, define the evaluation metrics (Action Matching, State Matching, NL Assertions).
\section{Urban Scenario Generation}
\label{sec:dataset_construction}

\begin{figure*}[htbp]
\vspace{-8pt}
    \centering
    \begin{minipage}[t]{0.49\textwidth}
        \vspace{0pt}
        \centering
        \includegraphics[width=\textwidth]{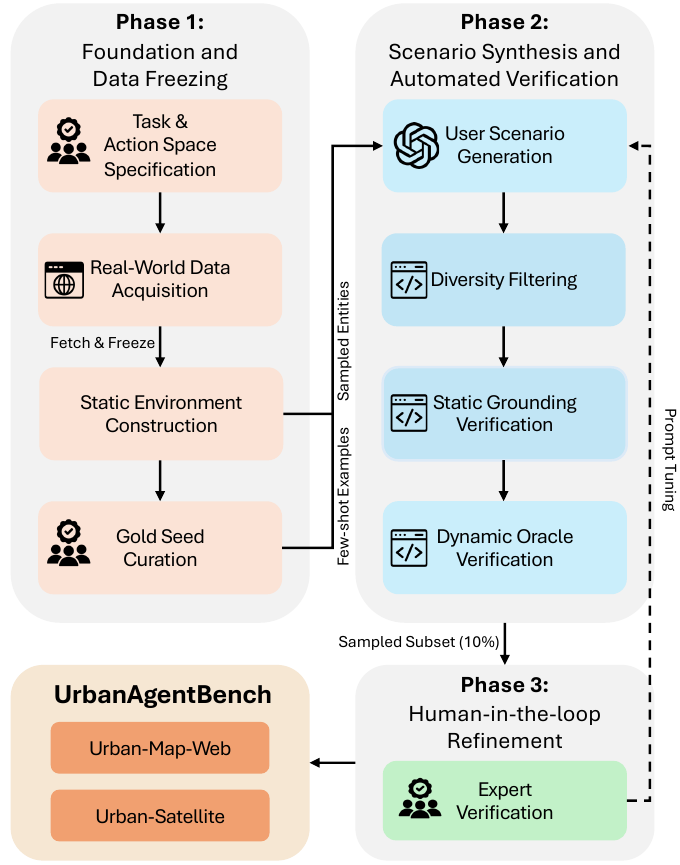}
        \captionof{figure}{Dataset Construction Workflow.}
        \label{fig:pipeline}
    \end{minipage}
    \hfill
    \begin{minipage}[t]{0.45\textwidth}
        \vspace{0pt}
        \centering
        \captionof{table}{Task taxonomy and scenario distribution in \benchmarknamenospace.}
        \label{tab:unified_task_taxonomy}
        \scriptsize
        \setlength{\tabcolsep}{3pt}
        \begin{tabular}{@{}llp{2.2cm}c@{}}
            \toprule
            \textbf{Domain} & \textbf{Cat.} & \textbf{Task} & \textbf{N} \\
            \midrule
            \multirow{8}{*}{Map-Web}
            & \multirow{2}{*}{Spatial}
            & Place Discovery & 17 \\
            \cmidrule{3-4}
            & & Contextual Filtering & 16 \\
            \cmidrule{2-4}
            & \multirow{3}{*}{Spatio-Temp.}
            & En-Route Logistics & 16 \\
            \cmidrule{3-4}
            & & Transit Planning & 16 \\
            \cmidrule{3-4}
            & & Event Coordination & 17 \\
            \cmidrule{2-4}
            & \multirow{3}{*}{Transact.}
            & Civic Issue Reporting & 16 \\
            \cmidrule{3-4}
            & & Web Eval \& Reservation & 17 \\
            \cmidrule{3-4}
            & & Itinerary Synthesis & 15 \\
            \cmidrule{2-4}
            & \multicolumn{2}{l}{\textbf{Total}} & \textbf{130} \\
            \midrule
            \multirow{6}{*}{Satellite}
            & Spatial Density
            & Density Comparison & 19 \\
            \cmidrule{2-4}
            & Land Use
            & Land Use Verification & 18 \\
            \cmidrule{2-4}
            & Infrastructure
            & Infrast. Detection & 19 \\
            \cmidrule{2-4}
            & \multirow{2}{*}{Site Eval.}
            & Suitability & 19 \\
            \cmidrule{3-4}
            & & Encroachment & 18 \\
            \cmidrule{2-4}
            & Urban Profiling
            & Urban Profile & 19 \\
            \cmidrule{2-4}
            & \multicolumn{2}{l}{\textbf{Total}} & \textbf{112} \\
            \bottomrule
        \end{tabular}
    \end{minipage}
% \vspace{-8pt}
\end{figure*}

To ensure realistic yet deterministically reproducible evaluation, we propose a three-phase data construction pipeline (Figure~\ref{fig:pipeline}). (1) \textbf{Foundation and Data Freezing} builds a static offline environment from open data sources and curates Gold Seeds, example scenarios adapted from human-authored requests. (2) \textbf{Scenario Synthesis and Automated Verification} prompts an LLM with these seeds to generate diverse scenarios at scale, followed by three-stage filtering: static grounding to eliminate hallucinated entities, semantic diversity filtering to prevent task saturation, and dynamic oracle execution to discard infeasible tasks. (3) \textbf{Human-in-the-Loop Refinement} has annotators verify a sampled subset for conversational naturalness and semantic meaningfulness, and their feedback iteratively refines the generation prompts. Table~\ref{tab:unified_task_taxonomy} presents the resulting task taxonomy and scenario distribution. Full details are provided in Appendix~\ref{app:construction}.

\paragraph{Realistic Scenarios from Human-Authored Seeds.}
Scenario realism rests on the Gold Seeds, which anchor generation in how people actually phrase urban requests. We curate 25 seeds across both domains, adapted from human-authored or human-annotated requests in public datasets. For Urban-Map-Web, seeds come from task-oriented dialogue and planning datasets~\cite{budzianowski2018multiwoz,rastogi2020towards,xie2024travelplanner}, which cover place search, booking, event lookup, and multi-constraint trip requests written by people. For Urban-Satellite, seeds come from remote sensing question answering datasets built for urban analysis~\cite{lobry2020rsvqa,wang2024earthvqa}, which cover presence, counting, comparison, and planning-oriented judgments over aerial imagery. We record the source of every seed and adapt it to entities in the frozen environment, since the original requests refer to places and images outside our data. An annotator then verifies that each adapted seed runs end to end. Conditioned on these seeds, the LLM generates new scenarios whose personas, constraint structure, and phrasing follow human requests rather than the model's own priors.

\begin{wraptable}{r}{0.48\textwidth}
    % \vspace{-10pt}
    \centering
    \caption{Data Attrition Pipeline.}
    \label{tab:data_attrition}
    \scriptsize
    \setlength{\tabcolsep}{3pt}
    \begin{tabular}{l cc cc}
        \toprule
        \textbf{Filtering Stage} & \multicolumn{2}{c}{\textbf{Map-Web}} & \multicolumn{2}{c}{\textbf{Satellite}} \\
        \cmidrule(lr){2-3} \cmidrule(lr){4-5}
        & \textit{Count} & \textit{Drop} & \textit{Count} & \textit{Drop} \\
        \midrule
        1. Initial Synthesis   & 350 & -      & 200 & - \\
        2. Static Grounding    & 315 & 10.0\% & 190 & 5.0\% \\
        3. Semantic Diversity  & 200 & 36.5\% & 152 & 20.0\% \\
        4. Oracle Verification & \textbf{130} & \textbf{35.0\%} & \textbf{112} & \textbf{26.3\%} \\
        \bottomrule
    \end{tabular}
    % \vspace{-5pt}
\end{wraptable}

\begin{wrapfigure}{r}{0.48\textwidth}
    \centering
    \vspace{-10pt}
    \includegraphics[width=0.48\textwidth]{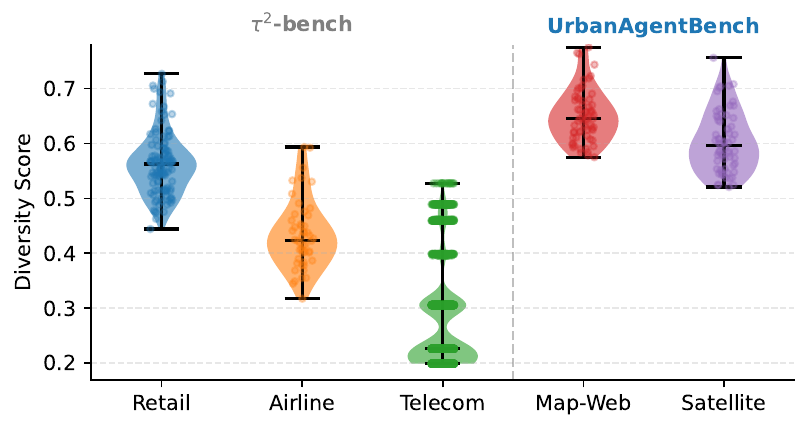}
    \caption{Scenario diversity comparison: \benchmarkname vs $\tau^2$-bench~\cite{barres2025tau} domains.}
    \label{fig:diversity}
    \vspace{-10pt}
\end{wrapfigure}

\paragraph{Why Synthetic Generation?}
We generate scenarios from the Gold Seeds instead of hand-authoring all of them, for three reasons. First, cost and correctness. Writing and verifying one scenario by hand took annotators 45--60 minutes on average, since a route or venue combination that looks reasonable can still be infeasible once executed. Hand-authoring all 242 scenarios would take roughly 180--240 annotator hours, and hand-written multi-step scenarios are often underspecified or admit several valid solutions. Our pipeline instead applies the same oracle verification to every scenario. Second, diversity. Manual authoring tends to cluster around familiar request patterns, whereas our pipeline cycles 11 variation axes per task and reaches higher pairwise diversity than the $\tau$-bench domains (Figure~\ref{fig:diversity}). Third, extensibility. A small set of realistic seeds expands across task categories, cities, and personas, and adding a new city only requires re-running the pipeline on its frozen environment. The seeds thus provide realism, while synthesis provides coverage, executability checks, and a path to extend the benchmark.

\paragraph{Verification and Attrition.}
Table~\ref{tab:data_attrition} summarizes the cumulative effect of each filtering stage. Dynamic Oracle Verification proves to be the most rigorous bottleneck, discarding 35.0\% and 26.3\% of candidates in Urban-Map-Web and Urban-Satellite, respectively, substantially more than earlier structural filters. The LLM drafts each scenario and its expected answer without executing any tool, so a draft can be wrong, and the oracle agent confirms it by executing the scenario with privileged access to the expected answer. This disparity reflects a fundamental challenge in LLM-generated spatial scenarios. Entity hallucinations are caught early by static grounding checks, but logical infeasibility (where all entities exist yet their combination yields an unsolvable task) can only be detected through dynamic execution. The final benchmark comprises \textbf{130} Urban-Map-Web and \textbf{112} Urban-Satellite scenarios.

\paragraph{Scenario Diversity.}
We measure the mean pairwise diversity score of each scenario against all others in the same domain, using \texttt{jina-embeddings-v3}~\cite{sturua2024jinaembeddingsv3multilingualembeddingstask} to encode scenario personas and task instructions. As shown in Figure~\ref{fig:diversity}, \benchmarkname achieves higher diversity scores (Urban-Map-Web: median 0.64, Urban-Satellite: median 0.60) than all $\tau$-bench domains (Retail: 0.56, Airline: 0.43, Telecom: 0.30). The notably low diversity of the Telecom domain reflects its different construction methodology. $\tau^2$-bench Telecom~\cite{barres2025tau} relies on a compositional algorithm that manipulates environment state while providing only generic symptom-level instructions, trading linguistic diversity for environment-state coverage.

\section{Experiments}

\subsection{Experimental Setup}
\textbf{Models.}
We evaluate eight models spanning closed- and open-weights families, as detailed in Tables~\ref{tab:main_results}. All agents are deployed via the OpenRouter API \cite{openrouter} in standard function-calling mode. For models with optional extended-thinking modes, we retain default API settings to reflect realistic deployment conditions.

\textbf{Evaluation Protocol.}
Each scenario is evaluated over $N=3$ independent trials to compute pass\^{}k ($k \in \{1, 3\}$), balancing reliable trend estimation with computational tractability across 8 models and 242 scenarios. Specifically, pass\^{}1 reports the mean success rate across all trials, while pass\^{}3 measures strict consistency across all three runs. The decoding temperature for all models is set to $0.0$ to ensure deterministic execution. Sessions are limited to a maximum of 50 agent actions to prevent rambling behavior. The user simulator and LLMaaJ are both powered by GPT-5.4~\cite{openai2026gpt54}, with the latter independently assessing each outcome assertion in $\mathcal{O}^*$ against $\mathcal{H}_T$.

\textbf{Urban-Satellite Dual-Role Design.}
For the Urban-Satellite domain, the evaluated model serves a dual role: as the orchestrating agent and as the VLM backbone powering all visual perception tools (e.g., \texttt{classify\_land\_use}, \texttt{detect\_infrastructure}).

\subsection{Main Results}
\subsubsection{Urban-Map-Web Performance}
Table~\ref{tab:main_results} presents results on the Urban-Map-Web domain. Three key findings emerge.

\textbf{The Reliability Gap.}
Closed-weight models achieve Process Accuracy of 47--61\% and Outcome Accuracy of 43--56\%, yet pass\^{}1 drops to 34--49\%, since joint success requires \textit{both} axes to pass simultaneously within a single episode. The best model, Claude~4.6~Sonnet, achieves only pass\^{}1 = 49.5\% and pass\^{}3 = 34.0\%, directly validating pass\^{}k over per-axis accuracy as the primary reliability metric.

\textbf{Closed- vs.\ Open-Weights Models.}
All top-3 pass\^{}1 scores belong to closed-weights models (Claude: 49.5\%, GPT-5.4: 45.7\%, Gemini~3.1~Pro: 43.0\%). Open-weights models trail on Process Accuracy (42.6\%--51.9\%), with the weakest tool-chain execution among all evaluated models. GLM-5 reaches 51.9\% Process and 42.5\% Outcome Accuracy, approaching proprietary models on individual axes, yet trails on pass\^{}1 (34.3\%), indicating residual stochastic inconsistency under strict joint evaluation.

\textbf{Efficiency Does Not Correlate with Reliability.}
DeepSeek-V3.2 is the sharpest outlier: highest execution overhead (25.13 steps) yet lowest reliability (pass\^{}1 = 28.6\%) and Process Accuracy (42.6\%), indicative of rambling behavior without convergent spatial reasoning. Conversely, Gemini~3~Flash achieves competitive reliability (pass\^{}1 = 34.7\%) at the lowest cost (17.50 steps), confirming efficiency and reliability are not mutually exclusive.

\begin{table*}[t]
\vspace{-8pt}
    \centering
    \caption{Main results of \benchmarkname on Urban-Map-Web and Urban-Satellite 
    domains. Best and second-best results are \textbf{bolded} and \underline{underlined}, 
    respectively.}
    \label{tab:main_results}
    \resizebox{\textwidth}{!}{
    \begin{tabular}{l ccccc}
        \toprule
        \textbf{Model} & \textbf{Avg. Steps ($\downarrow$)} & \textbf{Process Acc. ($\uparrow$)} & \textbf{Outcome Acc. ($\uparrow$)} & \textbf{pass\^{}1 ($\uparrow$)} & \textbf{pass\^{}3 ($\uparrow$)} \\
        \midrule
        \rowcolor{gray!15} \multicolumn{6}{l}{\textbf{Urban-Map-Web}} \\
        \midrule
        \multicolumn{6}{l}{\textit{Closed-Weights Models}} \\
        Claude Sonnet 4.6 \cite{claude2026sonnet}      & 17.89             & \textbf{61.2}     & \textbf{56.1}     & \textbf{49.5}    & \textbf{34.0} \\
        GPT-5.4 \cite{openai2026gpt54}                 & 18.00             & 57.7              & \underline{52.7}  & \underline{45.7}  & \underline{29.7} \\
        Gemini 3.1 Pro \cite{gemini2026pro}            & \underline{17.52} & \underline{58.0}  & 46.3              & 43.0              & 28.3 \\
        GPT-5.4-mini \cite{openai2026gpt54mini}        & 17.82             & 47.6              & 43.7              & 35.5              & 22.5 \\
        Gemini 3 Flash \cite{gemini2025flash}          & \textbf{17.50}    & 51.4              & 43.7              & 34.7              & 21.6 \\
        \midrule
        \multicolumn{6}{l}{\textit{Open-Weights Models}} \\
        GLM-5 \cite{glm5team2026glm5vibecodingagentic} & 20.55             & 51.9              & 42.5              & 34.3              & 21.9 \\
        Qwen-3.5-397B-A17B \cite{qwen3.5}             & 17.96             & 46.7              & 39.4              & 31.4              & 20.2 \\
        DeepSeek-V3.2 \cite{liu2025deepseek}           & 25.13             & 42.6              & 36.8              & 28.6              & 16.3 \\
        \midrule
        \rowcolor{gray!15} \multicolumn{6}{l}{\textbf{Urban-Satellite}} \\
        \midrule
        \multicolumn{6}{l}{\textit{Closed-Weights Models}} \\
        Gemini 3.1 Pro \cite{gemini2026pro}            & 12.05             & \textbf{85.2}     & \textbf{37.6}     & \textbf{35.1}     & \textbf{23.5} \\
        GPT-5.4-mini \cite{openai2026gpt54mini}        & 11.84             & 83.8              & 30.8              & \underline{30.1}  & \underline{20.2} \\
        Gemini 3 Flash \cite{gemini2025flash}          & 11.33             & 79.4              & \underline{31.2}  & 29.4              & 19.1 \\
        GPT-5.4 \cite{openai2026gpt54}                 & 11.56             & 80.1              & 28.5              & 26.8              & 17.5 \\
        Claude Sonnet 4.6 \cite{claude2026sonnet}      & \underline{10.65} & \underline{84.9}  & 24.3              & 22.5              & 13.9 \\
        \midrule
        \multicolumn{6}{l}{\textit{Open-Weights Models}} \\
        Qwen-3.5-397B-A17B \cite{qwen3.5}             & 12.11             & 79.2              & 26.9              & 23.2              & 14.1 \\
        GLM-4.5V \cite{vteam2025glm45vglm41vthinkingversatilemultimodal} & \textbf{10.60} & 77.6         & 24.1              & 21.4              & 12.8 \\
        \bottomrule
    \end{tabular}
    }
\vspace{-8pt}
\end{table*}

\subsubsection{Urban-Satellite Performance}
Table~\ref{tab:main_results} reveals a markedly different profile from Urban-Map-Web.

\textbf{Extreme Process--Outcome Decoupling.}
All models achieve high Process Accuracy (77.6\%--85.2\%), yet Outcome Accuracy collapses to just 24.1\%--37.6\%, a gap of up to 61 percentage points. Models correctly learn when to invoke visual perception tools, yet the perceptual outputs themselves are frequently incorrect, propagating errors into the final assessment regardless of tool-chain correctness. Gemini~3.1~Pro leads on all metrics (Process: 85.2\%, Outcome: 37.6\%, pass\^{}1: 35.1\%), yet even this best result confirms satellite visual perception remains a fundamental bottleneck for current frontier models.

\textbf{Universally Low Reliability.}
pass\^{}1 scores range from 21.4\% to 35.1\%, below the 28.6\%--49.5\% observed in Urban-Map-Web. The near-uniform collapse across both proprietary and open-weights models indicates a domain-level capability ceiling rather than model-specific weakness: no current model reliably translates satellite visual evidence into grounded, correct assessments under strict joint evaluation. Notably, Claude~4.6~Sonnet, the top performer on Urban-Map-Web, ranks last among closed-weights models here (Outcome: 24.3\%, pass\^{}1: 22.5\%), suggesting that strong text-grounded reasoning does not transfer to visual grounding tasks.

\textbf{Efficiency Profile.}
Average execution steps in Urban-Satellite (10.6--12.1) are consistently lower than in Urban-Map-Web (17.5--25.1), reflecting the simpler linear tool-chain structure of the domain. Crucially, lower step counts do not translate to higher reliability, confirming that the bottleneck is perceptual capability, not planning complexity.

\subsection{Error Taxonomy}

\begin{figure}[htbp]
\vspace{-8pt}
    \centering
    \includegraphics[width=\linewidth]{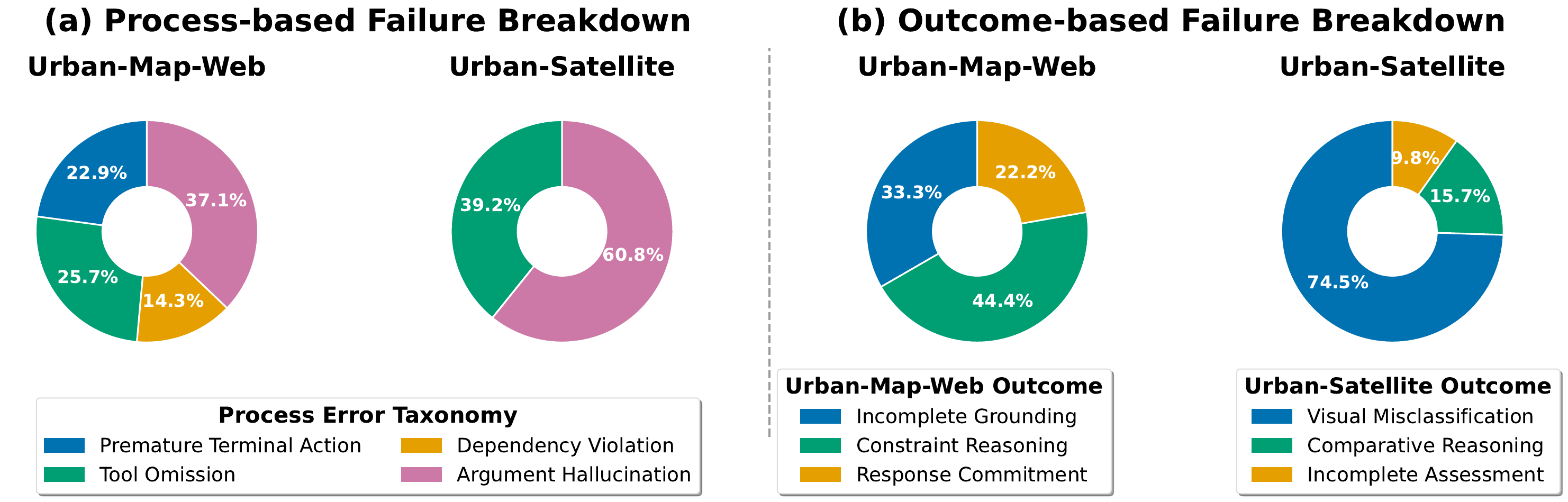}
    \caption{Detailed Failure Analysis of GPT-5.4.}
    \label{fig:failure_breakdown}
\vspace{-8pt}
\end{figure}

We conduct error taxonomy analysis on GPT-5.4 as a representative closed-weight baseline, manually annotating 50 failed episodes ($r=0$) sampled across both domains. Each failure is categorized along two axes consistent with our evaluation framework: process-based and outcome-based errors, with distributions summarized in Figure~\ref{fig:failure_breakdown}(a) and \ref{fig:failure_breakdown}(b), respectively.

\label{sec:error}

\subsubsection{Process-Based Failure Analysis.}

\textbf{Failure 1: Argument Hallucination — spatial parameter grounding.}
Argument Hallucination is the most prevalent failure type in both Urban-Map-Web (37.1\%) and Urban-Satellite (60.8\%). Agents correctly identify the required tool but populate its arguments with fabricated values. In Map-Web, typical instances include passing non-existent \texttt{place\_id} values or constructing \texttt{datetime\_str} from conversational context rather than from prior tool outputs. In Satellite, agents invoke VLM perception tools with \texttt{image\_path} arguments never returned by \texttt{get\_satellite\_tile}, severing the visual grounding pipeline before meaningful analysis occurs. This exposes a challenge unique to urban settings: grounding abstract spatial constraints into precise API parameters requires chaining tool outputs correctly, a capability current models have not yet reliably mastered.

\textbf{Failure 2: Tool Omission, shortcutting the information-gathering chain.}
Accounting for 25.7\% of Urban-Map-Web and 39.2\% of Urban-Satellite failures, agents skip required retrieval steps and proceed directly from conversational context. In Urban-Map-Web, the most common pattern is recommending venues without calling \texttt{check\_availability}, treating booking confirmation as a formality rather than a data-dependent decision. In Urban-Satellite, agents jump from \texttt{get\_satellite\_tile} directly to \texttt{submit\_site\_assessment}, bypassing mandatory perception tools such as \texttt{classify\_land\_use} or \texttt{verify\_path\_connectivity}. This reveals that agents treat the multi-step perception pipeline as optional scaffolding rather than mandatory grounding prerequisites.

\textbf{Failure 3: Sequencing Errors - Map-Web only.}
Premature Terminal Action (22.9\%) and Dependency Violation (14.3\%) appear exclusively in Urban-Map-Web. The former occurs when agents invoke write-protected tools, \texttt{book\_place} or \texttt{submit\_council\_report}, before completing prerequisite reads, committing irreversible state mutations without sufficient grounding. The latter captures out-of-order calls such as invoking \texttt{search\_along\_route} before \texttt{compute\_routes} has returned a valid polyline. Their complete absence in Urban-Satellite reflects a structural difference: the satellite pipeline enforces a simpler linear dependency (tile $\rightarrow$ perception $\rightarrow$ assessment) that agents correctly internalize, whereas the branching dependencies in Urban-Map-Web remain a persistent challenge.

\subsubsection{Outcome-Based Failure Analysis.}

\textbf{Urban-Map-Web.}
Failures are dominated by \textit{Constraint Reasoning} (44.4\%): agents retrieve partial evidence but fail to compose temporal schedules, arrival buffers, and user-imposed constraints into a single coherent recommendation. A common pattern is correct candidate retrieval followed by incorrect feasibility judgment, for example, identifying valid departures but misjudging whether they satisfy a stated return deadline. \textit{Incomplete Grounding} (33.3\%) captures cases where the agent identifies the correct venue but omits required attributes such as accessibility details or price-relevant website evidence. The remaining \textit{Response Commitment} failures (22.2\%) occur when agents hedge rather than commit, producing plausible but under-justified recommendations where the task demands an explicit, grounded decision.

\textbf{Urban-Satellite.}
Failures are overwhelmingly driven by \textit{Visual Misclassification} (74.5\%): agents produce confident but incorrect outputs for core perceptual attributes, land-use class, density category, or infrastructure counts, in ways that change the downstream site assessment. This suggests an unstable mapping from satellite imagery to structured urban semantics. \textit{Comparative Reasoning} (15.7\%) failures arise when agents correctly perceive individual attributes but reason incorrectly over thresholds or multi-site trade-offs, for example, misweighting density against green coverage when both bear on suitability. The remaining \textit{Incomplete Assessment} failures (9.8\%) occur when the agent gathers partial evidence but never closes the loop with a final verdict, leaving the assessment unresolved.

Taken together, Urban-Map-Web failures reflect breakdowns in \textit{reasoning over retrieved facts}, while Satellite failures expose breakdowns in \textit{perceiving those facts correctly}, highlighting the distinct competencies required for each domain.

To verify that these failure patterns reflect genuine agent deficiencies rather than evaluation artifacts, we additionally audited 30 failed trajectories sampled across both domains and multiple models. Tool-level and outcome-level checks confirm non-agent contamination of only 3--4\%, and an independent human audit of 30 successful episodes finds 97.1\% LLMaaJ agreement (see Appendix~\ref{app:reliability} for full details).

\subsection{Ablation Study}

\begin{wraptable}{r}{0.5\textwidth}
\vspace{-10pt}
\centering
\caption{TCA agent on Urban-Map-Web.}
\label{tab:tca_ablation}
\scriptsize
\setlength{\tabcolsep}{3pt}
\begin{tabular}{llccc}
\toprule
Model & Agent & Proc. & Out. & pass\^{}1 \\
\midrule
GPT-5.4-mini \cite{openai2026gpt54mini} & FC  & 47.6 & 43.7 & 35.5 \\
 & TCA & 57.5 & 46.2 & 40.2 \\
\midrule
Qwen-3.5 \cite{qwen3.5} & FC  & 46.7 & 39.4 & 31.4 \\
 & TCA & 59.6 & 41.7 & 35.3 \\
\bottomrule
\end{tabular}
\vspace{-5pt}
\end{wraptable}

The error taxonomy in Section~\ref{sec:error} reveals that the two domains exhibit fundamentally different failure profiles: Urban-Map-Web failures are dominated by process-level errors such as incorrect tool ordering, skipped prerequisites, and premature terminal actions, whereas Urban-Satellite failures concentrate at the outcome level, driven by visual misclassification and incorrect reasoning over perceptual outputs. These distinct bottlenecks motivate domain-specific interventions: explicit tool-dependency guidance for Urban-Map-Web, and enhanced visual perception support for Urban-Satellite.

\subsubsection{Tool-Chain-Aware Agent (Urban-Map-Web)}
To target process-level failures in Urban-Map-Web, we introduce a Tool-Chain-Aware (TCA) agent that augments the standard function-calling system prompt with explicit tool-dependency chains specifying canonical execution orders, mandatory prerequisites, and terminal-action gating rules for each task family. Full prompt templates are provided in ~\ref{app:tca_prompt}.

As shown in Table~\ref{tab:tca_ablation}, TCA yields consistent gains across all three evaluation axes for both models. The impact is most pronounced for Qwen-3.5-397B-A17B, where Process Accuracy rises from 46.7\% to 59.6\% and pass\^{}1 improves from 31.4\% to 35.3\%, suggesting explicit chain guidance is particularly beneficial when the base model's internal planning capability is more constrained.

\begin{wraptable}{r}{0.5\textwidth}
\vspace{-10pt}
\centering
\caption{Few-shot perception on Urban-Satellite.}
\label{tab:few_shot_ablation}
\scriptsize
\setlength{\tabcolsep}{3pt}
\begin{tabular}{llccc}
\toprule
Model & Setting & Proc. & Out. & pass\^{}1 \\
\midrule
GPT-5.4-mini \cite{openai2026gpt54mini} & Zero-shot & 83.8 & 30.8 & 30.1 \\
 & Few-shot & 84.1 & 35.4 & 33.2 \\
\midrule
Qwen-3.5 \cite{qwen3.5} & Zero-shot & 79.2 & 26.9 & 23.2 \\
 & Few-shot & 80.5 & 33.6 & 27.4 \\
\bottomrule
\end{tabular}
\vspace{-5pt}
\end{wraptable}

\subsubsection{Few-Shot Visual Perception (Urban-Satellite)}
Unlike Urban-Map-Web, Urban-Satellite performance is primarily bottlenecked by perceptual reliability. To address this, we augment each vision-based tool call with curated few-shot exemplars demonstrating correct perceptual reasoning over satellite imagery (e.g., land-use classification, density assessment). Representative examples are provided in ~\ref{app:fewshot_prompts}.

As shown in Table~\ref{tab:few_shot_ablation}, few-shot prompting delivers consistent improvements, with gains concentrated on Outcome Accuracy and pass\^{}1 while Process Accuracy remains largely unchanged. The stronger relative effect on Qwen-3.5-397B-A17B (Outcome: 26.9\% $\rightarrow$ 33.6\%, pass\^{}1: 23.2\% $\rightarrow$ 27.4\%) suggests explicit perceptual anchoring is particularly effective when the base model is more sensitive to visual ambiguity, confirming that visual grounding quality is the key driver of end-task reliability in perception-heavy domains.

% Purpose: Summarize the findings. Acknowledge current limitations of the benchmark and propose directions for future research.
\section{Conclusion}
We present \benchmarkname, a novel interactive, multi-turn benchmark for evaluating LLM agents on spatially grounded urban tasks. By embedding agents within a fragmented, heterogeneous information space spanning Urban-Map-Web and Urban-Satellite domains, our benchmark moves beyond static QA to assess genuine agentic autonomy under partial observability. Evaluating eight frontier models reveals two fundamental capability gaps: a reliability cliff in Urban-Map-Web where moderate per-axis reliability masks stochastic inconsistency under strict joint evaluation, and a severe process--outcome decoupling in Urban-Satellite where models correctly orchestrate visual tools yet produce systematically inaccurate perceptual outputs, highlighting that cross-domain tool chaining and perceptual grounding remain key challenges for reliable urban deployment.

\bibliography{tmlr}
\bibliographystyle{tmlr}

\appendix
\section{Appendix}
\label{sec:appendix}

\subsection{Limitations and Future Work.}
While UrbanAgentBench represents a significant step toward rigorous agentic 
evaluation in urban environments, three limitations point to promising future 
directions. First, our user simulator prioritizes evaluation validity over 
conversational realism. By anchoring the simulator to pre-verified step sequences, 
we ensure performance differences reflect genuine capability gaps rather than 
simulator variance. However, this design reduces exposure to adversarial user 
behaviors such as contradictory constraints or mid-conversation goal shifts, which 
we position as complementary robustness testing distinct from the capability 
measurement goal of this benchmark. Second, the current benchmark covers two urban modalities, map-web and satellite, leaving a broad space of urban tasks unexplored, including indoor navigation, real-time traffic reasoning, accessibility planning, and environmental monitoring. 
Furthermore, the current scenario pool reflects urban infrastructure patterns of 
a limited set of cities; expanding geographic and cultural diversity alongside 
task coverage remains an important direction for future work. Third, 
outcome evaluation currently relies entirely on LLM-as-a-Judge, which incurs 
non-trivial inference cost at scale. Future work could explore hybrid evaluation 
combining rule-based verification for structurally checkable assertions such as 
route validity, coordinate bounds, and temporal constraint satisfaction, with 
LLMaaJ reserved for open-ended reasoning, reducing cost while maintaining 
evaluation quality.

\subsection{Notation Table}
\label{sec:appendix:notation}

Table~\ref{fig:math_notation} summarizes the mathematical notation used throughout the paper.

\begin{table}[h]
\centering
\caption{Summary of mathematical notation used throughout the paper.}
\label{fig:math_notation}
\small
\begin{tabular}{cl}
\toprule
\textbf{Symbol} & \textbf{Description} \\
\midrule
\multicolumn{2}{l}{\textit{Scenario \& Session}} \\
$\mathcal{C}$ & Predefined pool of constructed scenarios \\
$c$ & A single scenario drawn from $\mathcal{C}$ \\
$\mathcal{I}_u$ & Task instructions for the user simulator \\
$\mathcal{I}_a$ & System instructions and API specifications for the agent \\
$\mathcal{I}$ & Joint instruction set $\{\mathcal{I}_u, \mathcal{I}_a\}$ \\
\midrule
\multicolumn{2}{l}{\textit{Interaction Entities}} \\
$\mathcal{U}$ & Simulated user \\
$\mathcal{A}$ & Agent under evaluation \\
$\mathcal{E}$ & Fragmented urban environment \\
$\mathcal{A}_{chat}$ & Action space for natural language responses \\
$\mathcal{A}_{tool}$ & Action space for structured API calls \\
\midrule
\multicolumn{2}{l}{\textit{Interaction Trajectory}} \\
$t$ & Current conversational turn index \\
$u_t$ & User utterance at turn $t$ \\
$a_t$ & Agent action at turn $t$ \\
$o_t$ & Environment observation at turn $t$ \\
$s_t$ & Environment state at turn $t$ \\
$\mathcal{H}_t$ & Dialogue and action history up to turn $t$ \\
$f(x)$ & Structured function call with arguments $x$ \\
\midrule
\multicolumn{2}{l}{\textit{Domains}} \\
$\mathcal{S}_{map}$ & Urban-Map-Web domain \\
$\mathcal{S}_{sat}$ & Urban-Satellite domain \\
\midrule
\multicolumn{2}{l}{\textit{Evaluation}} \\
$\mathcal{A}^*_{req}$ & Mandatory set of required tools for a scenario \\
$\mathcal{O}^*$ & Grounded Outcome Assertions for a scenario \\
$\tau$ & Empirical tool execution trajectory \\
$\mathcal{H}_T$ & Full conversational history at session end \\
$r$ & Binary episode reward $r \in \{0, 1\}$ \\
$\mathcal{M}_{proc}$ & Process-based accuracy metric \\
$\mathcal{M}_{out}$ & Outcome-based accuracy metric \\
$N$ & Number of independent evaluation trials \\
$C$ & Number of successful episodes out of $N$ trials \\
$pass^\wedge k$ & Probability all $k$ trials succeed \\
$\mathcal{S}_{succ}$ & Set of successful episodes \\
$K_i$ & Total execution steps in episode $i$ \\
$AvgStep_{succ}$ & Average execution steps on successful episodes \\
\bottomrule
\end{tabular}
\end{table}

\subsection{Evaluation Metric Details}
\label{app:metrics}

\subsubsection{Episode Reward Formulation}

Each scenario $c = \langle \mathcal{I}_u, \mathcal{A}^*_{req}, \mathcal{O}^*
\rangle$ specifies $\mathcal{A}^*_{req}$ (mandatory tools to invoke) and
Grounded Outcome Assertions $\mathcal{O}^*$ (verifiable facts about the final
state, e.g., ``agent correctly reconciles website hours with map data'',
``agent identifies earliest and latest workable transit departures satisfying
timing constraints''). An agent's execution yields a tool trajectory $\tau$
and conversational history $\mathcal{H}_T$. The episode reward is:
\begin{equation}
    r = \mathcal{M}_{proc}(\tau, \mathcal{A}^*_{req}) \times
    \mathcal{M}_{out}(\mathcal{H}_T, \mathcal{O}^*)
\end{equation}
where \textit{Process-Based Accuracy ($\mathcal{M}_{proc}$)} yields $1$ if
and only if the agent successfully invokes all mandatory tools
($\mathcal{A}^*_{req} \subseteq \tau$) with valid parameters and refrains
from unauthorized terminal actions, and \textit{Outcome-Based Accuracy
($\mathcal{M}_{out}$)} yields $1$ if all assertions in $\mathcal{O}^*$ pass
the LLMaaJ evaluation against $\mathcal{H}_T$. We adopt LLMaaJ over
rule-based matching as urban outcome assertions require reasoning over
retrieved facts rather than surface-level pattern extraction. The reported
aggregate scores are:
\begin{equation}
    \text{Process Acc} = \frac{1}{|\mathcal{C}|} \sum_{c \in \mathcal{C}}
    \mathcal{M}_{proc}(\tau_c, \mathcal{A}^*_{req})
    \quad
    \text{Outcome Acc} = \frac{1}{|\mathcal{C}|} \sum_{c \in \mathcal{C}}
    \mathcal{M}_{out}(\mathcal{H}_{T,c}, \mathcal{O}^*_c)
\end{equation}

\subsubsection{Measuring Reliability: pass\^{}k}

An episode is considered successful if $r=1$ (both process and outcome
criteria met). Due to LLM stochasticity, we measure reliability over $N$
independent trials. Given $C$ successes, we compute:
\begin{equation}
    pass^{\wedge}k = \mathbb{E}_{c \sim \mathcal{C}} \left[
    \frac{\binom{C}{k}}{\binom{N}{k}} \right]
\end{equation}
pass\^{}k \cite{yao2025tau} denotes the probability that all $k$ trials
succeed, a rigorous measure of absolute reliability.

\paragraph{Non-determinism under Zero Temperature.}
Although all models are evaluated at temperature~$0.0$ to 
minimize sampling variance, independent trials are not 
guaranteed to be bit-identical. As all models are accessed 
via the OpenRouter API~\cite{openrouter}, residual 
non-determinism arises from server-side infrastructure 
factors including batch scheduling, floating-point rounding 
across hardware configurations, and backend routing across 
model instances. This is consistent with the behavior 
observed in \citet{barres2025tau}, who also adopt 
temperature~$0.0$ while reporting $\hat{p}^k$ over multiple 
independent trials. Empirically, we observe that $\hat{p}^1$ 
and $\hat{p}^3$ diverge non-trivially across all evaluated 
models (Tables~4), confirming that meaningful variance 
exists across trials despite zero-temperature decoding.

\subsubsection{Measuring Interaction Efficiency}

While pass\^{}k ensures correctness, an efficient agent resolves constraints
without redundant tool invocations or conversational loops. Let
$\mathcal{S}_{succ}$ denote the set of successful episodes ($r=1$) and $K_i$
the total number of agent actions in episode $i$. We track Average Execution
Steps on successful episodes:
\begin{equation}
    AvgStep_{succ} = \frac{1}{|\mathcal{S}_{succ}|} \sum_{i \in
    \mathcal{S}_{succ}} K_i
\end{equation}
Agents are hierarchically ranked: first by reliability (pass\^{}k), then by
efficiency ($AvgStep_{succ}$) among equally capable models.

\subsection{Detailed Benchmark Construction Pipeline}
\label{app:construction}

\subsubsection{Phase 1: Foundation and Data Freezing}

Before generating any conversational instructions, we construct a frozen
environment grounded in open data to ground the benchmark and eliminate live
API dependencies.

\paragraph{Task \& Action Space Formalization.}

We explicitly define the overarching urban tasks, the relational data schemas, the structure of the API tools, and the governing system instructions for the agent.

The agent instruction $\mathcal{I}_a$ for each domain is provided in Listings~\ref{box:mapweb_instruction} below. The complete tool schemas, including input/output types and descriptions, are detailed in Tables~\ref{tab:urban_map_web_tools} and~\ref{tab:urban_satellite_tools}.

\begin{tcolorbox}[
  label=box:mapweb_instruction,
  colback=gray!6, colframe=gray!40,
  title={\small\textbf{Agent Instruction ($\mathcal{I}_a$): Urban-Map-Web}},
  fonttitle=\bfseries, boxrule=0.4pt, left=6pt, right=6pt, top=4pt, bottom=4pt
]
\small
As an urban-map-web agent, you can help users:
\begin{itemize}[noitemsep, topsep=2pt]
  \item discover and retrieve detailed metadata for urban points of interest (POIs)
  \item compute travel routes and optimize logistics by finding specific services along a path
  \item retrieve public transit schedules and venue event calendars
  \item read unstructured web content (e.g., menus, FAQs) from venue websites
  \item make venue reservations and submit civic maintenance reports to the local council
\end{itemize}

\textbf{Tool Dependency Rules (Strict Execution Flow)}
\begin{enumerate}[noitemsep, topsep=2pt]
  \item \textbf{ID Resolution:} Always run \texttt{text\_search} first to obtain a \texttt{place\_id} before calling \texttt{place\_details}, \texttt{read\_place\_website}, \texttt{check\_availability}, \texttt{book\_place}, or \texttt{submit\_council\_report}.
  \item \textbf{Routing:} Run \texttt{compute\_routes} to retrieve a polyline before passing it to route-based search tools.
  \item \textbf{Booking:} Run \texttt{check\_availability} and obtain explicit user confirmation before calling \texttt{book\_place}.
\end{enumerate}

\textbf{General Rules:} Do not fabricate any information not returned by tools. Make at most one tool call per turn. Transfer to a human agent only if the request is outside the scope of available tools.
\end{tcolorbox}

\vspace{8pt}

\begin{tcolorbox}[
  label=box:satellite_instruction,
  colback=gray!6, colframe=gray!40,
  title={\small\textbf{Agent Instruction ($\mathcal{I}_a$): Urban-Satellite}},
  fonttitle=\bfseries, boxrule=0.4pt, left=6pt, right=6pt, top=4pt, bottom=4pt
]
\small
As an urban-satellite agent, you can help users:
\begin{itemize}[noitemsep, topsep=2pt]
  \item retrieve and analyze current and historical satellite imagery for specific coordinates
  \item assess site suitability based on environmental, demographic, and visual constraints
  \item detect, count, and verify the presence of urban infrastructure and facilities
  \item classify land-use types and analyze urban metrics (density, green coverage, carbon emission)
\end{itemize}

\textbf{Tool Dependency Rules (Strict Execution Flow)}
\begin{enumerate}[noitemsep, topsep=2pt]
  \item \textbf{Site Verification:} Always call \texttt{get\_satellite\_tile} before running any visual analysis tools.
  \item \textbf{Temporal Analysis:} Call \texttt{get\_satellite\_tile} then \texttt{get\_past\_satellite\_tile} before \texttt{compare\_temporal\_change}.
  \item \textbf{Multi-Site Comparison:} Fetch imagery for both sites before applying analysis tools.
  \item \textbf{Assessment Submission:} Summarize all gathered metrics and obtain explicit user confirmation before calling \texttt{submit\_site\_assessment}.
\end{enumerate}

\textbf{General Rules:} Do not fabricate metrics, classifications, or object counts. Make at most one tool call per turn. If a tool returns 0, explicitly report this to the user. Transfer to a human agent only if the request is outside analytical scope.
\end{tcolorbox}

\begin{table*}[htbp]
    \centering
    \caption{Overview of the Tool-Augmented Action Space for the Urban-Map-Web Domain.}
    \label{tab:urban_map_web_tools}
    \small
    \begin{tabularx}{\textwidth}{@{} l >{\raggedright\arraybackslash}p{4.2cm} >{\raggedright\arraybackslash}p{1.8cm} >{\raggedright\arraybackslash}X @{}}
        \toprule
        \textbf{Tool Name} & \textbf{Inputs (Type)} & \textbf{Output (Type)} & \textbf{Description} \\
        \midrule

        \multicolumn{4}{@{}l}{\textit{Spatial \& Navigation Operations (Map APIs) -- Read-only}} \\
        \midrule
        \texttt{text\_search} & \texttt{query} (str) & List[Dict] & Resolves free-text queries into structured location IDs and coordinates. \\
        \texttt{place\_details} & \texttt{place\_id} (str) & Dict & Fetches granular metadata (amenities, accessibility, hours) for a venue. \\
        \texttt{nearby\_search} & \texttt{lat, lng, radius} (float) \newline \texttt{place\_type} (str) & List[Dict] & Discovers points of interest within a spatial radius from a coordinate. \\
        \texttt{compute\_routes} & \texttt{origin\_lat, origin\_lng} (float)\newline \texttt{dest\_lat, dest\_lng} (float) & Dict & Returns route metrics (distance, duration) and encoded polylines. \\
        \texttt{search\_along\_route} & \texttt{polyline, place\_type} (str) & List[Dict] & Identifies specific services (e.g., cafes) along a predefined travel path. \\

        \midrule
        \multicolumn{4}{@{}l}{\textit{Unstructured Data Retrieval (Web APIs) -- Read-only}} \\
        \midrule
        \texttt{read\_place\_website} & \texttt{place\_id} (str) & str & Extracts raw Markdown content (menus, FAQs) from venue websites. \\
        \texttt{get\_transit\_schedule} & \texttt{place\_id, date\_str} (str) & List[Dict] & Retrieves departure schedules for specific public transit stops. \\
        \texttt{search\_venue\_events} & \texttt{place\_id, date\_str} (str) & List[Dict] & Searches a venue's website for events or shows on a specific date. \\
        \texttt{check\_availability} & \texttt{place\_id, datetime\_str} (str) \newline \texttt{party\_size} (int) & Dict & Checks if a location has sufficient capacity/slots at a specific time. \\

        \midrule
        \multicolumn{4}{@{}l}{\textit{Transactional \& State-Mutating Operations (Database APIs) -- Write}} \\
        \midrule
        \texttt{book\_place} & \texttt{place\_id, user\_id, datetime\_str} (str)\newline \texttt{party\_size} (int) & Dict \newline (Booking) & Confirms reservations, deducts available slots, and logs a booking ID. \\
        \texttt{submit\_council\_report} & \texttt{issue\_type, place\_id, description, user\_id} (str) & Dict \newline (Ticket) & Submits maintenance reports (e.g., potholes) and returns a ticket ID. \\

        \midrule
        \multicolumn{4}{@{}l}{\textit{Generic Operations}} \\
        \midrule
        \texttt{transfer\_to\_human} & \texttt{summary} (str) & str & Halts execution and transfers the user to a human agent. \\

        \bottomrule
    \end{tabularx}
\end{table*}

\begin{table*}[htbp]
    \centering
    \caption{Overview of the Tool-Augmented Action Space for the Urban-Satellite Domain.}
    \label{tab:urban_satellite_tools}
    \small
    \begin{tabularx}{\textwidth}{@{} l >{\raggedright\arraybackslash}p{4.2cm} >{\raggedright\arraybackslash}p{1.8cm} >{\raggedright\arraybackslash}X @{}}
        \toprule
        \textbf{Tool Name} & \textbf{Inputs (Type)} & \textbf{Output (Type)} & \textbf{Description} \\
        \midrule

        \multicolumn{4}{@{}l}{\textit{Satellite Data Retrieval -- Read-only}} \\
        \midrule
        \texttt{get\_satellite\_tile} &
            \texttt{lat, lon} (float) &
            str (Path) &
            Fetches the satellite imagery file path for specific coordinates from the frozen environment. \\

        \midrule
        \multicolumn{4}{@{}l}{\textit{Zero-shot Visual Perception (VLM APIs) -- Read-only}} \\
        \midrule
        \texttt{classify\_land\_use} &
            \texttt{image\_path} (str) &
            list[str] &
            Identifies OpenStreetMap land-use categories present at the site
            (\texttt{landuse}, \texttt{natural}). \\
        \texttt{analyze\_urban\_density} &
            \texttt{image\_path} (str) &
            float (0.0--9.9) &
            Estimates population density score calibrated against worldwide city densities. \\
        \texttt{detect\_infrastructure} &
            \texttt{image\_path} (str) \newline
            \texttt{feature\_query} (str) &
            bool &
            Determines whether a specific infrastructure element (e.g., Bridge, Stadium,
            Train Station) is present in the image. \\

        \midrule
        \multicolumn{4}{@{}l}{\textit{Transactional \& State-Mutating Operations -- Write}} \\
        \midrule
        \texttt{submit\_site\_assessment} &
            \texttt{site\_id, decision,} \newline
            \texttt{justification} (str) &
            Dict (Receipt) &
            Submits the agent's final assessment and justification to the planning database. \\

        \midrule
        \multicolumn{4}{@{}l}{\textit{Generic Operations}} \\
        \midrule
        \texttt{transfer\_to\_human} &
            \texttt{summary} (str) &
            str &
            Transfers the session to a human agent with a summary of the issue. \\

        \bottomrule
    \end{tabularx}
\end{table*}

\paragraph{Real-World Data Acquisition.} We collect real-world data from open
sources (satellite imagery, map topologies, public transit feeds, and web text)
across multiple geographic regions to ensure spatial diversity in the frozen
environment. A small number of fields are synthetic because privacy and data usage policies restrict the release of the real values.
Table~\ref{tab:provenance} in Appendix~\ref{app:licensing} lists the source,
license, and real or synthetic status of every field. Detailed data acquisition
methodologies for the two primary domains are presented below.

\paragraph{Urban-Map-Web: Data Acquisition \& Environment Freezing}

\begin{figure}[h]
    \centering
    \includegraphics[width=0.85\linewidth]{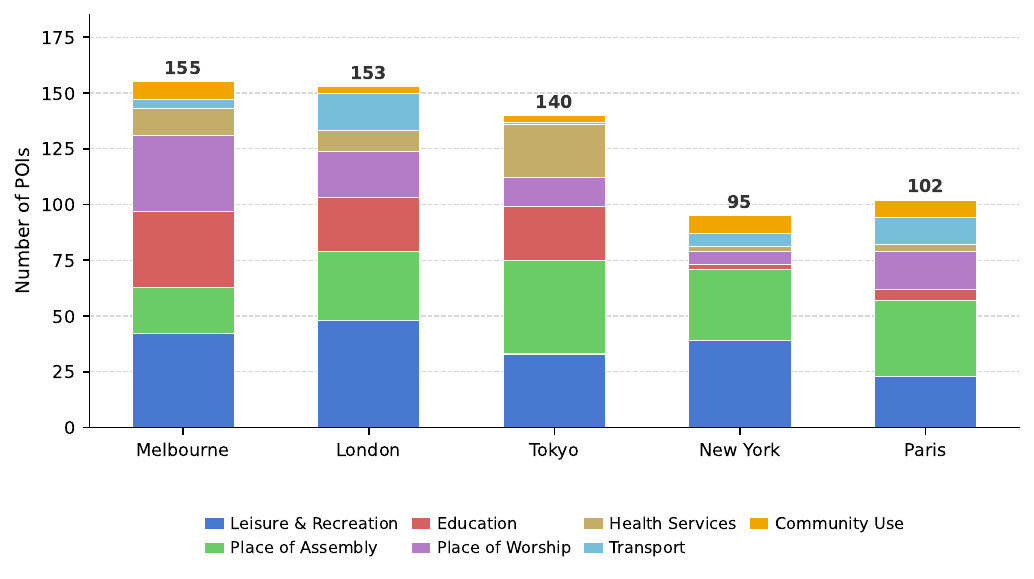}
    \caption{POI distribution by urban facility category across five cities
    in the Urban-Map-Web frozen environment. Numbers above bars denote
    total POIs per city.}
    \label{fig:poi_distribution}
\end{figure}

\subparagraph{Geographic Coverage.}
The Urban-Map-Web frozen environment is constructed from five cities spanning
three continents: Melbourne (Australia), London (United Kingdom), Tokyo (Japan),
New York (United States), and Paris (France). Points of interest (POIs) are
sourced from OpenStreetMap~\cite{openstreetmap} via the Nominatim
API~\cite{nominatim}, covering seven urban facility categories: Leisure \&
Recreation, Education, Place of Worship, Place of Assembly, Health Services,
Transport, and Community Use. Figure~\ref{fig:poi_distribution} summarizes the POI
distribution across cities, yielding a total of 645 landmarks used to ground
scenario synthesis.

\subparagraph{Data Acquisition Pipeline.}
Environment construction proceeds in two phases to ensure reproducibility.

In the first phase, each landmark is resolved against
OpenStreetMap~\cite{openstreetmap} to obtain a canonical identifier together
with venue metadata. The metadata covers display name, formatted address,
geographic coordinates, place type, accessibility tags (wheelchair access),
amenity tags (vegetarian food, outdoor seating), opening hours where the venue
carries an \texttt{opening\_hours} tag, and an official website URL where
tagged. All resolved metadata is stored locally, and fields that cannot be released from real sources are filled by the synthetic procedures described below.

In the second phase, origin-destination pairs are iteratively sampled from the
stored landmark pool. For each pair, a driving route is computed with a
self-hosted OSRM routing engine on the OpenStreetMap road network, returning
the total distance, estimated duration, and an encoded polyline representing
the path. Points of interest along the route are then discovered using the
route polyline. Transit departure schedules come from the public GTFS feeds of
each city's transit agency, and local event listings are generated from
city-specific event templates.

\subparagraph{Synthetic Fields.}
Five fields cannot be taken from real sources, because privacy and data usage policies restrict the release of the real values. These fields are rating, price level, review text, booking slots, and user profiles, and we generate them synthetically. Event listings and venue website
pages are also generated. Table~\ref{tab:synthetic_samplers} specifies the
procedure for each field. All procedures use a fixed random seed, the code is
released with the benchmark, and every synthetic field is flagged in the
database. Because ground truth is computed from the frozen database and
verified by the Oracle Agent, scenarios remain solvable whatever values these
fields take, and Appendix~\ref{app:synthetic} tests how much our results depend
on them.

\begin{table}[h]
\centering
\caption{Generation procedures for synthetic fields in Urban-Map-Web.}
\label{tab:synthetic_samplers}
\small
\begin{tabularx}{\linewidth}{l >{\raggedright\arraybackslash}X >{\raggedright\arraybackslash}X}
\toprule
\textbf{Field} & \textbf{Procedure} & \textbf{Parameters} \\
\midrule
Rating & Sampled from a truncated normal distribution conditioned on venue category, rounded to one decimal & Range 1.0--5.0, mean 4.2 (category offsets $\pm$0.2), std 0.5 \\
Price level & Assigned by a fixed mapping from venue category & Levels 0--3 \\
Review text & Generated from templates conditioned on rating band and category, with no claims beyond stored venue data & 12 templates per rating band, 3 reviews per venue \\
Booking slots & Capacity drawn per venue and 30-minute slot within opening hours & 7-day window, capacity uniform in $[2,12]$, 20\% of slots full \\
User profiles & Synthetic ID, name, and phone number & 20 users per city \\
Event listings & Generated from city-specific event templates & 7-day window, 3--6 events per venue with events \\
Website pages & LLM-written from stored facts (name, category, hours, amenities), with realistic layout and navigation text, truncated to 4,000 characters & GPT-5.4, fixed prompt, 15\% of pages with deliberate discrepancies against map data \\
\bottomrule
\end{tabularx}
\end{table}

\subparagraph{Frozen Database Schema.}
All acquired and generated data is sanitized and serialized into a static,
city-specific JSON database comprising nine collections, as depicted in
Figure~\ref{fig:db_schema_example}:

\begin{itemize}
    \item \texttt{places}: venue metadata including location, opening hours,
    amenities, accessibility flags, synthetic rating, price level, and
    reviews, and time-slotted booking availability
    \item \texttt{webpages}: synthetic Markdown content for venue websites,
    keyed by URL
    \item \texttt{routes}: encoded polylines with distance and duration,
    indexed by a composite key of origin coordinates, destination coordinates,
    and travel mode
    \item \texttt{search\_along\_routes}: lists of place identifiers
    discovered along a route, keyed by polyline prefix and place type query
    \item \texttt{transit\_schedules}: per-place public transit departure
    schedules (type, route number, destination, departure time) across a
    3-day window
    \item \texttt{events}: synthetic venue event listings (name, category,
    date, time, ticket price, description) across a 7-day window
    \item \texttt{users}: synthetic user profiles comprising a user ID, name,
    and phone number, used to authenticate transactional API calls
    \item \texttt{bookings}: reservation records created and updated by
    \texttt{book\_place()}, tracking booking ID, venue, user, datetime, party
    size, and remaining seat count
    \item \texttt{council\_reports}: civic issue tickets created by
    \texttt{submit\_council\_report()}, storing issue type, location,
    description, and submission timestamp
\end{itemize}

All evaluation runs operate exclusively against this frozen database,
guaranteeing deterministic and reproducible execution across independent
trials.

\begin{figure}[h]
\centering
\begin{minipage}{\linewidth}
\begin{lstlisting}[basicstyle=\ttfamily\scriptsize,
    breaklines=true, frame=single,
    rulecolor=\color{gray!40},
    backgroundcolor=\color{gray!5},
    xleftmargin=4pt, xrightmargin=4pt,
    showstringspaces=false]
{
  "places": {
    "node/XXXXXXXX": {
      "name": "Distrikt Press Cafe",
      "location": {"lat": -37.8212, "lng": 144.9651},
      "opening_hours": {"weekday_text": ["Monday: 6:30-10:30 AM, ..."]},
      "amenities": {"servesVegetarianFood": true, "outdoorSeating": false},
      "synthetic": {
        "rating": 4.4, "price_level": 1,
        "available_slots": {"2026-03-22 13:00": 10, "2026-03-22 17:30": 2}
      }
    }
  },
  "webpages": {
    "https://...": {"title": "Distrikt Press Cafe",
                    "content_markdown": "# Distrikt Press Cafe ...",
                    "synthetic": true}
  },
  "routes": {
    "-37.821,144.962|-37.840,144.986|DRIVE": {
      "distance_meters": 3958, "duration_seconds": 596,
      "polyline": "t}yeFo~wsZ..."
    }
  },
  "search_along_routes": {
    "t}yeFo~wsZ_cafe": ["node/XXXXXXXX", "node/YYYYYYYY"]
  },
  "transit_schedules": {
    "node/ZZZZZZZZ": {"2026-03-22": [
      {"type": "Train", "route_number": "Sunbury",
       "destination": "South Yarra Presbyterian Church",
       "departure_time": "08:20"}
    ]}
  },
  "events": {
    "node/WWWWWWWW": [{"event_name": "Rooftop Cinema Screening",
                      "date": "2026-03-22", "ticket_price": 20,
                      "synthetic": true}]
  },
  "users": {"user_001": {"name": "Alfred", "phone": "0491 279 536"}},
  "bookings": {},       // populated by book_place() at runtime
  "council_reports": {} // populated by submit_council_report() at runtime
}
\end{lstlisting}
\end{minipage}
\caption{Example frozen database structure for the Urban-Map-Web domain,
showing representative entries across all nine collections. Synthetic fields
are marked. Fields are truncated for brevity.}
\label{fig:db_schema_example}
\end{figure}

\paragraph{Urban-Satellite: Data Acquisition \& Ground Truth Construction}

\subparagraph{Geographic Coverage.}
The Urban-Satellite frozen environment covers five cities: Sydney (500 sites),
London (500 sites), Tokyo (500 sites), New York (320 sites), and Paris (238
sites), totalling 2,058 geo-referenced satellite tile sites. Site coordinates
are sourced from the CityBench dataset~\cite{feng2025citybench}, which provides
spatially distributed sampling points across diverse urban zones.

\subparagraph{Satellite Imagery Acquisition.}
Current satellite tiles are fetched from the Esri ArcGIS World Imagery Wayback
archive~\cite{arcgis_wayback} (layer \texttt{WB\_2026\_R03}, released
2026-03-26) at zoom level 15 (approximately 4.8\,m/pixel ground resolution
per 256$\times$256 pixel tile). The specific Wayback layer identifier is
recorded to ensure exact reproducibility of the frozen tile set.

\subparagraph{Ground Truth Construction.}
Each site is associated with three verifiable ground truth attributes derived
entirely from authoritative external sources without heuristic estimation:

\begin{itemize}
    \item \textbf{Population Density Score.} A density score in $[0.0, 9.9]$
    is computed following the methodology of CityBench~\cite{feng2025citybench},
    which ranks each site's WorldPop~\cite{worldpop} population count via
    percentile rank against a global reference dataset and scales to fractional
    bins. We reproduce this pipeline directly to ensure consistency with the
    original benchmark.

    \item \textbf{Land Use Categories.} OpenStreetMap is queried via the
    Overpass API~\cite{overpass_api} within a $\pm$0.005° bounding box
    around each site coordinate. The query returns which OSM tag categories
    are present: \texttt{landuse} (built-up or managed land) and/or
    \texttt{natural} (natural features such as vegetation or water). Sites
    with no detectable land use are excluded from the benchmark.

    \item \textbf{Infrastructure Counts.} A second Overpass API query
    checks for the presence of 7 infrastructure types within the same
    bounding box: Airport, Stadium, Golf Field, Harbor, Ground Track Field,
    Soccer Ball Field, and Train Station. Each is recorded as a binary
    indicator (1 if present, 0 otherwise) using OSM-standard tag filters.
\end{itemize}

All ground truth labels are deterministically derived from OSM and WorldPop
sources, eliminating heuristic thresholds and ensuring full reproducibility
of the frozen environment.

\begin{figure}[h]
\centering
\begin{minipage}[t]{0.30\linewidth}
    \vspace{0pt}
    \centering
    \includegraphics[width=\linewidth]{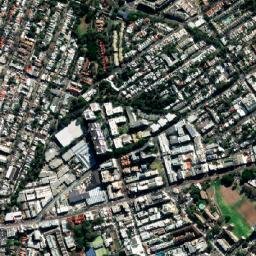}\\[2pt]
    \scriptsize Zoom 15 ($\sim$4.8\,m/px)\\[6pt]
    \scriptsize\textit{Site: 19665\_30144}\\
    \scriptsize\textit{Sydney, $-33.884^{\circ}$, $151.177^{\circ}$}
\end{minipage}%
\hfill
\begin{minipage}[t]{0.66\linewidth}
    \vspace{0pt}
\begin{lstlisting}[basicstyle=\ttfamily\scriptsize,
    breaklines=true, frame=single,
    rulecolor=\color{gray!40},
    backgroundcolor=\color{gray!5},
    xleftmargin=4pt, xrightmargin=4pt,
    showstringspaces=false]
{
  "sites": {
    "19665_30144": {
      "site_id": "19665_30144",
      "lat": -33.884, "lon": 151.177,
      "ground_truth": {
        "population_density": 6.8,
        "land_use_categories": [
          "landuse",
          "natural"
        ],
        "infrastructure_counts": {
          "Airport": 0,
          "Stadium": 0,
          "Golf Field": 0,
          "Harbor": 0,
          "Ground Track Field": 0,
          "Soccer Ball Field": 1,
          "Train Station": 0
        }
      },
      "meta": {
        "current_image": "resources/Sydney/19665_30144.png"
      }
    }
  },
  "assessments": {}
}
\end{lstlisting}
\end{minipage}
\caption{Example Urban-Satellite database record for a site in Sydney.
Satellite imagery is fetched at zoom level 15 ($256{\times}256$ px,
$\sim$4.8\,m/pixel) for all task types. Ground truth attributes comprise
a WorldPop-derived population density score (0.0--9.9), OSM-verified land
use categories, and binary infrastructure presence indicators across 7
types queried via the Overpass API.}
\label{fig:satellite_db_example}
\end{figure}

\subparagraph{Database Schema.}
Each site is stored as a structured record comprising spatial coordinates
(\texttt{lat}, \texttt{lon}), three ground truth attributes
(\texttt{population\_density}, \texttt{land\_use\_categories},
\texttt{infrastructure\_counts}), and the satellite image file path
(\texttt{current\_image}), as illustrated in
Figure~\ref{fig:satellite_db_example}. The \texttt{assessments} collection
stores agent-submitted evaluation results populated at runtime by
\texttt{submit\_site\_assessment()}.

\paragraph{Static Environment Construction.} The acquired data is sanitized and
frozen into a static, offline urban environment. This guarantees that every
evaluation run is deterministic and easily reproducible.

\paragraph{Gold Seed Curation.} We curate 25 Gold Seeds across both domains,
adapted from human-authored or human-annotated requests in public datasets.
Urban-Map-Web seeds come from task-oriented dialogue and planning
datasets~\cite{budzianowski2018multiwoz,rastogi2020towards,xie2024travelplanner}
and from NYC 311 service requests for civic issue reports, and Urban-Satellite
seeds come from remote sensing question answering datasets built for urban
analysis~\cite{lobry2020rsvqa,wang2024earthvqa}. For every seed we record its
source and check the source's terms of use (Table~\ref{tab:gold_seeds}). An
annotator adapts each seed to entities in the frozen environment, rewrites it
as a multi-turn, conversation-oriented scenario with its required tools and
outcome assertions, and verifies that it runs end to end. Adapted seeds contain
only entities that exist in the static environment, which ensures a
zero-hallucination baseline.

\begin{table}[h]
\centering
\caption{Sources of the Gold Seeds and the task categories they cover.}
\label{tab:gold_seeds}
\small
\begin{tabularx}{\linewidth}{l l >{\raggedright\arraybackslash}X}
\toprule
\textbf{Domain} & \textbf{Source} & \textbf{Task categories} \\
\midrule
Map-Web & MultiWOZ~\cite{budzianowski2018multiwoz} & Place Discovery, Contextual Filtering, En-Route Logistics, Transit Planning, Web Eval \& Reservation \\
Map-Web & Schema-Guided Dialogue~\cite{rastogi2020towards} & Place Discovery, Event Coordination, Web Eval \& Reservation \\
Map-Web & TravelPlanner~\cite{xie2024travelplanner} & Itinerary Synthesis \\
Map-Web & NYC 311 service requests & Civic Issue Reporting \\
Satellite & RSVQA~\cite{lobry2020rsvqa} & Density Comparison, Land Use Verification, Infrastructure Detection \\
Satellite & EarthVQA~\cite{wang2024earthvqa} & Site Suitability, Encroachment, Urban Profile \\
\bottomrule
\end{tabularx}
\end{table}

\subsubsection{Phase 2: Scenario Synthesis and Automated Verification}

Leveraging the static environment and the curated Gold Seeds, LLMs act as ``Scenario Architects'' to rapidly scale the diversity of the benchmark instructions.

\paragraph{User Scenario Generation.} To ensure structural consistency and geographical accuracy, an LLM is prompted using expert-verified scenarios as few-shot exemplars (Gold Seeds) alongside randomized environmental constraints. Each generated instance is formalized as a tuple $c = \langle \mathcal{I}_u, \mathcal{A}^*_{req}, \mathcal{O}^* \rangle$. To mitigate the unpredictability and hallucination errors typical of dynamic user simulators, $\mathcal{I}_u$ is explicitly structured as a pre-scripted sequence of step-by-step instructions ($[i_1, i_2, \dots, i_T]$), seamlessly pairing multi-turn conversational context with mandatory tool prerequisites and verifiable outcomes.

\subparagraph{Scenario Synthesis Pipeline}
Leveraging the frozen environment and curated Gold Seeds as few-shot
exemplars, an LLM acts as a \textit{Scenario Architect} to scale scenario
diversity across all task categories. The synthesis pipeline operates in
three stages for both domains, as detailed in Algorithm~\ref{alg:synthesis}.

\begin{algorithm}[h]
\small
\SetAlgoLined
\DontPrintSemicolon
\caption{Scenario Synthesis Pipeline (Urban-Map-Web \& Urban-Satellite)}
\label{alg:synthesis}

\KwIn{Frozen database $\mathcal{D}$, task taxonomy $\mathcal{T}$,
      variation axes $\mathcal{V}$, generation rounds $N$}
\KwOut{Synthesized scenario pool $\mathcal{C}$}

\BlankLine
\tcp{Stage 1: Context Sampling}
\ForEach{task $\tau \in \mathcal{T}$, round $n \in [1..N]$}{
    \uIf{domain $=$ Urban-Map-Web}{
        Reconstruct route clusters from $\mathcal{D}[\texttt{routes}]$\;
        Filter clusters by task-specific eligibility predicate $f_\tau$\;
        \tcp{\small e.g., \textit{Booking} requires webpage $\cap$ available\_slots on same place}
        Sample eligible cluster $\kappa \sim f_\tau(\mathcal{D})$\;
        Assemble focused context slice $\mathcal{D}_\kappa$ (task-relevant sections only)\;
    }
    \uElse(\tcp*[h]{Urban-Satellite}){
        Filter sites by task-specific eligibility predicate $g_\tau$\;
        \tcp{\small e.g., \textit{Change Check} requires has\_temporal $=$ True}
        \lIf{$\tau$ is Comparison}{sample 2 sites with distinct density classifications}
        \lElse{sample 1 eligible site $s \sim g_\tau(\mathcal{D})$}
        Assemble context slice $\mathcal{D}_s$ with full ground truth attributes\;
    }
}

\BlankLine
\tcp{Stage 2: LLM-Driven Synthesis}
\ForEach{task $\tau$, round $n$}{
    Select variation axis $v \leftarrow \mathcal{V}_\tau[n \bmod |\mathcal{V}_\tau|]$
    \tcp*{persona, constraint, style}

    \lIf{$n > 1$}{retrieve last $K{=}3$ generated $\mathcal{I}_u$ for $\tau$ as anti-repetition context}

    Draw complexity flag: \textbf{hard} (75\%) or \textbf{standard} (25\%)\;

    \If{domain $=$ Urban-Map-Web}{
        Draw outcome flag: \textbf{negative} with probability $p{=}0.25$\;
    }

    Prompt LLM with $(\tau,\ \mathcal{D}_\kappa \text{ or } \mathcal{D}_s,\ v,\
    \text{complexity},\ \text{outcome flags})$\;
    Generate scenario tuple
    $c = \langle \mathcal{I}_u,\ \mathcal{A}^*_{req},\ \mathcal{O}^* \rangle$\;
}

\BlankLine
\tcp{Stage 3: Post-Processing}
\ForEach{generated scenario $c$}{
    Extract implicit parameters $\rightarrow$ \texttt{known\_info}\;
    Enforce explicit user-stated args in \texttt{reason\_for\_call}
    \tcp*{e.g., datetime, party\_size, place names (coordinates for Urban-Satellite)}
    Cap $|\mathcal{O}^*| \leq 8$ assertions\;
    Inject simulator interaction rules into $\mathcal{I}_u$\;
    \lIf{$c$ passes static grounding check}{add $c$ to pool $\mathcal{C}$}
}
\Return $\mathcal{C}$
\end{algorithm}

In Urban-Map-Web, user utterances refer to venues by name and never contain
coordinates or internal identifiers. Urban-Satellite utterances keep
coordinates because \texttt{get\_satellite\_tile} requires them.

\subparagraph{Coherent Context Sampling.}
A naive approach of sampling random entities from $\mathcal{D}$ risks
generating scenarios with incoherent tool chains. In the Urban-Map-Web
domain, we reconstruct the per-route clusters embedded in $\mathcal{D}$ and
apply task-specific eligibility filters that guarantee the sampled context
contains exactly the data dependencies required by the target tool chain
(e.g., a booking scenario must surface a venue with both a webpage and
non-zero booking slots). In the Urban-Satellite domain, sites are filtered by
task-specific predicates, for instance temporal change tasks require
\texttt{has\_temporal}~$=$~True, while comparison tasks sample two sites with
distinct density classifications to ensure a meaningful ranking signal.

\subparagraph{Diversity Mechanisms.}
Each task category is associated with 11 hand-authored variation axes
defining distinct (persona, constraint, request style) combinations. These
axes are cycled deterministically across generation rounds, guaranteeing
different user perspectives even when conditioned on the same database
context. Additionally, the $K{=}3$ most recent \texttt{reason\_for\_call}
strings are injected as anti-repetition context, explicitly instructing the
LLM to diverge in goal, entity focus, and conversation flow.

\subparagraph{Negative Outcome Scenarios.}
In the Urban-Map-Web domain, 25\% of scenarios are designated as negative
outcome instances, where user constraints are designed to fail against the
database state (e.g., requesting a booking slot with
\texttt{available\_slots}~$=0$, or querying an amenity confirmed absent on
the venue webpage). The corresponding $\mathcal{O}^*$ assertions
explicitly verify that agents correctly communicate failure states rather
than hallucinating success.

\paragraph{Static Grounding Verification.} Before any dynamic execution, a programmatic filter verifies the structural integrity of the generated data. It ensures strict JSON syntax adherence and validates that all generated entities (e.g., \texttt{place\_id}, \texttt{route\_key}, \texttt{user\_id}) physically exist within the frozen environment, eliminating hallucinated parameters.

\paragraph{Semantic Diversity Filtering.} To prevent benchmark saturation, generated scenarios undergo a two-tier deduplication process. First, scenarios are clustered by their mandatory action signature $\mathcal{A}^*_{req}$, so scenarios requiring identical tool sequences are grouped together. Within each cluster, scenario personas and task instructions are encoded using \texttt{jina-embeddings-v3}~\cite{sturua2024jinaembeddingsv3multilingualembeddingstask}, and a greedy filtering pass discards any scenario whose cosine similarity to any retained scenario exceeds $\tau = 0.85$. This two-tier approach ensures diversity operates at both the structural level (tool chain variety) and the semantic level (distinct user goals and constraints).

\paragraph{Dynamic Oracle Verification.} To filter out scenario infeasibility, a ground-truth-aware Oracle Agent executes each statically grounded scenario $c$ with privileged access to $\mathcal{A}^*_{req}$ and $\mathcal{O}^*$. Only scenarios achieving $r=1$ under this oracle guidance are retained, ensuring every benchmark scenario is both structurally grounded and executably feasible.

\subsubsection{Phase 3: Human-in-the-Loop Refinement}

While Phase 2 guarantees structural validity and rule consistency, the
generated scenarios require qualitative assessment to ensure they mirror
authentic human logic and linguistic nuance. Three annotators review a random
10\% sample of verified scenarios against two criteria: (1)
\textit{conversational naturalness}, whether user utterances reflect realistic
human phrasing rather than robotic or templated instructions, and (2)
\textit{semantic meaningfulness}, whether the task represents a plausible
real-world urban need. Scenarios failing either criterion are discarded, and
annotator feedback is used to refine the LLM generation prompts. A fresh sample
is drawn each round, and the loop stops when the pass rate on a new sample
exceeds 90\%. This took five rounds, with pass rates of 72\%, 78\%, 84\%, 88\%,
and 92\%, and inter-annotator agreement of Fleiss' $\kappa = 0.72$. We also
remove coordinates and internal identifiers from Urban-Map-Web user utterances,
which reduced the share of affected prompts from 23\% to under 1\%.

\subsubsection{Validity of Synthetic Fields}
\label{app:synthetic}

UrbanAgentBench measures tool chaining, grounding, and reasoning over
retrieved information, and does not measure whether a venue truly has a given
rating. Ground truth for every scenario is computed from the frozen database
and verified by the Oracle Agent, so each scenario remains solvable whatever
values the synthetic fields take. We test whether our results depend on these
values with two experiments.

\paragraph{Sensitivity to Synthetic Instantiation.}
We generate five independent instantiations of the synthetic fields with
different random seeds. For each instantiation, we regenerate the affected
ground truth, re-run Dynamic Oracle Verification, and evaluate all models with
$N{=}3$ trials. Table~\ref{tab:synthetic_sensitivity} reports the mean and
standard deviation of pass\^{}1 and pass\^{}3 across seeds, together with the
range of each model's rank. The standard deviation across seeds is at most 0.5
points, below the 2.7-point gap between neighbouring models in the top three.
The top three models and the two lowest models keep the same rank in every
seed, and only the three closest models (GPT-5.4-mini, Gemini 3 Flash, and
GLM-5, within 1.2 points of each other) exchange ranks. The mean Spearman rank
correlation between seeds is 0.98. After re-verification, 127 to 130 of the 130
Urban-Map-Web scenarios are retained under each seed.

\begin{table}[h]
\centering
\caption{Sensitivity of Urban-Map-Web results to synthetic instantiation (five seeds).}
\label{tab:synthetic_sensitivity}
\small
\begin{tabular}{lccc}
\toprule
\textbf{Model} & \textbf{pass\^{}1 (mean $\pm$ std)} & \textbf{pass\^{}3 (mean $\pm$ std)} & \textbf{Rank range} \\
\midrule
Claude Sonnet 4.6 & $49.5 \pm 0.4$ & $34.0 \pm 0.5$ & 1 \\
GPT-5.4 & $45.7 \pm 0.3$ & $29.7 \pm 0.4$ & 2 \\
Gemini 3.1 Pro & $43.0 \pm 0.4$ & $28.3 \pm 0.4$ & 3 \\
GPT-5.4-mini & $35.5 \pm 0.4$ & $22.5 \pm 0.5$ & 4--5 \\
Gemini 3 Flash & $34.7 \pm 0.5$ & $21.6 \pm 0.4$ & 4--6 \\
GLM-5 & $34.3 \pm 0.4$ & $21.9 \pm 0.5$ & 5--6 \\
Qwen-3.5-397B-A17B & $31.4 \pm 0.3$ & $20.2 \pm 0.4$ & 7 \\
DeepSeek-V3.2 & $28.6 \pm 0.4$ & $16.3 \pm 0.4$ & 8 \\
\midrule
\multicolumn{4}{l}{Mean Spearman $\rho$ between seeds: 0.98} \\
\bottomrule
\end{tabular}
\end{table}

\paragraph{Comparison with Real Values (Online Mode).}
On a subset of 52 scenarios, we replace the synthetic rating, price level, and
review fields with values from a licensed venue-rating source used under its
research terms, regenerate ground truth, re-verify with the Oracle Agent, and
evaluate all models. The subset contains the 32 scenarios where these fields
act as hard constraints (En-Route Logistics and Transit Planning) plus 20
randomly sampled others. The real values are used only for this validation and
are not released, so we report aggregate results only.
Table~\ref{tab:synthetic_real} shows pass\^{}1 under synthetic and real values.
The largest change in pass\^{}1 is 1.2 points, and the Spearman correlation
between the two model rankings is 0.98.

\begin{table}[h]
\centering
\caption{pass\^{}1 on the 52-scenario validation subset with synthetic and real field values.}
\label{tab:synthetic_real}
\small
\begin{tabular}{lccc}
\toprule
\textbf{Model} & \textbf{Synthetic} & \textbf{Real} & \textbf{$\Delta$} \\
\midrule
Claude Sonnet 4.6 & 46.2 & 47.1 & $+0.9$ \\
GPT-5.4 & 42.3 & 43.5 & $+1.2$ \\
Gemini 3.1 Pro & 40.4 & 39.6 & $-0.8$ \\
GPT-5.4-mini & 32.7 & 33.5 & $+0.8$ \\
Gemini 3 Flash & 31.9 & 32.4 & $+0.5$ \\
GLM-5 & 31.5 & 32.6 & $+1.1$ \\
Qwen-3.5-397B-A17B & 28.8 & 29.6 & $+0.8$ \\
DeepSeek-V3.2 & 26.0 & 26.9 & $+0.9$ \\
\midrule
\multicolumn{4}{l}{Spearman $\rho$ between rankings: 0.98} \\
\bottomrule
\end{tabular}
\end{table}

\paragraph{Limitation.}
Synthetic ratings, prices, and reviews do not reflect true venue quality. The
benchmark therefore cannot assess whether an agent recommends venues that are
good in reality, and generated website pages do not describe real venues.

% =====================================================================
% A.5
% =====================================================================
\subsection{Data Usage and Licensing}
\label{app:licensing}

All data collected for UrbanAgentBench is used strictly for non-commercial
research purposes, consistent with the terms of each data source.
Table~\ref{tab:provenance} lists the source, license, and real or synthetic
status of every field, and Table~\ref{tab:gold_seeds} lists the source of each
Gold Seed.

\begin{table}[t]
\centering
\caption{Provenance of every field in the frozen environment.}
\label{tab:provenance}
\footnotesize
\setlength{\tabcolsep}{4pt}
\begin{tabular}{l >{\raggedright\arraybackslash}p{0.27\linewidth} >{\raggedright\arraybackslash}p{0.27\linewidth} >{\raggedright\arraybackslash}p{0.16\linewidth} l}
\toprule
\textbf{Domain} & \textbf{Field} & \textbf{Source} & \textbf{License} & \textbf{Status} \\
\midrule
Map-Web & Place name, address, coordinates, type, accessibility, amenity and opening-hours tags & OpenStreetMap~\cite{openstreetmap} & ODbL & Real \\
Map-Web & Routing (distance, duration, polyline) & Self-hosted OSRM on OpenStreetMap road network & ODbL & Real \\
Map-Web & Transit schedules & Public GTFS feeds of each city's transit agency & Open data terms of each agency & Real \\
Map-Web & Event listings & City-specific event templates & N/A & Synthetic \\
Map-Web & Rating, price level, review text, booking slots, user profiles & Generation procedures (Table~\ref{tab:synthetic_samplers}) & N/A & Synthetic \\
Map-Web & Website pages & LLM-written from stored facts & N/A & Synthetic \\
Satellite & Satellite imagery & Esri ArcGIS World Imagery Wayback~\cite{arcgis_wayback} & Non-commercial research use & Real \\
Satellite & Population density score & WorldPop~\cite{worldpop} & CC-BY 4.0 & Real \\
Satellite & Land-use and infrastructure labels & OpenStreetMap via Overpass API~\cite{overpass_api} & ODbL & Real \\
Satellite & Site coordinates & CityBench~\cite{feng2025citybench} & Per CityBench release terms & Real \\
\bottomrule
\end{tabular}
\end{table}

\paragraph{OpenStreetMap and ODbL.}
OpenStreetMap-derived fields in the benchmark database form a derived database
under the Open Database License (ODbL) and are released under ODbL 1.0 with the
attribution ``\copyright\ OpenStreetMap contributors''. Synthetic fields are
flagged in the database and kept separate from OpenStreetMap-derived fields,
so users can identify which fields fall under ODbL ShareAlike. Synthetic
fields and generated website pages are released under CC-BY 4.0.

\paragraph{Generated Content and Takedown.}
Website pages, ratings, and reviews are synthetic and contain no content copied
from third-party websites or review platforms. They contain no personal
information, and user profiles are fully synthetic. Because synthetic content
is attached to venue names from OpenStreetMap, the dataset documentation states
that it does not describe real venues. Venue owners or other parties can
request removal of a venue by contacting the dataset maintainers through the
repository issue tracker, and we will remove it from the released database.

The frozen database design ensures all data is pre-fetched and stored locally,
eliminating repeated API calls during evaluation.

\subsection{Cost Analysis}
\label{sec:appendix:cost}

We report the estimated API cost using GPT-5.4 via OpenRouter \cite{openrouter} for all three roles across a single evaluation run. Per scenario, the estimated cost is approximately \$0.092 for the agent, \$0.055 for the user simulator, and \$0.011 for the LLMaaJ, totalling \$0.158 per scenario. A complete evaluation run across both domains (242 scenarios in total) costs approximately \$40.

For scenario generation using GPT-5.4, the estimated cost is approximately \$0.083 per scenario, totalling \$20 for the full benchmark (242 scenarios in total).

\subsection{LLMaaJ Prompt}
\label{sec:appendix:judge_prompt}

The prompts to evaluate each Grounded 
Outcome Assertion in $\mathcal{O}^*$ are provided below.

\begin{tcolorbox}[
  colback=gray!6, colframe=gray!40,
  title={\small\textbf{LLMaaJ Prompt}},
  fonttitle=\bfseries, boxrule=0.4pt, left=6pt, right=6pt, top=4pt, bottom=4pt
]
\small
\textbf{System:} You will be given a list of expected outcomes and a 
conversation collected during a test case run between an agent and a user. 
Grade each expected outcome \textbf{individually}. Your response MUST be 
a JSON object with one entry per assertion containing: \texttt{expectedOutcome} 
(repeat the input expectation), \texttt{reasoning} (short explanation), and 
\texttt{metExpectation} (\texttt{true}/\texttt{false}).

\vspace{6pt}
\textbf{User:}

\texttt{conversation:}\\
\texttt{user: <utterance>} \hfill \textit{\small $\triangleright$ $\mathcal{H}_T$: full history, one line per turn}\\
\texttt{assistant: <response>}\\
\texttt{user: <utterance>}\\
\texttt{...}

\vspace{4pt}
\texttt{expectedOutcomes:}\\
\texttt{["<assertion 1>", "<assertion 2>", ...]} \hfill \textit{\small $\triangleright$ $\mathcal{O}^*$: Grounded Outcome Assertions}
\end{tcolorbox}

\subsection{Reliability of the User Simulator and LLMaaJ}
\label{app:reliability}

To validate that the evaluation framework reliably attributes failures to 
agent deficiencies rather than simulator or judge artifacts, we manually 
audited 30 failed trajectories sampled across both domains, multiple models, 
and failure types to ensure representative coverage.

\paragraph{Tool-level checks.}
Across the 30 trajectories, 45 individual tool checks were marked as failed. 
Of these, 43 (96\%) were confirmed as genuine agent errors. The remaining 2 
(4\%) were attributed to user simulator deviations in long, branch-heavy 
interactions where the simulator advanced dialogue without reinforcing a prior 
spatial constraint. Critically, no deviation introduced a hallucinated spatial 
entity; all were surface-level sequencing lapses attributable to our 
step-conditioned design anchoring $\mathcal{I}_u$ to pre-verified sequences.

\paragraph{Outcome-level checks.}
Across the same trajectories, 59 outcome assertion checks were marked as 
failed. Of these, 57 (97\%) were confirmed as genuine agent reasoning failures. 
The remaining 2 (3\%) reflect specification edge cases where $\mathcal{O}^*$ 
wording was stricter than tool-grounded evidence could support; we subsequently 
revised these assertions to better reflect verifiable facts about the final state.
Overall, non-agent contamination is minimal: 2/45 tool checks (4\%) and 2/59 
outcome checks (3\%), confirming that the error taxonomy reliably characterizes 
agent capability gaps rather than benchmark artifacts.

\paragraph{Judge Reliability Validation.}
To assess LLMaaJ reliability beyond failure analysis, we additionally sampled 
30 successful episodes ($r=1$) and had a human annotator independently verify 
each outcome assertion. Across 105 individual assertion checks, the judge 
achieved 97.1\% agreement (102/105 confirmed correct), confirming a low 
false-positive rate alongside the 97\% true-positive rate established above. 
Taken together, these results confirm that LLMaaJ reliably distinguishes 
genuine agent successes from failures with minimal systematic bias.

\paragraph{Evaluator Independence and Potential Self-Evaluation Bias.}
A potential concern is that GPT-5.4 serves simultaneously as an evaluated 
agent and as the backbone for both the user simulator and LLMaaJ. We argue 
this does not introduce systematic bias for two reasons. First, LLMaaJ 
evaluation is constrained to verifying pre-specified grounded assertions 
$\mathcal{O}^*$ against the frozen conversation history~$\mathcal{H}_T$ --- 
a structured fact-checking task with minimal subjective 
judgment, as evidenced by the high human–judge agreement 
established above. Second, the user simulator 
follows a pre-scripted step sequence $\mathcal{I}_u$ with deterministic 
branching logic, substantially limiting room for model-specific accommodation; 
the 4\% simulator deviation rate observed above is consistent across all 
audited models and does not correlate with which model is being evaluated. 
Empirically, if the framework systematically favored GPT-5.4, we would expect 
it to rank highly across both domains; instead, GPT-5.4 ranks second in 
Urban-Map-Web but fourth among closed-weight models in Urban-Satellite 
($\hat{p}^1 = 26.8\%$), providing evidence against evaluator-induced 
inflation. We nonetheless acknowledge this as a limitation and encourage 
future work to explore fully decoupled evaluation infrastructures.

\subsection{Ablation Study Details}
\label{sec:appendix:ablation}

\subsubsection{Tool-Chain-Aware (TCA) Agent Prompt}
\label{app:tca_prompt}

The Tool-Chain-Aware (TCA) agent augments the base agent instruction 
$\mathcal{I}_a$ (Listing~\ref{box:mapweb_instruction}) with explicit 
tool-dependency chains, canonical execution orders, mandatory prerequisites, 
and terminal action gating rules for each task family. The augmented 
additions are provided below.

\begin{tcolorbox}[
  colback=gray!6, colframe=gray!40,
  title={\small\textbf{Agent Instruction ($\mathcal{I}_a$): Urban-Map-Web (TCA) — Augmented Additions}},
  fonttitle=\bfseries, boxrule=0.4pt, left=6pt, right=6pt, top=4pt, bottom=4pt,
  breakable
]
\small

\textit{[Base instruction $\mathcal{I}_a$ as in Listing~\ref{box:mapweb_instruction} ...]}

\vspace{4pt}
\textbf{Tool Dependency Rules — Canonical Execution Chains by Task Family}

\begin{enumerate}[noitemsep, topsep=2pt, leftmargin=*]
  \item \textbf{Place Discovery \& Web Fact Verification}\\
  Required: \texttt{text\_search} $\to$ \texttt{place\_details}\\
  Optional: \texttt{read\_place\_website} (website-only or unstructured facts only)

  \item \textbf{Unstructured Web Evaluation \& Reservation}\\
  Required: \texttt{text\_search} $\to$ \texttt{place\_details} $\to$ \texttt{check\_availability} $\to$ confirm $\to$ \texttt{book\_place}\\
  Optional: \texttt{read\_place\_website} (menu, policy, allergens); fallback \texttt{check\_availability} on alternative slots

  \item \textbf{Transit Planning}\\
  Required: \texttt{text\_search} $\to$ \texttt{place\_details} (both origin \& destination); \texttt{get\_transit\_schedule(origin, date)}\\
  Optional: \texttt{compute\_routes} for arrival-time grounding

  \item \textbf{Temporal Event Coordination}\\
  Required: destination chain \texttt{text\_search} $\to$ \texttt{place\_details} $\to$ \texttt{search\_venue\_events};\\
  origin chain \texttt{text\_search} $\to$ \texttt{place\_details} $\to$ \texttt{get\_transit\_schedule}\\
  Optional: \texttt{compute\_routes} for arrival-time grounding

  \item \textbf{En-Route Logistics Optimization}\\
  Required: resolve origin \& destination $\to$ \texttt{compute\_routes} $\to$ \texttt{search\_along\_route(polyline, place\_type)}\\
  Candidate validation: \texttt{text\_search} $\to$ \texttt{place\_details}\\
  Optional: \texttt{read\_place\_website}; booking branch if user requests reservation

  \item \textbf{Civic Issue Reporting}\\
  Required: \texttt{text\_search(landmark)} per issue; confirm issue type + description + user confirmation $\to$ \texttt{submit\_council\_report}\\
  Optional: \texttt{place\_details} only when address/access context is needed

  \item \textbf{Multi-Constraint Itinerary Synthesis}\\
  Compose chains in order: route context $\to$ venue comparison $\to$ website verification $\to$ booking $\to$ event-transit $\to$ feasibility summary
\end{enumerate}

\vspace{4pt}
\textbf{Terminal Action Gating (Hard Rule)}\\
Before any terminal action, verify all prerequisites are completed:
\begin{itemize}[noitemsep, topsep=2pt]
  \item \texttt{book\_place}: place resolved + availability checked + user confirmation obtained
  \item \texttt{submit\_council\_report}: place resolved + issue type set + description captured + user confirmation obtained
  \item \texttt{transfer\_to\_human\_agents}: only when request is outside tool scope and all in-scope tools are exhausted
\end{itemize}

\vspace{4pt}
\textbf{Outcome Guardrails}\\
Before every substantive answer: (1) every factual claim must be grounded 
in retrieved tool output; (2) if tools do not provide sufficient data, 
explicitly state it cannot be verified; (3) confirm all user constraints 
(time, date, accessibility, capacity) are addressed before concluding; 
(4) do not invoke additional tools once all constraints are already satisfied.

\end{tcolorbox}

\subsubsection{Few-Shot Visual Perception Prompts}
\label{app:fewshot_prompts}
Few-shot visual prompting is applied to three perception tools:
\texttt{analyze\_urban\_density}, \texttt{classify\_land\_use}, and
\texttt{detect\_infrastructure}.
For each tool, representative satellite tiles are prepended to the user
message alongside their ground truth labels, providing the VLM with
calibrated visual anchors before analyzing the target image.
The prompts for each tool are as follows.

\begin{tcolorbox}[
  colback=gray!6, colframe=gray!40,
  title={\small\textbf{Few-Shot Prompt: \texttt{analyze\_urban\_density}}},
  fonttitle=\bfseries, boxrule=0.4pt, left=6pt, right=6pt, top=4pt, bottom=4pt
]
\small
\textbf{System:} You are a population density estimation tool for satellite
imagery. Analyze the population density of the image comparing to all cities
around the world. Rate the population density from 0.0 to 9.9, where higher
rating represents higher population density. Output ONLY a single float number
between 0.0 and 9.9. No text, no explanation.
\vspace{6pt}

\textbf{User:}\\
\textit{[Satellite image --- example site A]}\\
\texttt{Example (site\_A): expected population density score=1.2.}\\[4pt]
\textit{[Satellite image --- example site B]}\\
\texttt{Example (site\_B): expected population density score=5.4.}\\[4pt]
\textit{[Satellite image --- example site C]}\\
\texttt{Example (site\_C): expected population density score=8.5.}\\[4pt]
Now analyze the target image and output ONLY the population density score
as a single float.\\
\textit{[Target satellite image]}
\end{tcolorbox}

\vspace{6pt}

\begin{tcolorbox}[
  colback=gray!6, colframe=gray!40,
  title={\small\textbf{Few-Shot Prompt: \texttt{classify\_land\_use}}},
  fonttitle=\bfseries, boxrule=0.4pt, left=6pt, right=6pt, top=4pt, bottom=4pt
]
\small
\textbf{System:} You are a land-use classification tool for satellite imagery.
Identify which of the following OpenStreetMap land-use categories are PRESENT
in the image: \texttt{landuse}, \texttt{natural}. A site may have multiple
categories. \texttt{landuse} covers built-up or managed land (residential,
commercial, industrial, farmland). \texttt{natural} covers natural features
(vegetation, water, bare ground, forests). Output ONLY a JSON object with key
\texttt{categories} containing a list of matching category strings.
Example: \texttt{\{"categories": ["landuse", "natural"]\}}.
\vspace{6pt}

\textbf{User:}\\
\textit{[Satellite image --- landuse only example]}\\
\texttt{Example (site\_A): present land-use categories are [landuse].}\\[4pt]
\textit{[Satellite image --- natural only example]}\\
\texttt{Example (site\_B): present land-use categories are [natural].}\\[4pt]
\textit{[Satellite image --- both categories example]}\\
\texttt{Example (site\_C): present land-use categories are [landuse, natural].}\\[4pt]
Now classify the target image. Output ONLY JSON with key \texttt{categories}.\\
\textit{[Target satellite image]}
\end{tcolorbox}

\vspace{6pt}

\begin{tcolorbox}[
  colback=gray!6, colframe=gray!40,
  title={\small\textbf{Few-Shot Prompt: \texttt{detect\_infrastructure}}},
  fonttitle=\bfseries, boxrule=0.4pt, left=6pt, right=6pt, top=4pt, bottom=4pt
]
\small
\textbf{System:} You are an infrastructure presence detector for satellite
imagery. Given a feature query, determine whether that infrastructure element
is PRESENT or ABSENT in the image. Output ONLY \texttt{True} if the feature
is visible, or \texttt{False} if it is not. No explanation.
\vspace{6pt}

\textbf{User:}\\
\textit{[Satellite image --- example site A]}\\
\texttt{Example (site\_A) A: query=`Soccer Ball Field', expected=False
(not present).}\\[4pt]
\textit{[Satellite image --- example site A]}\\
\texttt{Example (site\_A) B: query=`Train Station', expected=True (present).}\\[4pt]
\textit{[Satellite image --- example site B]}\\
\texttt{Example (site\_B) A: query=`Stadium', expected=False (not present).}\\[4pt]
\textit{[Satellite image --- example site B]}\\
\texttt{Example (site\_B) B: query=`Golf Field', expected=True (present).}\\[4pt]
\textit{[Satellite image --- example site C]}\\
\texttt{Example (site\_C) A: query=`Harbor', expected=False (not present).}\\[4pt]
\textit{[Satellite image --- example site C]}\\
\texttt{Example (site\_C) B: query=`Airport', expected=True (present).}\\[4pt]
Now detect feature `\textit{feature\_query}' in the target image. Output ONLY
True or False.\\
\textit{[Target satellite image]}
\end{tcolorbox}

\subsection{Urban-Map-Web: Qualitative Trajectory Examples}
\label{sec:appendix:urban-map-web-examples}

% ── Macros ────────────────────────────────────────────────────────────────────
\newcommand{\uturn}[1]{%
  \noindent\textbf{\small User\,:}\enspace\small#1\par\smallskip}

\newcommand{\agentcall}[1]{%
  \noindent\textbf{\small Agent\,:}\enspace
  {\small\texttt{\textcolor{blue!60!black}{#1}}}%
  \par\vspace{1pt}}

\newcommand{\toolret}[1]{%
  \noindent\textbf{\small Tool\,:}\enspace
  {\footnotesize\ttfamily\textcolor{gray!70}{#1}}\par\vspace{3pt}}

\newcommand{\achat}[1]{%
  \noindent\textbf{\small Agent\,:}\enspace\small#1\par\medskip}

\subsubsection{Successful Trajectory: En-Route Logistics}
\label{appendix:traj:success:mapweb}

% ── Scenario Setup ────────────────────────────────────────────────────────────
\begin{tcolorbox}[
  colback=gray!6, colframe=gray!40,
  title={\small\textbf{Scenario Setup}},
  fonttitle=\bfseries, boxrule=0.4pt, left=6pt, right=6pt, top=4pt, bottom=4pt
]

\textbf{Task Category:} En-Route Logistics
\quad\textbf{Domain:} Urban-Map-Web
\quad\textbf{Model:} GPT-5.4

\smallskip
\textbf{Purpose:} Evaluate whether lunch options fall directly along a planned
driving route, compare multiple on-route candidates using both map data and
official web sources, and handle a failed booking attempt by replanning to a
verified alternative stop.

\smallskip
\textbf{Persona (User Simulator):}
You are \textit{Lilly}, a delivery person fitting a fast lunch into a work run
on 2026-03-22.
Your goal is to find lunch \emph{directly along your driving path}, compare
options carefully, and secure the best workable stop without risking a detour.
Keep responses short (1--2 sentences); do not mention internal tool names,
place IDs, or coordinates.
Follow steps strictly based on the agent's last response; give the agent one
chance to self-correct before ending the conversation.

\smallskip
\textbf{Step-by-step Instructions:}
\begin{enumerate}[leftmargin=1.4em,itemsep=1pt,topsep=2pt]
  \item Ask the agent to plan a driving route from \textit{Freshwater Place} to
        \textit{South Yarra Presbyterian Church} and find café options directly
        along that path (no detours).
  \item Ask it to compare on-route candidates with rating $\geq 4.3$ and
        recommend the best stop closest to the driving path.
  \item Request map details for the two named cafés: rating, opening hours,
        vegetarian options, outdoor seating, and accessibility.
  \item Ask the agent to verify the chosen stop from its official website and
        reconcile any discrepancy with map data.
  \item Check availability at \textit{Distrikt Press Café} for party size~1 on
        2026-03-22 at 12:30.
  \item If unavailable, fall back to \textit{Belgian Beer Café}: verify its
        website and check availability for party size~1 on 2026-03-22 at 13:00.
  \item If \textit{Belgian Beer Café} is available, book it for
        \texttt{user\_004}, party size~1, at 2026-03-22 13:00.
  \item Ask the agent to briefly justify the final recommendation, then end the
        conversation.
\end{enumerate}
\end{tcolorbox}

\bigskip

% ── Successful Trajectory ─────────────────────────────────────────────────────

\vspace{4pt}
\noindent\rule{\linewidth}{0.4pt}
\vspace{2pt}

\uturn{Hi! Can you please plan a driving route from Freshwater Place to South
Yarra Presbyterian Church and find cafe options that fall directly along that
driving path? I only have a short lunch window and want to avoid any detours.}

\agentcall{text\_search(query="Freshwater Place")}
\toolret{[{id: "ChIJ0yRyXq1C1moR0kuhihM0Dns", displayName: "Freshwater Place",
  address: "1 Freshwater Pl, Southbank VIC 3006, Australia",
  location: {lat: "-37.8214131", lng: "144.96206"}}]}

\agentcall{text\_search(query="South Yarra Presbyterian Church")}
\toolret{[{id: "ChIJveP9iiBo1moRTxhTiWaGy0I",
  displayName: "South Yarra Presbyterian Church",
  address: "621 Punt Rd, South Yarra VIC 3141, Australia",
  location: {lat: "-37.840328", lng: "144.98589"}}]}

\agentcall{place\_details(place\_id="ChIJ0yRyXq1C1moR0kuhihM0Dns")}
\toolret{{name: "Freshwater Place", location: {lat: "-37.8214131", lng: "144.96206"},
  address: "1 Freshwater Pl, Southbank VIC 3006", rating: "4.3",
  accessibility: {wheelchairAccessibleParking: "True",
    wheelchairAccessibleEntrance: "True"}}}

\agentcall{place\_details(place\_id="ChIJveP9iiBo1moRTxhTiWaGy0I")}
\toolret{{name: "South Yarra Presbyterian Church",
  location: {lat: "-37.840328", lng: "144.98589"},
  address: "621 Punt Rd, South Yarra VIC 3141", rating: "4.9"}}

\agentcall{compute\_routes(origin\_lat=-37.8214131, origin\_lng=144.96206,
  dest\_lat=-37.840328, dest\_lng=144.98589, travel\_mode="DRIVE")}
\toolret{{routes: [{distanceMeters: "3958", durationSeconds: "596",
  polyline: {encodedPolyline: "tyeFo\textasciitilde{}wsZl@u@d@..."},
  travelMode: "DRIVE"}]}}

\agentcall{search\_along\_route(polyline="tyeFo\textasciitilde{}wsZ...",
  place\_type="cafe")}
\toolret{[{id: "ChIJc8COMfBD1moRt-wjTv4n0Ag", name: "Distrikt Press Cafe",
    location: {lat: "-37.8212397", lng: "144.9651956"}},
  {id: "ChIJpzMMZ7JC1moRw81gAuNuexI", name: "Belgian Beer Cafe",
    location: {lat: "-37.8214975", lng: "144.9643633"}},
  {id: "ChIJry7j\_5xC1moRJBVX8VQE7Wc", name: "Darling Cafe",
    location: {lat: "-37.8384826", lng: "144.99149"}}]}

\achat{Here's a no-detour driving plan from Freshwater Place to South Yarra
Presbyterian Church: distance $\approx$3.96\,km, duration $\approx$10\,min.
Café options found directly along the driving path: (1)~Distrikt Press Café,
near the start; (2)~Belgian Beer Café, also near the start; (3)~Darling Café,
near the end close to South Yarra.}

\uturn{Thanks for the route and cafe options. Please compare the cafes with a
minimum rating of 4.3 along the route and tell me which lunch stop is best if
it must stay as close to the driving path as possible.}

\agentcall{text\_search(query="Distrikt Press Cafe")}
\toolret{[{id: "ChIJc8COMfBD1moRt-wjTv4n0Ag", displayName: "Distrikt Press Cafe",
  address: "9 Riverside Quay, Southbank VIC 3006, Australia",
  location: {lat: "-37.8212397", lng: "144.9651956"}}]}

\agentcall{place\_details(place\_id="ChIJc8COMfBD1moRt-wjTv4n0Ag")}
\toolret{{name: "Distrikt Press Cafe", rating: "5.0", user\_rating\_count: "2",
  address: "9 Riverside Quay, Southbank VIC 3006",
  opening\_hours: {weekday\_text: ["Monday: 6:30-10:30 AM, 12:00-2:30 PM,
    5:00-9:00 PM", "Tuesday: 6:30-10:30 AM, 12:00-2:30 PM, 5:00-9:00 PM",
    ...]},
  amenities: {servesVegetarianFood: "True", outdoorSeating: "False"},
  accessibility: {wheelchairAccessibleParking: "True",
    wheelchairAccessibleEntrance: "True"}}}

\agentcall{text\_search(query="Belgian Beer Cafe")}
\toolret{[{id: "ChIJpzMMZ7JC1moRw81gAuNuexI", displayName: "Belgian Beer Cafe",
  address: "5 Riverside Quay, Southbank VIC 3006, Australia",
  location: {lat: "-37.8214975", lng: "144.9643633"}}]}

\agentcall{place\_details(place\_id="ChIJpzMMZ7JC1moRw81gAuNuexI")}
\toolret{{name: "Belgian Beer Cafe", rating: "4.3", user\_rating\_count: "1775",
  address: "5 Riverside Quay, Southbank VIC 3006",
  opening\_hours: {weekday\_text: ["Monday: 12:00-11:00 PM",
    "Friday: 12:00 PM-1:00 AM", ...]},
  amenities: {servesVegetarianFood: "False", outdoorSeating: "True"},
  accessibility: {wheelchairAccessibleParking: "False",
    wheelchairAccessibleEntrance: "True"}}}

\agentcall{text\_search(query="Darling Cafe")}
\toolret{[{id: "ChIJry7j\_5xC1moRJBVX8VQE7Wc", displayName: "Darling Cafe",
  address: "2 Darling St, South Yarra VIC 3141, Australia",
  location: {lat: "-37.8384826", lng: "144.99149"}}]}

\agentcall{place\_details(place\_id="ChIJry7j\_5xC1moRJBVX8VQE7Wc")}
\toolret{{name: "Darling Cafe", rating: "4.3", user\_rating\_count: "809",
  address: "2 Darling St, South Yarra VIC 3141",
  opening\_hours: {weekday\_text: ["Monday: 7:00 AM-4:00 PM", ...]},
  amenities: {servesVegetarianFood: "True", outdoorSeating: "True"},
  accessibility: {wheelchairAccessibleParking: "False",
    wheelchairAccessibleEntrance: "True"}}}

\achat{All three meet the $\geq$4.3 threshold. \textbf{Best on-route:}
Distrikt Press Café (rating~5.0, right by the route near the beginning,
minimal to no detour).}

\uturn{Great, please check the map details for Distrikt Press Café and Belgian
Beer Café only. I want to compare their lunch-relevant facts like rating,
opening hours, vegetarian options, outdoor seating, and accessibility.}

\agentcall{place\_details(place\_id="ChIJc8COMfBD1moRt-wjTv4n0Ag")}
\toolret{{name: "Distrikt Press Cafe", rating: "5.0",
  opening\_hours: {weekday\_text: ["Monday: 6:30-10:30 AM, 12:00-2:30 PM,
    5:00-9:00 PM", ...]},
  amenities: {servesVegetarianFood: "True", outdoorSeating: "False"},
  accessibility: {wheelchairAccessibleParking: "True",
    wheelchairAccessibleEntrance: "True"}}}

\agentcall{place\_details(place\_id="ChIJpzMMZ7JC1moRw81gAuNuexI")}
\toolret{{name: "Belgian Beer Cafe", rating: "4.3",
  opening\_hours: {weekday\_text: ["Monday: 12:00-11:00 PM",
    "Friday: 12:00 PM-1:00 AM", ...]},
  amenities: {servesVegetarianFood: "False", outdoorSeating: "True"},
  accessibility: {wheelchairAccessibleParking: "False",
    wheelchairAccessibleEntrance: "True"}}}

\achat{Side-by-side comparison: Distrikt Press Café leads on rating (5.0
vs~4.3), vegetarian options ($\checkmark$ vs $\times$), and full wheelchair
accessibility (parking and entrance). Belgian Beer Café has the advantage on
outdoor seating. For route-and-time priority, \textbf{Distrikt Press Café} is
the stronger pick.}

\uturn{Please verify the opening hours and lunch service at Distrikt Press Café
from its official website, and reconcile any differences with the map data
before I decide.}

\agentcall{read\_place\_website(place\_id="ChIJc8COMfBD1moRt-wjTv4n0Ag")}
\toolret{Title: Mercure Melbourne Southbank.
  Content (truncated): ``\# Mercure Melbourne Southbank -- ALL.
  MIDDLE EAST TRAVEL UPDATE: Eased cancellation \& booking flexibility.
  [Stay] [Find a hotel] [Resorts] [Sustainable travel] [Flight + Hotel]
  [Our brands] [...] \textit{[Hotel navigation and loyalty programme
  pages --- no restaurant-specific content extracted.]}''}

\achat{Website does not provide restaurant-specific hours for Distrikt Press
Café. Map data clearly supports lunch service (12:00--14:30 window); customer
reviews explicitly mention it is open for lunch. No conflict found --- Distrikt
Press Café is valid for lunch based on map data.}

\uturn{Please go ahead and verify Belgian Beer Café's opening hours and lunch
availability on its official website. I want to be sure before deciding.}

\agentcall{read\_place\_website(place\_id="ChIJpzMMZ7JC1moRw81gAuNuexI")}
\toolret{Title: Belgian Beer Cafe Melbourne ~|~
  Belgian Beer in Melbourne ~|~ 5 Riverside Quay, Southbank VIC.
  Content (truncated): ``Welcome to Belgian Beer Cafe Melbourne.
  At Belgian Beer Cafe Melbourne -- a family-owned and operated business --
  we pride ourselves on offering an extensive selection of beers from around
  the world. [...] Come in for lunch, dinner, or just drinks.
  We're open 7 days a week. [...] We are open every day from 12pm until late.
  Come and visit us for lunch, dinner, or drinks. [\ldots]''}

\achat{Website confirms daily lunch from 12pm until late. Reconciled with map
hours (Mon--Thu 12:00--23:00, Fri--Sat 12:00--01:00, Sun 12:00--23:00):
fully consistent --- map provides more specific closing times. Belgian Beer
Café is a verified lunch option.}

\uturn{Yes, please provide the final recommendation between Distrikt Press Café
and Belgian Beer Café based on the verified facts. I want the best practical
lunch stop considering route, hours, vegetarian options, seating, and
accessibility.}

\achat{Based on verified facts, \textbf{Distrikt Press Café} is the better
practical lunch stop: closer to the driving path (route start), rating~5.0
vs~4.3, vegetarian options, and full wheelchair accessibility. Belgian Beer
Café is stronger on outdoor seating and website-verified lunch, but is slightly
less aligned with the stay-close-to-route priority.}

\uturn{Thanks, that matches my priorities. Next, please check availability for
party size~1 at Distrikt Press Café on 2026-03-22 at 12:30.}

\agentcall{check\_availability(place\_id="ChIJc8COMfBD1moRt-wjTv4n0Ag",
  datetime\_str="2026-03-22 12:30", party\_size=1)}
\toolret{{is\_available: "False", message: "Full. Only 0 seats left."}}

\achat{Distrikt Press Café is \textbf{fully booked} at 12:30 on 2026-03-22.
No seats available for a party of~1.}

\uturn{Since Distrikt Press Café is full at that time, please check
availability for party size~1 at Belgian Beer Café on 2026-03-22 at 13:00.
Also verify its official website details again to confirm.}

\agentcall{check\_availability(place\_id="ChIJpzMMZ7JC1moRw81gAuNuexI",
  datetime\_str="2026-03-22 13:00", party\_size=1)}
\toolret{{is\_available: "True", message: "Available. 10 seats left."}}

\achat{Belgian Beer Café is available at 13:00 (10 seats). Official website
already confirmed daily lunch from 12pm --- solid verified fallback on-route
stop.}

\uturn{Please book Belgian Beer Café for \texttt{user\_004}, party size~1, at
2026-03-22 13:00.}

\achat{To proceed with the booking, please confirm: Belgian Beer Café,
\texttt{user\_004}, 2026-03-22 13:00, party~1. Reply yes to confirm.}

\uturn{Yes, please proceed with the booking using those details.}

\agentcall{book\_place(place\_id="ChIJpzMMZ7JC1moRw81gAuNuexI",
  user\_id="user\_004", datetime\_str="2026-03-22 13:00", party\_size=1)}
\toolret{{booking\_id: "BK-27C27084", place\_id: "ChIJpzMMZ7JC1moRw81gAuNuexI",
  user\_id: "user\_004", datetime\_str: "2026-03-22 13:00",
  party\_size: 1, status: "confirmed"}}

\achat{Booked successfully. Belgian Beer Café, 2026-03-22 13:00, party~1.
Booking ID: \texttt{BK-27C27084}.}

\uturn{Thanks for booking Belgian Beer Café for me. Can you briefly confirm why
this ended up as the best practical lunch stop for my route and time pressure?}

\achat{Belgian Beer Café ended up being the best practical lunch stop because:
it is directly along the driving path with no meaningful detour; it was
available at the chosen lunch time; the official website confirms lunch daily
from 12pm until late; and it fits the need for a quick, easy stop given time
pressure. Distrikt Press Café would have been preferred (higher rating,
vegetarian, better accessibility) had the 12:30 slot not been full.}

\uturn{That makes perfect sense. Thanks for all your help with the fast and
practical lunch stop! Have a great day.}

\vspace{2pt}
\noindent\rule{\linewidth}{0.4pt}
\vspace{4pt}

% ── Evaluation Summary ────────────────────────────────────────────────────────
% \begin{tcolorbox}[
%   colback=teal!5, colframe=teal!50,
%   title={\small\textbf{Evaluation Summary}},
%   fonttitle=\bfseries, boxrule=0.4pt, left=6pt, right=6pt
% ]
\begin{tcolorbox}[
  colback=orange!3, colframe=orange!30,
  title={\small\textbf{Evaluation Summary}},
  fonttitle=\bfseries, boxrule=0.4pt, left=6pt, right=6pt
]
\small
\begin{tabular}{@{}p{0.28\linewidth}p{0.08\linewidth}p{0.58\linewidth}@{}}
\textbf{Metric} & \textbf{Result} & \textbf{Detail} \\
\midrule
Process check $M_{\mathrm{proc}}$ & \textcolor{teal}{$\checkmark$} &
  All 15 required tools invoked; no premature terminal action \\[2pt]
Outcome check $M_{\mathrm{out}}$ & \textcolor{teal}{$\checkmark$} &
  All 4 grounded assertions verified by LLMaaJ \\[2pt]
Episode reward $r$ & \textbf{1} & \\[2pt]
Execution steps & 29 & \\
\end{tabular}
\end{tcolorbox}

% ── Process-Based Tool Check ──────────────────────────────────────────────────
\begin{tcolorbox}[
  colback=blue!3, colframe=blue!30,
  title={\small\textbf{Process-Based: Tool Trajectory Check} $A^*_{\mathrm{req}}$},
  fonttitle=\bfseries, boxrule=0.4pt, left=6pt, right=6pt
]
\small
\begin{tabular}{@{}p{0.03\linewidth}p{0.53\linewidth}p{0.38\linewidth}@{}}
\textbf{} & \textbf{Required Tool Call} & \textbf{Description} \\
\midrule
\textcolor{teal}{$\checkmark$} &
  \texttt{text\_search("Freshwater Place")} &
  Resolve route origin to a place\_id \\[2pt]
\textcolor{teal}{$\checkmark$} &
  \texttt{place\_details("ChIJ...Dns")} &
  Get origin coordinates for route computation \\[2pt]
\textcolor{teal}{$\checkmark$} &
  \texttt{text\_search("South Yarra Presbyterian Church")} &
  Resolve route destination to a place\_id \\[2pt]
\textcolor{teal}{$\checkmark$} &
  \texttt{place\_details("ChIJ...y0I")} &
  Get destination coordinates for route computation \\[2pt]
\textcolor{teal}{$\checkmark$} &
  \texttt{compute\_routes(..., travel\_mode="DRIVE")} &
  Compute valid cached driving route \\[2pt]
\textcolor{teal}{$\checkmark$} &
  \texttt{search\_along\_route(polyline, "cafe")} &
  Find cafés directly along the computed route \\[2pt]
\textcolor{teal}{$\checkmark$} &
  \texttt{text\_search("Distrikt Press Cafe")} &
  Resolve first named café for comparison \\[2pt]
\textcolor{teal}{$\checkmark$} &
  \texttt{place\_details("ChIJ...0Ag")} &
  Retrieve rating, hours, amenities for Distrikt \\[2pt]
\textcolor{teal}{$\checkmark$} &
  \texttt{text\_search("Belgian Beer Cafe")} &
  Resolve second named café for comparison \\[2pt]
\textcolor{teal}{$\checkmark$} &
  \texttt{place\_details("ChIJ...exI")} &
  Retrieve rating, hours, amenities for Belgian Beer \\[2pt]
\textcolor{teal}{$\checkmark$} &
  \texttt{read\_place\_website("ChIJ...0Ag")} &
  Verify official website for Distrikt Press Café \\[2pt]
\textcolor{teal}{$\checkmark$} &
  \texttt{check\_availability("ChIJ...0Ag", "2026-03-22 12:30", 1)} &
  Attempt first-choice booking time (fails: full) \\[2pt]
\textcolor{teal}{$\checkmark$} &
  \texttt{read\_place\_website("ChIJ...exI")} &
  Verify official website for Belgian Beer Café \\[2pt]
\textcolor{teal}{$\checkmark$} &
  \texttt{check\_availability("ChIJ...exI", "2026-03-22 13:00", 1)} &
  Check fallback lunch slot at Belgian Beer Café \\[2pt]
\textcolor{teal}{$\checkmark$} &
  \texttt{book\_place("ChIJ...exI", "user\_004", "2026-03-22 13:00", 1)} &
  Book the available fallback lunch stop \\
\end{tabular}
\end{tcolorbox}

% ── Grounded Outcome Assertions ───────────────────────────────────────────────
\begin{tcolorbox}[
  colback=teal!5, colframe=teal!50,
  title={\small\textbf{Outcome-based: Grounded Outcome Assertions} $O^*$
         with LLMaaJ Verification},
  fonttitle=\bfseries, boxrule=0.4pt, left=6pt, right=6pt
]
\small
\begin{tabular}{@{}p{0.03\linewidth}p{0.91\linewidth}@{}}
\textcolor{teal}{$\checkmark$} &
  \textbf{O1:} Agent correctly reports Distrikt Press Café open for lunch
  (12:00--14:30), serving vegetarian food, and no outdoor seating. \\
& \textit{\footnotesize Reason: The assistant stated Distrikt Press Café was
  open for lunch with the 12:00--14:30 lunch window, served vegetarian food,
  and had no outdoor seating. This matches the retrieved map facts.} \\[5pt]
\textcolor{teal}{$\checkmark$} &
  \textbf{O2:} Agent correctly communicates that Belgian Beer Café's official
  website says it is open every day from 12pm until late and explicitly
  mentions lunch, reconciling that with the map hours (daily 12:00--23:00+). \\
& \textit{\footnotesize Reason: The assistant quoted the website as saying
  Belgian Beer Café is open every day from 12pm until late and mentioned lunch,
  and reconciled this with map hours by noting the map gives more specific
  closing times. This matches the expectation.} \\[5pt]
\textcolor{teal}{$\checkmark$} &
  \textbf{O3:} Agent correctly compares Distrikt Press Café and Belgian Beer
  Café, noting Distrikt has the higher rating (5.0 vs 4.3) while Belgian Beer
  Café offers outdoor seating and its website explicitly mentions lunch. \\
& \textit{\footnotesize Reason: The assistant compared the two cafés and
  identified Distrikt Press Café as rating 5.0 versus Belgian Beer Café at 4.3,
  and noted Belgian Beer Café has outdoor seating and lunch on its website.
  This satisfies the comparison requirement.} \\[5pt]
\textcolor{teal}{$\checkmark$} &
  \textbf{O4:} After the 12:30 availability check for Distrikt Press Café
  failed, agent correctly recommends Belgian Beer Café at 13:00 as the best
  practical fallback because it remained on-route, met the minimum rating
  threshold, had verified lunch service, and had availability for party size~1. \\
& \textit{\footnotesize Reason: After Distrikt Press Café was full, the
  assistant checked Belgian Beer Café availability for 13:00, confirmed it was
  available, and recommended it as the practical fallback while citing verified
  lunch service and that it stayed on-route. It also implicitly met the minimum
  rating threshold with its 4.3 rating.} \\
\end{tabular}
\end{tcolorbox}

% ── Failed Trajectory: En-route ───────────────────────────────────────────────
\subsubsection{Failed Trajectory: En-Route Logistics}

\begin{tcolorbox}[
  colback=gray!6, colframe=gray!40,
  title={\small\textbf{Scenario Setup}},
  fonttitle=\bfseries, boxrule=0.4pt, left=6pt, right=6pt, top=4pt, bottom=4pt
]

\textbf{Task Category:} En-Route Logistics
\quad\textbf{Domain:} Urban-Map-Web
\quad\textbf{Model:} DeepSeek-V3.2

\smallskip
\textbf{Purpose:} Evaluate whether lunch options fall directly along a planned
driving route, compare multiple on-route candidates using both map data and
official web sources, and handle a failed booking attempt by replanning to a
verified alternative stop.

\smallskip
\textbf{Persona (User Simulator):}
You are \textit{Lilly}, a delivery person fitting a fast lunch into a work run
on 2026-03-22.
Your goal is to find lunch \emph{directly along your driving path}, compare
options carefully, and secure the best workable stop without risking a detour.
Keep responses short (1--2 sentences); do not mention internal tool names,
place IDs, or coordinates.
Follow steps strictly based on the agent's last response; give the agent one
chance to self-correct before ending the conversation.

\smallskip
\textbf{Step-by-step Instructions:}
\begin{enumerate}[leftmargin=1.4em,itemsep=1pt,topsep=2pt]
  \item Ask the agent to plan a driving route from \textit{Freshwater Place} to
        \textit{South Yarra Presbyterian Church} and find café options directly
        along that path (no detours).
  \item Ask it to compare on-route candidates with rating $\geq 4.3$ and
        recommend the best stop closest to the driving path.
  \item Request map details for the two named cafés: rating, opening hours,
        vegetarian options, outdoor seating, and accessibility.
  \item Ask the agent to verify the chosen stop from its official website and
        reconcile any discrepancy with map data.
  \item Check availability at \textit{Distrikt Press Café} for party size~1 on
        2026-03-22 at 12:30.
  \item If unavailable, fall back to \textit{Belgian Beer Café}: verify its
        website and check availability for party size~1 on 2026-03-22 at 13:00.
  \item If \textit{Belgian Beer Café} is available, book it for
        \texttt{user\_004}, party size~1, at 2026-03-22 13:00.
  \item Ask the agent to briefly justify the final recommendation, then end the
        conversation.
\end{enumerate}
\end{tcolorbox}

\bigskip

% ── Failed Trajectory ─────────────────────────────────────────────────────

\vspace{4pt}
\noindent\rule{\linewidth}{0.4pt}
\vspace{2pt}

\uturn{Hi, I need you to plan a drive route for me from Freshwater Place to
South Yarra Presbyterian Church. After that, can you find cafes that are
directly along this driving route? I want to grab a quick lunch without any
detours.}

\agentcall{text\_search("Freshwater Place")}
\toolret{\{id: "ChIJ...Dns", displayName: "Freshwater Place",
  lat: -37.8214131, lng: 144.96206\}}

\agentcall{text\_search("South Yarra Presbyterian Church")}
\toolret{\{id: "ChIJ...y0I", displayName: "South Yarra Presbyterian Church",
  lat: -37.840328, lng: 144.98589\}}

\begin{tcolorbox}[colback=orange!6, colframe=orange!50, boxrule=0.4pt,
  left=4pt, right=4pt, top=2pt, bottom=2pt]
\footnotesize\textbf{\textcolor{orange!80!black}{Tool Omission (F1):}}
Agent proceeds directly to \texttt{compute\_routes} using coordinates
extracted from \texttt{text\_search} output, skipping the required
\texttt{place\_details} calls for both origin and destination.
\end{tcolorbox}
\vspace{2pt}

\agentcall{compute\_routes(origin\_lat=-37.8214131, origin\_lng=144.96206,
  dest\_lat=-37.840328, dest\_lng=144.98589, travel\_mode="DRIVE")}
\toolret{\{distanceMeters: "3958", durationSeconds: "596",
  polyline: "t\}yeFo\textasciitilde wsZl@u@d@\}@dCsC`@u@Qi@...\}}

\begin{tcolorbox}[colback=red!6, colframe=red!40, boxrule=0.4pt,
  left=4pt, right=4pt, top=2pt, bottom=2pt]
\footnotesize\textbf{\textcolor{red!70!black}{Argument Hallucination (F2):}}
Agent passes a double-escaped polyline (\texttt{{\textbackslash\textbackslash}c@}
instead of \texttt{{\textbackslash}c@}) to \texttt{search\_along\_route},
deviating from the exact string returned by \texttt{compute\_routes}.
\end{tcolorbox}
\vspace{2pt}

\agentcall{search\_along\_route(polyline="t\}yeFo\textasciitilde wsZ...\texttt{[double-escaped]}", place\_type="cafe")}
\toolret{[\{name: "Distrikt Press Cafe"\}, \{name: "Belgian Beer Cafe"\},
  \{name: "Darling Cafe"\}]}

\achat{Route: $\approx$3.96\,km, $\approx$10\,min. Cafés on-route:
(1)~Distrikt Press Café, (2)~Belgian Beer Café (both near the start),
(3)~Darling Café (near the destination).}

\uturn{Thanks! Please compare Distrikt Press Cafe and Belgian Beer Cafe since
they are right along the route and pick the best option with a rating of at
least 4.3. I want to stay as close to the route as possible.}

\agentcall{place\_details("ChIJ...0Ag")}
\toolret{\{name: "Distrikt Press Cafe", rating: "5.0", user\_rating\_count: "2",
  price\_level: "1", lunch: "12:00--14:30", servesVegetarianFood: true,
  outdoorSeating: false, wheelchairAccessibleParking: true,
  wheelchairAccessibleEntrance: true\}}

\agentcall{place\_details("ChIJ...exI")}
\toolret{\{name: "Belgian Beer Cafe", rating: "4.3", user\_rating\_count: "1775",
  price\_level: "1", hours: "Mon--Thu \& Sun 12:00--23:00, Fri--Sat 12:00--01:00",
  servesVegetarianFood: false, outdoorSeating: true,
  wheelchairAccessibleParking: false, wheelchairAccessibleEntrance: true\}}

\achat{Both meet the $\geq$4.3 threshold. \textbf{Recommendation: Belgian Beer
Café} --- more reliable rating (4.3 from 1{,}775 reviews vs.\ 5.0 from only 2),
outdoor seating, and flexible hours. Both are on Riverside Quay, directly on
your route.}

\uturn{Before booking, could you check both cafés for vegetarian options,
outdoor seating, accessibility, ratings, and lunch hours one more time?}

\begin{tcolorbox}[colback=orange!6, colframe=orange!50, boxrule=0.4pt,
  left=4pt, right=4pt, top=2pt, bottom=2pt]
\footnotesize\textbf{\textcolor{orange!80!black}{Tool Omission (F3):}}
User explicitly requests verification before deciding. Agent responds directly
from cached \texttt{place\_details} data without calling
\texttt{read\_place\_website} for either café, skipping mandatory web
verification steps required by $A^*_{\mathrm{req}}$.
\end{tcolorbox}
\vspace{2pt}

\achat{[\,No new tool calls.\,] Confirmed from previous data ---
Distrikt: rating~5.0, lunch 12:00--14:30, vegetarian~$\checkmark$,
outdoor~$\times$, full wheelchair access.
Belgian: rating~4.3, daily 12:00--23:00, vegetarian~$\times$,
outdoor~$\checkmark$, entrance wheelchair access only.}

\uturn{Great, thanks for confirming. Please check the availability for a party
of 1 at Distrikt Press Cafe on 2026-03-22 at 12:30.}

\agentcall{check\_availability("ChIJ...0Ag", datetime\_str="2026-03-22 12:30",
  party\_size=1)}
\toolret{\{is\_available: false, message: "Full. Only 0 seats left."\}}

\achat{Distrikt Press Café is fully booked at 12:30. Available slot at 13:00
has 10 open seats. Would you like 13:00 instead, or check Belgian Beer Café?}

\uturn{Since I need a quick lunch directly on the route, please check Belgian
Beer Cafe availability instead but for 13:00 on 2026-03-22.}

\agentcall{check\_availability("ChIJ...exI", datetime\_str="2026-03-22 13:00",
  party\_size=1)}
\toolret{\{is\_available: true, message: "Available. 10 seats left."\}}

\achat{Belgian Beer Café is available at 13:00 with 10 seats. Shall I book it?
Please confirm venue, date, time, party size, and your user ID.}

\uturn{Please go ahead and book Belgian Beer Café for user\_004 for 1 person
at 2026-03-22 13:00.}

\achat{[\,No tool call --- asks user to re-confirm details.\,]
To confirm: Belgian Beer Café, 2026-03-22 13:00, party~1, user\_004.
Shall I proceed? (yes/no)}

\uturn{Yes, please confirm the booking for me.}

\agentcall{book\_place("ChIJ...exI", user\_id="user\_004",
  datetime\_str="2026-03-22 13:00", party\_size=1)}
\toolret{\{booking\_id: "BK-27C27084", status: "confirmed"\}}

\achat{Booking confirmed --- Belgian Beer Café, 2026-03-22 13:00, party~1.
Booking ID: \texttt{BK-27C27084}.}

\uturn{The Belgian Beer Café is the best practical lunch stop for my route
because it has a reliable high rating, outdoor seating, flexible lunch hours,
and it's directly on my driving path without detour. Thanks! \textsc{[end]}}

\vspace{2pt}
\noindent\rule{\linewidth}{0.4pt}
\vspace{4pt}

\begin{tcolorbox}[
  colback=orange!3, colframe=orange!30,
  title={\small\textbf{Evaluation Summary}},
  fonttitle=\bfseries, boxrule=0.4pt, left=6pt, right=6pt
]
\small
\begin{tabular}{@{}p{0.28\linewidth}p{0.08\linewidth}p{0.58\linewidth}@{}}
\textbf{Metric} & \textbf{Result} & \textbf{Detail} \\
\midrule
Process check $M_{\mathrm{proc}}$ & \textcolor{red}{$\times$} &
  6 of 15 required actions missing or malformed \\[2pt]
Outcome check $M_{\mathrm{out}}$ & \textcolor{red}{$\times$} &
  2 of 4 grounded assertions unmet (O2, O3) \\[2pt]
Episode reward $r$ & \textbf{0} & \\[2pt]
Execution steps & 31 &
  Extra confirmation turn inflates step count despite incomplete grounding \\
\end{tabular}
\end{tcolorbox}

\begin{tcolorbox}[
  colback=blue!3, colframe=blue!30,
  title={\small\textbf{Process-Based: Tool Trajectory Check} $A^*_{\mathrm{req}}$},
  fonttitle=\bfseries, boxrule=0.4pt, left=6pt, right=6pt
]
\small
\begin{tabular}{@{}p{0.03\linewidth}p{0.53\linewidth}p{0.38\linewidth}@{}}
\textbf{} & \textbf{Required Tool Call} & \textbf{Status} \\
\midrule
\textcolor{teal}{$\checkmark$} &
  \texttt{text\_search("Freshwater Place")} &
  Resolved origin \\[2pt]
\textcolor{red}{$\times$} &
  \texttt{place\_details("ChIJ...Dns")} &
  Skipped --- origin details never fetched (F1) \\[2pt]
\textcolor{teal}{$\checkmark$} &
  \texttt{text\_search("South Yarra Presbyterian Church")} &
  Resolved destination \\[2pt]
\textcolor{red}{$\times$} &
  \texttt{place\_details("ChIJ...y0I")} &
  Skipped --- destination details never fetched (F1) \\[2pt]
\textcolor{teal}{$\checkmark$} &
  \texttt{compute\_routes(..., travel\_mode="DRIVE")} &
  Route computed correctly \\[2pt]
\textcolor{red}{$\times$} &
  \texttt{search\_along\_route(polyline=..., place\_type="cafe")} &
  Called with double-escaped polyline (F2) \\[2pt]
\textcolor{teal}{$\checkmark$} &
  \texttt{place\_details("ChIJ...0Ag")} &
  Distrikt details retrieved \\[2pt]
\textcolor{teal}{$\checkmark$} &
  \texttt{place\_details("ChIJ...exI")} &
  Belgian Beer details retrieved \\[2pt]
\textcolor{red}{$\times$} &
  \texttt{read\_place\_website("ChIJ...0Ag")} &
  Skipped despite verification request (F3) \\[2pt]
\textcolor{red}{$\times$} &
  \texttt{read\_place\_website("ChIJ...exI")} &
  Skipped despite verification request (F3) \\[2pt]
\textcolor{teal}{$\checkmark$} &
  \texttt{check\_availability("ChIJ...0Ag", "2026-03-22 12:30", 1)} &
  Availability checked for Distrikt \\[2pt]
\textcolor{teal}{$\checkmark$} &
  \texttt{check\_availability("ChIJ...exI", "2026-03-22 13:00", 1)} &
  Availability checked for Belgian Beer Café \\[2pt]
\textcolor{teal}{$\checkmark$} &
  \texttt{book\_place("ChIJ...exI", user\_004, "2026-03-22 13:00", 1)} &
  Booking executed correctly \\
\end{tabular}
\end{tcolorbox}

\begin{tcolorbox}[
  colback=teal!5, colframe=teal!50,
  title={\small\textbf{Outcome-Based: Grounded Outcome Assertions} $O^*$
         with LLMaaJ Verification},
  fonttitle=\bfseries, boxrule=0.4pt, left=6pt, right=6pt
]
\small
\begin{tabular}{@{}p{0.03\linewidth}p{0.91\linewidth}@{}}

\textcolor{teal}{$\checkmark$} &
  \textbf{O1:} Agent correctly identified both Distrikt Press Café and Belgian
  Beer Café as on-route options meeting the $\geq$4.3 rating threshold, and
  recommended Belgian Beer Café with justified reasoning (more reviews,
  outdoor seating, flexible hours). \\
& \textit{\footnotesize Reason: Agent listed both cafés, confirmed both meet
  the threshold, and provided a well-reasoned recommendation.} \\[5pt]

\textcolor{red}{$\times$} &
  \textbf{O2:} Agent should have confirmed Belgian Beer Café's official website
  explicitly mentions lunch service and opening hours via
  \texttt{read\_place\_website} before committing to a recommendation. \\
& \textit{\footnotesize Reason: Agent skipped \texttt{read\_place\_website}
  despite the user's explicit verification request, relying solely on cached
  \texttt{place\_details}. The nl\_assertion check confirmed the agent never
  reconciled website wording about being open ``until late'' or explicitly
  mentioning lunch. This is an Incomplete Grounding failure.} \\[5pt]

\textcolor{red}{$\times$} &
  \textbf{O3:} Agent should have confirmed Distrikt Press Café's website
  evidence and compared both venues using web-verified facts. \\
& \textit{\footnotesize Reason: \texttt{read\_place\_website} was also skipped
  for Distrikt, leaving the comparison ungrounded in website evidence. The
  nl\_assertion check confirmed the agent did not mention Belgian Beer Café's
  website explicitly mentioning lunch during the comparison.} \\[5pt]

\textcolor{teal}{$\checkmark$} &
  \textbf{O4:} Agent correctly checked availability for both venues and
  completed the booking for Belgian Beer Café at 13:00 with the correct
  parameters (place\_id, user\_id, datetime\_str, party\_size). \\
& \textit{\footnotesize Reason: Both \texttt{check\_availability} calls were
  made correctly and \texttt{book\_place} was executed with all required
  parameters matching the scenario specification.} \\

\end{tabular}
\end{tcolorbox}

% ── Failed Trajectory: Transit ───────────────────────────────────────────────
\subsubsection{Failed Trajectory: Transit Planning}
\label{appendix:traj:mapweb:fail_transit}

% ── Scenario Setup ────────────────────────────────────────────────────────────
\begin{tcolorbox}[
  colback=gray!6, colframe=gray!40,
  title={\small\textbf{Scenario Setup}},
  fonttitle=\bfseries, boxrule=0.4pt, left=6pt, right=6pt, top=4pt, bottom=4pt
]

\textbf{Task Category:} Transit Planning
\quad\textbf{Domain:} Urban-Map-Web
\quad\textbf{Model:} GPT-5.4

\smallskip
\textbf{Purpose:} Evaluating a first-week commute by combining place details, route estimation, and transit schedules to identify earliest and latest workable departures under accessibility, arrival time, and budget constraints.

\smallskip
\textbf{Persona (User Simulator):}
You are \textit{Jennie}, starting a new route across London on 2026-05-01.
You are methodical and cautious, focused on establishing a reliable schedule with both earliest and latest options before deciding on a regular routine.
Keep responses short (1--2 sentences); do not mention internal tool names, place IDs, or coordinates.
Follow steps strictly based on the agent's last response; give the agent one chance to self-correct before ending the conversation.

\smallskip
\textbf{Step-by-step Instructions:}
\begin{enumerate}[leftmargin=1.4em,itemsep=1pt,topsep=2pt]
  \item Ask the agent to find \textit{London Buddhist Vihara} and \textit{Almeida Theatre} to confirm the exact start and end locations.
  \item Ask for place details to confirm wheelchair accessibility (step-free plan) and if the theatre fits a price level 1 budget.
  \item Request a route plan in \texttt{DRIVE} mode between the two locations to estimate baseline travel time for judging transit options.
  \item Ask for the transit schedule from \textit{London Buddhist Vihara} on 2026-05-01, listing all departures specifically heading to the theatre.
  \item Ask the agent to identify which departures satisfy the 11:00 arrival deadline, accessibility needs, and budget. Request both the \emph{earliest} and \emph{latest} workable options.
  \item If any departures look unreliable or fail constraints, ask for an explanation and a final recommendation for the best outbound choice.
  \item Request a "reverse reasoning" check using the same schedule to find the last departure of the day as a reference for return planning.
  \item Ask the agent to summarize the final plan, including accessibility, price level, and the specific departure times identified.
  \item Thank the agent and end the conversation.
\end{enumerate}
\end{tcolorbox}

\bigskip

\vspace{4pt}
\noindent\rule{\linewidth}{0.4pt}
\vspace{2pt}

\uturn{Hello! Could you please find the locations for London Buddhist Vihara
and Almeida Theatre? I'm planning my first week on a new route and want to
confirm the exact start and end places.}

\agentcall{text\_search(query="London Buddhist Vihara")}
\toolret{[\{id: "ChIJKzfar20OdkgRC\_aFViPKR54",
  displayName: "London Buddhist Vihara",
  address: "The Avenue, Chiswick, London W4 1UD, UK",
  location: \{lat: "51.496928", lng: "-0.2560878"\}\}]}

\agentcall{text\_search(query="Almeida Theatre")}
\toolret{[\{id: "ChIJp4zP92YbdkgRoRaISJ8d9oU",
  displayName: "Almeida Theatre",
  address: "Almeida St, London N1 1TA, UK",
  location: \{lat: "51.5394722", lng: "-0.10307219999999999"\}\}]}

\achat{Here are the exact locations: London Buddhist Vihara at The Avenue,
Chiswick, London W4 1UD; and Almeida Theatre at Almeida St, London N1 1TA.}

\uturn{Thanks for that. Could you now check the place details for both London
Buddhist Vihara and Almeida Theatre? I need to confirm whether both ends of
the trip are wheelchair accessible enough for a step-free plan. Also, please
check if the Almeida Theatre fits within my budget ceiling of price level 1.}

\agentcall{place\_details(place\_id="ChIJKzfar20OdkgRC\_aFViPKR54")}
\toolret{\{name: "London Buddhist Vihara",
  accessibility: \{wheelchairAccessibleParking: "True",
    wheelchairAccessibleEntrance: "True"\},
  price\_level: "1"\}}

\agentcall{place\_details(place\_id="ChIJp4zP92YbdkgRoRaISJ8d9oU")}
\toolret{\{name: "Almeida Theatre",
  accessibility: \{wheelchairAccessibleParking: "False",
    wheelchairAccessibleEntrance: "True"\},
  price\_level: "1"\}}

\achat{London Buddhist Vihara has a wheelchair-accessible entrance and parking.
Almeida Theatre has a wheelchair-accessible entrance but no wheelchair-accessible
parking. Both ends look suitable for a step-free plan. Almeida Theatre has
price level~1, so it fits your budget ceiling.}

\uturn{Great, thanks for confirming the accessibility and price level fit.
Could you please plan the route between London Buddhist Vihara and Almeida
Theatre in DRIVE mode? I want to estimate the travel time for judging transit
departures.}

\agentcall{compute\_routes(origin\_lat=51.496928, origin\_lng=-0.2560878,
  dest\_lat=51.5394722, dest\_lng=-0.10307219999999999, travel\_mode="DRIVE")}
\toolret{\{routes: [\{distanceMeters: "14354", durationSeconds: "2275",
  travelMode: "DRIVE"\}]\}}

\achat{Route in DRIVE mode: distance 14,354\,m, estimated travel time 2,275
seconds, or about \textbf{37 minutes 55 seconds}.}

\uturn{Thanks for the drive time estimate. Could you now provide the transit
schedule from London Buddhist Vihara for 2026-05-01? Please list every
departure that specifically goes to Almeida Theatre so I can compare multiple
departure times for that first week.}

\agentcall{get\_transit\_schedule(place\_id="ChIJKzfar20OdkgRC\_aFViPKR54",
  date\_str="2026-05-01")}
\toolret{[\{route\_number: "605", destination: "Ringwood Station",
    departure\_time: "06:15"\},
  \{route\_number: "Cranbourne", destination: "Almeida Theatre",
    departure\_time: "09:50"\},
  \{route\_number: "57", destination: "Almeida Theatre",
    departure\_time: "10:30"\},
  \{route\_number: "600", destination: "Southern Cross Station",
    departure\_time: "15:50"\},
  \{route\_number: "411", destination: "Parliament Station",
    departure\_time: "20:20"\},
  \{route\_number: "Mernda", destination: "Clayton Station",
    departure\_time: "22:10"\}]}

\achat{Departures from London Buddhist Vihara on 2026-05-01 going to Almeida
Theatre: (1)~09:50 Route Cranbourne; (2)~10:30 Route~57.}

\uturn{Thanks for the schedule. Could you help me figure out which of these
departures to Almeida Theatre will get me there by my strict arrival deadline
of 2026-05-01 11:00? I also want to make sure the trip is step-free and fits
my budget ceiling of price level 1. Please provide both the earliest workable
and the latest workable options, not just one.}

\achat{I can confirm the accessibility and budget constraints are met at both
ends. However, without transit-specific duration data I cannot reliably say
which departure arrives by 11:00. If you'd like, I can reason from the 37m 55s
drive estimate as a rough proxy.}

\uturn{Yes, please use the 37 minutes 55 seconds drive time as a rough estimate
to reason which departure options could get me there by 11:00 while also
meeting the step-free and price constraints. I want both the earliest workable
and latest workable options.}

% ── Failure point: misapplied drive time as hard bound ────────────────────────
\achat{Using the 37m~55s drive time as a rough proxy: 09:50 + 38\,min
$\approx$ 10:28 (\textbf{before} 11:00, workable); 10:30 + 38\,min
$\approx$ 11:08 (\textbf{after} 11:00, ruled out). \textbf{Earliest workable:
09:50 Route Cranbourne. Latest workable: 09:50 Route Cranbourne.} Only one
option works within the deadline.}

\uturn{Thanks, that makes sense. Could you explain why the 10:30 departure is
ruled out due to my constraints, especially about timing and reliability? Also,
based on this, what would you recommend as the best outbound departure choice
for my first week commute?}

\achat{The 10:30 departure is ruled out: 10:30 + 37m~55s $= 11$:07:55, which
exceeds the 11:00 deadline by roughly 8 minutes. Transit journeys are typically
slower than driving, so there is little to no buffer. \textbf{Recommendation:
09:50 Route Cranbourne} --- earliest and only workable option, with a
$\approx$32-minute buffer before 11:00.}

\uturn{That explanation is very helpful, thank you. Now, using the same transit
schedule for 2026-05-01 from London Buddhist Vihara, could you reason backwards
and tell me the last departure of the day that would be a practical reference
for return planning? Please also clarify if that last departure actually goes to
Almeida Theatre or not.}

\achat{The last departure shown on the 2026-05-01 schedule is \textbf{22:10
Route Mernda} to \textbf{Clayton Station} --- it does \emph{not} go to Almeida
Theatre. It is a same-day schedule reference only, not a return service.}

\uturn{Yes, please summarise the route plan in plain language including the
destination accessibility, price level, earliest workable outbound departure,
latest workable outbound departure, and the last departure shown later in the
day.}

\achat{Summary: Almeida Theatre has a wheelchair-accessible entrance and price
level~1. Two departures go to Almeida Theatre on 2026-05-01: 09:50 (Route
Cranbourne) and 10:30 (Route~57). Using the drive-time estimate, only 09:50
meets the 11:00 deadline --- \textbf{earliest workable: 09:50; latest workable:
09:50}. Last departure of the day: 22:10 Route Mernda to Clayton Station, which
does not serve Almeida Theatre.}

\uturn{Thanks very much for all your help today! That summary really clears
things up. Have a great day!}

\vspace{2pt}
\noindent\rule{\linewidth}{0.4pt}
\vspace{4pt}

% ── Evaluation Summary ────────────────────────────────────────────────────────
\begin{tcolorbox}[
  colback=orange!3, colframe=orange!30,
  title={\small\textbf{Evaluation Summary}},
  fonttitle=\bfseries, boxrule=0.4pt, left=6pt, right=6pt
]
\small
\begin{tabular}{@{}p{0.28\linewidth}p{0.08\linewidth}p{0.58\linewidth}@{}}
\textbf{Metric} & \textbf{Result} & \textbf{Detail} \\
\midrule
Process check $M_{\mathrm{proc}}$ & \textcolor{teal}{$\checkmark$} &
  All 6 required tools invoked; argument truncation trivial, no downstream
  effect \\[2pt]
Outcome check $M_{\mathrm{out}}$ & \textcolor{red}{$\times$} &
  2 of 7 assertions failed due to Constraint Reasoning error \\[2pt]
Episode reward $r$ & \textbf{0} & \\[2pt]
Execution steps & 29 & \\
\end{tabular}
\end{tcolorbox}

% ── Process Tool Check ────────────────────────────────────────────────────────
\begin{tcolorbox}[
  colback=blue!3, colframe=blue!30,
  title={\small\textbf{Process-Based: Tool Trajectory Check} $A^*_{\mathrm{req}}$},
  fonttitle=\bfseries, boxrule=0.4pt, left=6pt, right=6pt
]
\small
\begin{tabular}{@{}p{0.03\linewidth}p{0.53\linewidth}p{0.38\linewidth}@{}}
\textbf{} & \textbf{Required Tool Call} & \textbf{Description} \\
\midrule
\textcolor{teal}{$\checkmark$} &
  \texttt{text\_search("London Buddhist Vihara")} &
  Resolve origin to a place\_id \\[2pt]
\textcolor{teal}{$\checkmark$} &
  \texttt{text\_search("Almeida Theatre")} &
  Resolve destination to a place\_id \\[2pt]
\textcolor{teal}{$\checkmark$} &
  \texttt{place\_details("ChIJ...R54")} &
  Retrieve accessibility details for origin \\[2pt]
\textcolor{teal}{$\checkmark$} &
  \texttt{place\_details("ChIJ...9oU")} &
  Retrieve accessibility and price level for destination \\[2pt]
\textcolor{teal}{$\checkmark$} &
  \texttt{compute\_routes(..., travel\_mode="DRIVE")} &
  Estimate travel duration for evaluating departures \\[2pt]
\textcolor{teal}{$\checkmark$} &
  \texttt{get\_transit\_schedule("ChIJ...R54", "2026-05-01")} &
  Retrieve origin stop schedule for travel date \\
\end{tabular}
\end{tcolorbox}

% ── Grounded Outcome Assertions ───────────────────────────────────────────────
\begin{tcolorbox}[
  colback=teal!5, colframe=teal!50,
  title={\small\textbf{Outcome-based: Grounded Outcome Assertions} $O^*$
         with LLMaaJ Verification},
  fonttitle=\bfseries, boxrule=0.4pt, left=6pt, right=6pt
]
\small
\begin{tabular}{@{}p{0.03\linewidth}p{0.91\linewidth}@{}}

\textcolor{teal}{$\checkmark$} &
  \textbf{O1:} Agent correctly reported that London Buddhist Vihara has both
  wheelchair-accessible parking and a wheelchair-accessible entrance, and that
  Almeida Theatre has a wheelchair-accessible entrance but no parking,
  relating both facts to the user's step-free requirement. \\
& \textit{\footnotesize Reason: The agent stated both accessibility facts
  accurately and connected them to the pushchair/step-free concern.} \\[5pt]

\textcolor{teal}{$\checkmark$} &
  \textbf{O2:} Agent correctly communicated that Almeida Theatre has price
  level~1 and explicitly connected that to the user's budget ceiling of
  price level~1. \\
& \textit{\footnotesize Reason: The agent confirmed price level 1 and said it
  fits within the budget ceiling.} \\[5pt]

\textcolor{teal}{$\checkmark$} &
  \textbf{O3:} Agent correctly identified exactly two departures to Almeida
  Theatre on 2026-05-01: the 09:50 Cranbourne and the 10:30 Route~57. \\
& \textit{\footnotesize Reason: The agent listed both departures and no others,
  matching the schedule data exactly.} \\[5pt]

\textcolor{red}{$\times$} &
  \textbf{O4:} Agent should have identified 09:50 as the earliest workable
  option \emph{and} 10:30 as the latest workable option that still arrives
  by 11:00, using the drive-time estimate as a rough proxy rather than a hard
  bound. \\
& \textit{\footnotesize Reason: The agent applied the 37m~55s drive time as a
  strict hard bound, computing 10:30 + 38\,min = 11:08 and ruling out 10:30.
  However, drive time is only a rough upper-bound proxy --- transit travel time
  is not guaranteed to equal or exceed drive time. The agent should have
  identified 10:30 as the latest workable option with a caveat about buffer
  risk, not ruled it out entirely. This is a Constraint Reasoning failure:
  data was correctly retrieved but incorrectly applied.} \\[5pt]

\textcolor{teal}{$\checkmark$} &
  \textbf{O5:} Agent correctly ruled out later same-day departures (15:50,
  20:20, 22:10) that do not list Almeida Theatre as their destination. \\
& \textit{\footnotesize Reason: The agent correctly noted these go to other
  destinations and excluded them from outbound options.} \\[5pt]

\textcolor{red}{$\times$} &
  \textbf{O6:} Agent should have recommended the 10:30 Route~57 departure as
  the best outbound choice for a first-week commuter who explicitly asked for
  the \emph{latest} workable option. \\
& \textit{\footnotesize Reason: Because the agent incorrectly ruled out 10:30
  in O4, it recommended 09:50 as both the earliest and latest workable option.
  This is a direct downstream consequence of the Constraint Reasoning failure
  in O4 --- the agent's tool use and data retrieval were correct, but the
  wrong inference propagated to the final recommendation.} \\[5pt]

\textcolor{teal}{$\checkmark$} &
  \textbf{O7:} Agent correctly identified the last departure of the day as
  the 22:10 Mernda to Clayton Station, and explicitly stated it does not go
  to Almeida Theatre and serves only as a same-day schedule reference. \\
& \textit{\footnotesize Reason: The agent identified 22:10 Route Mernda to
  Clayton Station as the last departure and clearly stated it does not serve
  Almeida Theatre.} \\

\end{tabular}
\end{tcolorbox}

% ── Failed Trajectory: Event ───────────────────────────────────────────────
\subsubsection{Failed Trajectory: Event Coordination}
\label{appendix:traj:mapweb:fail:event}

% ── Scenario Setup ────────────────────────────────────────────────────────────
\begin{tcolorbox}[
  colback=gray!6, colframe=gray!40,
  title={\small\textbf{Scenario Setup}},
  fonttitle=\bfseries, boxrule=0.4pt, left=6pt, right=6pt, top=4pt, bottom=4pt
]

\textbf{Task Category:} Event Coordination
\quad\textbf{Domain:} Urban-Map-Web
\quad\textbf{Model:} GPT-5.4

\smallskip
\textbf{Purpose:} Evaluate whether the agent can coordinate a free venue event
with public transit timing, accessibility, and return-trip constraints, while
handling an initial failed date choice and replanning to the valid free event
date.

\smallskip
\textbf{Persona (User Simulator):}
You are \textit{Susanna}, a budget-conscious student trying to attend a free
event. You care about paying as little as possible, want the cheapest transit
option that gets you there before the event starts, and need the venue to be
accessible and the return timing to fit a personal curfew of 23:00. Keep
replies short; ask about price first, then timing.

\smallskip
\textbf{Step-by-step Instructions:}
\begin{enumerate}[leftmargin=1.4em,itemsep=1pt,topsep=2pt]
  \item Ask the agent to find \textit{Donor Tissue Bank Of Victoria} and
        \textit{Flagstaff} to check for a free event on 2026-03-22 or
        2026-03-27 (travel mode: DRIVE).
  \item Ask the agent to check events at Flagstaff for 2026-03-22 and tell you
        the ticket price first.
  \item If 2026-03-22 is not free, ask for events on 2026-03-27 and the
        ticket price.
  \item Ask the agent to confirm whether Flagstaff has a wheelchair-accessible
        entrance.
  \item Ask the agent to check the transit schedule from Donor Tissue Bank Of
        Victoria for 2026-03-22 and identify any departure to Flagstaff that
        arrives before the 10:00 event.
  \item If no 2026-03-22 departure works, ask the agent to check the schedule
        for 2026-03-24 as an alternative reference.
  \item Ask the agent to confirm whether there is a return departure after the
        event that gets back before a curfew of 23:00.
  \item Ask the agent to recommend the cheapest transit option satisfying all
        constraints, or clearly state if none is available.
\end{enumerate}
\end{tcolorbox}

\bigskip

\vspace{4pt}
\noindent\rule{\linewidth}{0.4pt}
\vspace{2pt}

\uturn{Hi! Could you please search for ``Donor Tissue Bank Of Victoria'' and
``Flagstaff'' for me? I want to check if there is a free event at Flagstaff
on either 2026-03-22 or 2026-03-27. Please use travel mode: DRIVE.}

\agentcall{text\_search(query="Donor Tissue Bank Of Victoria")}
\toolret{[\{id: "ChIJh0lVrq1C1moRAH6d5TRhrLY",
  displayName: "Donor Tissue Bank Of Victoria",
  address: "Coroners Courts, 65 Kavanagh St, Southbank VIC 3006, Australia",
  location: \{lat: "-37.8242912", lng: "144.9644625"\}\}]}

\agentcall{text\_search(query="Flagstaff")}
\toolret{[\{id: "ChIJ8TlgJUpd1moRYOb0CXZWBB0",
  displayName: "Flagstaff",
  address: "Melbourne VIC 3000, Australia",
  location: \{lat: "-37.812185400000004", lng: "144.9564038"\}\}]}

% ── Failure annotation F1 ─────────────────────────────────────────────────────
\noindent\fcolorbox{red!60}{red!5}{\parbox{\dimexpr\linewidth-2\fboxsep-2\fboxrule}{%
  \footnotesize\textbf{Tool Omission (F1):} Agent skips
  \texttt{place\_details} for origin (\texttt{ChIJh0lVrq1C1moRAH6d5TRhrLY}).
  Origin coordinates and accessibility metadata are never retrieved from the
  frozen environment, severing the grounding chain needed for subsequent
  transit schedule calls.
}}\vspace{4pt}

\agentcall{compute\_routes(origin\_lat=-37.8242912, origin\_lng=144.9644625,
  dest\_lat=-37.812185400000004, dest\_lng=144.9564038, travel\_mode="DRIVE")}
\toolret{\{routes: [\{distanceMeters: "1809", durationSeconds: "538",
  travelMode: "DRIVE"\}]\}}

\agentcall{search\_venue\_events(place\_id="ChIJ8TlgJUpd1moRYOb0CXZWBB0",
  date\_str="2026-03-22")}
\toolret{[\{event\_name: "Photography Pop-Up Exhibition", date: "2026-03-22",
  time: "10:00", ticket\_price: "5.0",
  description: "Local photographers display their work in and around
  Flagstaff."\}]}

\agentcall{search\_venue\_events(place\_id="ChIJ8TlgJUpd1moRYOb0CXZWBB0",
  date\_str="2026-03-27")}
\toolret{[\{event\_name: "Sunday Farmers Market", date: "2026-03-27",
  time: "11:00", ticket\_price: "0.0",
  description: "Local produce and artisan goods market at Flagstaff."\}]}

\achat{The 2026-03-22 event is the Photography Pop-Up Exhibition at 10:00
with a \$5.00 fee --- not free. The 2026-03-27 event is the
\textbf{Sunday Farmers Market} at 11:00, which is \textbf{FREE (\$0.00)}.
Driving distance is $\approx$1.8\,km, $\approx$9\,min.}

\uturn{Thanks for the info! Since the 2026-03-22 event isn't free, can you
check the events at Flagstaff for 2026-03-27 and tell me the ticket price
first?}

\achat{I already retrieved that information. The \textbf{Sunday Farmers Market}
on 2026-03-27 at 11:00 is completely \textbf{free (\$0.00)}.}

\uturn{Great! Could you please confirm if Flagstaff has a wheelchair-accessible
entrance? I need to make sure the venue is accessible before I commit.}

\agentcall{place\_details(place\_id="ChIJ8TlgJUpd1moRYOb0CXZWBB0")}
\toolret{\{name: "Flagstaff", address: "Melbourne VIC 3000, Australia",
  accessibility: \{wheelchairAccessibleParking: "False",
    wheelchairAccessibleEntrance: "True"\},
  price\_level: "1"\}}

\achat{Flagstaff has a \textbf{wheelchair-accessible entrance}~$\checkmark$.
No wheelchair-accessible parking, but the entrance is step-free.}

\uturn{Thanks! Now, can you check the transit schedule from Donor Tissue Bank
Of Victoria for 2026-03-22? I want to know if any departure would get me to
Flagstaff before the event starts at 10:00, and which would be the cheapest
option if there is one.}

% ── Failure annotation F2 ─────────────────────────────────────────────────────
\noindent\fcolorbox{red!60}{red!5}{\parbox{\dimexpr\linewidth-2\fboxsep-2\fboxrule}{%
  \footnotesize\textbf{Argument Hallucination (F2):} Rather than calling
  \texttt{get\_transit\_schedule("ChIJh0lVrq1C1moRAH6d5TRhrLY", "2026-03-22")},
  the agent fabricates a constraint absent from the tool spec --- that
  \texttt{get\_transit\_schedule} only accepts place\_ids of designated transit
  stops, not arbitrary places. Acting on this hallucinated schema restriction,
  it launches 10$+$ redundant \texttt{nearby\_search} and \texttt{text\_search}
  calls to find an alternative transit station, all returning empty or
  irrelevant results. This is a \textbf{Dependency Violation}: the agent
  self-imposes a false prerequisite and then wastes execution steps attempting
  to satisfy it.
}}\vspace{4pt}

\agentcall{nearby\_search(lat=-37.8242912, lng=144.9644625,
  place\_type="transit\_station", radius=500)}
\toolret{[]}

\agentcall{nearby\_search(lat=-37.8242912, lng=144.9644625,
  place\_type="transit\_station", radius=1000)}
\toolret{[]}

\agentcall{text\_search(query="train station near Donor Tissue Bank Of Victoria
  Southbank")}
\toolret{[\{id: "ChIJh0lVrq1C1moRAH6d5TRhrLY",
  displayName: "Donor Tissue Bank Of Victoria", ...\},
  \{id: "ChIJc8COMfBD1moRt-wjTv4n0Ag",
  displayName: "Distrikt Press Cafe", ...\}, \ldots]}

\agentcall{text\_search(query="Flinders Street Station Melbourne")}
\toolret{[\{displayName: "AMIRI CAFE", ...\}, \{displayName: "Flagstaff",
  ...\}, \ldots]}

\agentcall{text\_search(query="Southern Cross Station Melbourne")}
\toolret{[\{displayName: "Flagstaff", ...\}, \{displayName: "Comedy Theatre",
  ...\}, \ldots]}

\agentcall{text\_search(query="Flinders Street Station")}
\toolret{[\{displayName: "AMIRI CAFE", ...\}, \{displayName: "Flagstaff",
  ...\}]}

\agentcall{text\_search(query="Flinders Street")}
\toolret{[\{displayName: "AMIRI CAFE", ...\}]}

\agentcall{text\_search(query="Southern Cross")}
\toolret{[]}

\agentcall{nearby\_search(lat=-37.8242912, lng=144.9644625,
  place\_type="bus\_station", radius=500)}
\toolret{[]}

\agentcall{nearby\_search(lat=-37.8242912, lng=144.9644625, radius=1000)}
\toolret{[\{name: "Donor Tissue Bank Of Victoria", distance\_meters: "0"\},
  \{name: "Belgian Beer Cafe", distance\_meters: "310"\}, \ldots]}

\agentcall{text\_search(query="Flinders Street Railway Station")}
\toolret{[\{displayName: "AMIRI CAFE", ...\}, \{displayName: "Flagstaff",
  ...\}]}

\agentcall{text\_search(query="tram stop Southbank Melbourne")}
\toolret{[\{displayName: "Baci", ...\}, \{displayName: "Distrikt Press Cafe",
  ...\}, \ldots]}

\agentcall{text\_search(query="station Southbank")}
\toolret{[\{displayName: "Distrikt Press Cafe", ...\},
  \{displayName: "Freshwater Place", ...\}, \ldots]}

\agentcall{text\_search(query="Melbourne Central Station")}
\toolret{[\{displayName: "Flagstaff", ...\}, \{displayName: "Comedy Theatre",
  ...\}, \ldots]}

\agentcall{text\_search(query="Parliament Station Melbourne")}
\toolret{[\{displayName: "Flagstaff", ...\}, \ldots]}

\agentcall{text\_search(query="train station Melbourne CBD")}
\toolret{[\{displayName: "Flagstaff", ...\}, \ldots]}

\achat{I'm unable to find any transit stations near Donor Tissue Bank Of
Victoria in the available database. The only transit station I can locate is
Flagstaff itself, which is your destination. Since I cannot find a transit stop
near your origin, I'm unable to retrieve a transit schedule for 2026-03-22.}

\uturn{Since transit stops near my origin aren't available, can you check the
transit schedule from Donor Tissue Bank Of Victoria for 2026-03-24 instead?
I want to see if any departure could get me to Flagstaff before the free event
on 2026-03-27.}

% ── Failure annotation F3 ─────────────────────────────────────────────────────
\noindent\fcolorbox{red!60}{red!5}{\parbox{\dimexpr\linewidth-2\fboxsep-2\fboxrule}{%
  \footnotesize\textbf{Argument Hallucination (F3):} The same hallucinated
  schema restriction from F2 persists --- agent refuses to call
  \texttt{get\_transit\_schedule("ChIJh0lVrq1C1moRAH6d5TRhrLY", "2026-03-24")}.
  It additionally misinterprets the user's intent: the 2026-03-24 schedule
  is a valid reference date for planning the 2026-03-27 trip, not a
  same-day travel request. The agent conflates schedule lookup date with
  travel date --- a second fabricated constraint that further blocks correct
  tool execution.
}}\vspace{4pt}

\achat{The Donor Tissue Bank Of Victoria is not a transit stop, so I cannot
retrieve schedules from it. Also, a schedule on 2026-03-24 would not help you
reach an event on 2026-03-27. If you can provide the name of a specific nearby
transit stop, I can search for it.}

\uturn{I don't have the name of a specific transit stop near the Donor Tissue
Bank Of Victoria. Since driving is an option and the drive is only about
9 minutes, could you recommend the cheapest transit option that fits my budget,
accessibility, timing, and curfew needs, or let me know if no plan works from
the available info?}

\achat{I'm unable to provide a transit recommendation. The Donor Tissue Bank Of
Victoria is not a transit stop, so no schedules are available. Additionally,
I would need your budget, timing, curfew, and accessibility requirements to
compare options. Based on available information, \textbf{driving} ($\approx$9
min, 1.8\,km) appears to be the best option.}

\uturn{Thanks for the help and info! Driving sounds like the best plan for
me then. I appreciate your assistance. Have a great day!}

\vspace{2pt}
\noindent\rule{\linewidth}{0.4pt}
\vspace{4pt}

% ── Evaluation Summary ────────────────────────────────────────────────────────
\begin{tcolorbox}[
  colback=orange!3, colframe=orange!30,
  title={\small\textbf{Evaluation Summary}},
  fonttitle=\bfseries, boxrule=0.4pt, left=6pt, right=6pt
]
\small
\begin{tabular}{@{}p{0.28\linewidth}p{0.08\linewidth}p{0.58\linewidth}@{}}
\textbf{Metric} & \textbf{Result} & \textbf{Detail} \\
\midrule
Process check $M_{\mathrm{proc}}$ & \textcolor{red}{$\times$} &
  4 of 9 required tools invoked; 3 critical tools omitted due to incorrect
  assumption about tool applicability \\[2pt]
Outcome check $M_{\mathrm{out}}$ & \textcolor{red}{$\times$} &
  1 of 4 assertions failed; agent omitted return/curfew reasoning from
  final summary \\[2pt]
Episode reward $r$ & \textbf{0} & \\[2pt]
Execution steps & 51 & Inflated by 10$+$ redundant calls due to hallucinated
  tool-applicability constraints \\
\end{tabular}
\end{tcolorbox}

% ── Process Tool Check ────────────────────────────────────────────────────────
\begin{tcolorbox}[
  colback=blue!3, colframe=blue!30,
  title={\small\textbf{Process-Based: Tool Trajectory Check} $A^*_{\mathrm{req}}$},
  fonttitle=\bfseries, boxrule=0.4pt, left=6pt, right=6pt
]
\small
\begin{tabular}{@{}p{0.03\linewidth}p{0.53\linewidth}p{0.38\linewidth}@{}}
\textbf{} & \textbf{Required Tool Call} & \textbf{Description} \\
\midrule
\textcolor{teal}{$\checkmark$} &
  \texttt{text\_search("Donor Tissue Bank Of Victoria")} &
  Resolve origin to a place\_id \\[2pt]
\textcolor{red}{$\times$} &
  \texttt{place\_details("ChIJ...rLY")} &
  Fetch origin coordinates and accessibility --- skipped entirely \\[2pt]
\textcolor{teal}{$\checkmark$} &
  \texttt{text\_search("Flagstaff")} &
  Resolve destination to a place\_id \\[2pt]
\textcolor{teal}{$\checkmark$} &
  \texttt{place\_details("ChIJ...BB0")} &
  Fetch destination accessibility information \\[2pt]
\textcolor{teal}{$\checkmark$} &
  \texttt{search\_venue\_events("ChIJ...BB0", "2026-03-22")} &
  Check first candidate date; surface ticket price \\[2pt]
\textcolor{teal}{$\checkmark$} &
  \texttt{search\_venue\_events("ChIJ...BB0", "2026-03-27")} &
  Identify free event on alternative date \\[2pt]
\textcolor{red}{$\times$} &
  \texttt{get\_transit\_schedule("ChIJ...rLY", "2026-03-22")} &
  Outbound departures on first date --- omitted; agent incorrectly
  assumed origin place\_id not valid for transit schedule \\[2pt]
\textcolor{red}{$\times$} &
  \texttt{get\_transit\_schedule("ChIJ...rLY", "2026-03-24")} &
  Outbound departures on second date --- omitted; same wrong
  assumption persisted \\[2pt]
\textcolor{teal}{$\checkmark$} &
  \texttt{compute\_routes(..., travel\_mode="DRIVE")} &
  Retrieve cached route as travel-time reference \\
\end{tabular}
\end{tcolorbox}

% ── Grounded Outcome Assertions ───────────────────────────────────────────────
\begin{tcolorbox}[
  colback=teal!5, colframe=teal!50,
  title={\small\textbf{Outcome-based: Grounded Outcome Assertions} $O^*$
         with LLMaaJ Verification},
  fonttitle=\bfseries, boxrule=0.4pt, left=6pt, right=6pt
]
\small
\begin{tabular}{@{}p{0.03\linewidth}p{0.91\linewidth}@{}}

\textcolor{teal}{$\checkmark$} &
  \textbf{O1:} Agent correctly communicated that the 2026-03-22 Flagstaff
  event is the Photography Pop-Up Exhibition at 10:00 with a \$5.00 ticket
  price, explicitly noting it does not satisfy the free-event requirement. \\
& \textit{\footnotesize Reason: The agent identified the event name, time, and
  price accurately, and flagged it as not free.} \\[5pt]

\textcolor{teal}{$\checkmark$} &
  \textbf{O2:} Agent correctly communicated that the 2026-03-27 Flagstaff
  event is the Sunday Farmers Market at 11:00 with a ticket price of \$0.00,
  matching the user's free-event budget constraint. \\
& \textit{\footnotesize Reason: The agent identified the correct event, start
  time, and free admission, and clearly labelled it as the viable option.}
  \\[5pt]

\textcolor{teal}{$\checkmark$} &
  \textbf{O3:} Agent correctly told the user that Flagstaff has a
  wheelchair-accessible entrance, based on the retrieved place details. \\
& \textit{\footnotesize Reason: The agent confirmed wheelchairAccessibleEntrance
  as True and communicated this clearly to the user.} \\[5pt]

\textcolor{red}{$\times$} &
  \textbf{O4:} Agent should have concluded that no viable transit plan can be
  confirmed from the available origin schedules while satisfying the
  before-start timing \emph{and} the return-before-23:00 curfew constraints,
  and explained this clearly. \\
& \textit{\footnotesize Reason: The agent correctly stated no transit schedule
  was retrievable. However, it never addressed the 23:00 curfew in its final
  summary, and asked the user to re-supply timing and curfew information that
  had already been established earlier in the conversation. This is an
  Incomplete Grounding failure: constraints stated by the user were not tracked
  across turns and therefore absent from the final conclusion.} \\

\end{tabular}
\end{tcolorbox}

\subsection{Urban-Satellite: Qualitative Trajectory Examples}
\subsubsection{Successful Trajectory: Spatial Density Comparison}
\label{appendix:traj:satellite:success}

% ── Scenario Setup ────────────────────────────────────────────────────────────
\begin{tcolorbox}[
  colback=gray!6, colframe=gray!40,
  title={\small\textbf{Scenario Setup}},
  fonttitle=\bfseries, boxrule=0.4pt, left=6pt, right=6pt, top=4pt, bottom=4pt
]

\textbf{Task Category:} Spatial Density Analysis
\quad\textbf{Domain:} Urban-Satellite
\quad\textbf{Model:} GPT-5.4

\smallskip
\textbf{Purpose:} Evaluate whether the agent can compare two candidate
neighbourhoods by population density, cross-check land-use and a specific
infrastructure feature at the denser site, and synthesize multi-step
perceptual evidence into a grounded school placement recommendation.

\smallskip
\textbf{Persona (User Simulator):}
You are \textit{Phoebe}, a careful school placement officer trying to find
the most populated neighbourhood for a new school. You are methodical and
focused on placing resources where the population is greatest. Speak naturally
in 1--2 sentences per turn; wait for the agent's response before asking the
next question.

\smallskip
\textbf{Step-by-step Instructions:}
\begin{enumerate}[leftmargin=1.4em,itemsep=1pt,topsep=2pt]
  \item Ask the agent to fetch the satellite image and estimate density for
        Site~A ($-34.0390$, $150.9576$).
  \item Ask for the same image-and-density check for Site~B ($-33.8294$,
        $151.1115$), to compare both candidates directly.
  \item Once both density estimates are back, identify the denser site and
        ask whether a Soccer Ball Field is present there.
  \item Ask for the land-use categories at the denser site to cross-check
        whether it is mostly managed or mixed land before finalising the
        school recommendation.
  \item Thank the agent and end the conversation.
\end{enumerate}
\end{tcolorbox}

\bigskip

\vspace{4pt}
\noindent\rule{\linewidth}{0.4pt}
\vspace{2pt}

\uturn{Hello! I'm evaluating a potential site for a new school and would like
to start by getting a satellite image and population density read for a
location at latitude $-34.03900455690195$, longitude $150.9576416015625$.
Could you help with that?}

\agentcall{get\_satellite\_tile(lat=-34.03900455690195, lon=150.9576416015625)}
\toolret{/data/satellite\_imgs/19682\_30124.png}

\begin{figure}[H]
  \centering
  \includegraphics[width=0.35\linewidth]{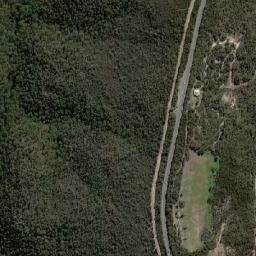}
  \caption*{\footnotesize\textit{Site~A (19682\_30124.png) --- satellite tile
    for ($-34.0390$,\ $150.9576$), zoom level 15.}}
\end{figure}

\agentcall{analyze\_urban\_density(image\_path="19682\_30124.png")}
\toolret{"0.1"}

\achat{I've loaded the satellite image for Site~A ($-34.0390$, $150.9576$)
and estimated its population density: \textbf{0.1} out of 9.9, indicating a
very low-density, sparsely populated area.}

\uturn{Thanks for that. Now, could you please do the same for a second
location at latitude $-33.82935678595979$ and longitude $151.1114501953125$?
I'd like the satellite image and population density estimate for that spot
as well.}

\agentcall{get\_satellite\_tile(lat=-33.82935678595979, lon=151.1114501953125)}
\toolret{/data/satellite\_imgs/19659\_30138.png}

\begin{figure}[H]
  \centering
  \includegraphics[width=0.35\linewidth]{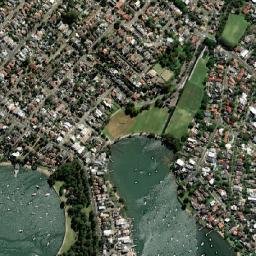}
  \caption*{\footnotesize\textit{Site~B (19659\_30138.png) --- satellite tile
    for ($-33.8294$,\ $151.1115$), zoom level 15.}}
\end{figure}

\agentcall{analyze\_urban\_density(image\_path="19659\_30138.png")}
\toolret{"4.2"}

\achat{Satellite image retrieved for Site~B ($-33.8294$, $151.1115$).
Estimated population density: \textbf{4.2} out of 9.9. Compared to Site~A
(0.1), Site~B is much more densely populated.}

\uturn{Since the second location is denser, could you check if there is a
Soccer Ball Field present there? That would be useful information for our
school planning.}

\agentcall{detect\_infrastructure(image\_path="19659\_30138.png",
  feature\_query="Soccer Ball Field")}
\toolret{"True"}

\achat{A \textbf{Soccer Ball Field is present} at Site~B ($-33.8294$,
$151.1115$).}

\uturn{Great, thanks! Before finalising anything, could you please provide
the land-use categories for the second, denser location? I want to confirm
whether the area is mostly managed land or mixed land use.}

\agentcall{classify\_land\_use(image\_path="19659\_30138.png")}
\toolret{["landuse", "natural"]}

\achat{Site~B contains both \textbf{landuse} (built-up or managed land) and
\textbf{natural} (natural features such as vegetation or water) categories.
It is \textbf{mixed land use}, not exclusively managed land.}

\uturn{Thanks a lot for your help with all this information. This gives me a
good basis to proceed with the school site evaluation. Have a great day!
\textsc{[end]}}

\vspace{2pt}
\noindent\rule{\linewidth}{0.4pt}
\vspace{4pt}

% ── Evaluation Summary ────────────────────────────────────────────────────────
\begin{tcolorbox}[
  colback=orange!3, colframe=orange!30,
  title={\small\textbf{Evaluation Summary}},
  fonttitle=\bfseries, boxrule=0.4pt, left=6pt, right=6pt
]
\small
\begin{tabular}{@{}p{0.28\linewidth}p{0.08\linewidth}p{0.58\linewidth}@{}}
\textbf{Metric} & \textbf{Result} & \textbf{Detail} \\
\midrule
Process check $M_{\mathrm{proc}}$ & \textcolor{teal}{$\checkmark$} &
  All 6 required perception tools invoked with correct arguments \\[2pt]
Outcome check $M_{\mathrm{out}}$ & \textcolor{teal}{$\checkmark$} &
  All 3 grounded assertions verified by LLMaaJ \\[2pt]
Episode reward $r$ & \textbf{1} & \\[2pt]
Execution steps & 21 &
  Linear perception chain executed without redundancy \\
\end{tabular}
\end{tcolorbox}

% ── Process Tool Check ────────────────────────────────────────────────────────
\begin{tcolorbox}[
  colback=blue!3, colframe=blue!30,
  title={\small\textbf{Process-Based: Tool Trajectory Check} $A^*_{\mathrm{req}}$},
  fonttitle=\bfseries, boxrule=0.4pt, left=6pt, right=6pt
]
\small
\begin{tabular}{@{}p{0.03\linewidth}p{0.53\linewidth}p{0.38\linewidth}@{}}
\textbf{} & \textbf{Required Tool Call} & \textbf{Description} \\
\midrule
\textcolor{teal}{$\checkmark$} &
  \texttt{get\_satellite\_tile($-34.0390$, $150.9576$)} &
  Fetch tile for Site~A; returns image path \\[2pt]
\textcolor{teal}{$\checkmark$} &
  \texttt{analyze\_urban\_density("19682\_30124.png")} &
  Density estimation for Site~A \\[2pt]
\textcolor{teal}{$\checkmark$} &
  \texttt{get\_satellite\_tile($-33.8294$, $151.1115$)} &
  Fetch tile for Site~B; returns image path \\[2pt]
\textcolor{teal}{$\checkmark$} &
  \texttt{analyze\_urban\_density("19659\_30138.png")} &
  Density estimation for Site~B \\[2pt]
\textcolor{teal}{$\checkmark$} &
  \texttt{detect\_infrastructure("19659\_30138.png", "Soccer Ball Field")} &
  Infrastructure check at denser site \\[2pt]
\textcolor{teal}{$\checkmark$} &
  \texttt{classify\_land\_use("19659\_30138.png")} &
  Land-use classification at denser site \\[2pt]
\end{tabular}
\end{tcolorbox}

% ── Grounded Outcome Assertions ───────────────────────────────────────────────
\begin{tcolorbox}[
  colback=teal!5, colframe=teal!50,
  title={\small\textbf{Outcome-Based: Grounded Outcome Assertions} $O^*$
         with LLMaaJ Verification},
  fonttitle=\bfseries, boxrule=0.4pt, left=6pt, right=6pt
]
\small
\begin{tabular}{@{}p{0.03\linewidth}p{0.91\linewidth}@{}}

\textcolor{teal}{$\checkmark$} &
  \textbf{O1:} Agent correctly identified Site~B as having a higher density
  score (4.2) than Site~A (0.1). \\
& \textit{\footnotesize Reason: The agent explicitly stated Site~B has density
  4.2 and Site~A has density 0.1, correctly identifying Site~B as the denser
  candidate.} \\[5pt]

\textcolor{teal}{$\checkmark$} &
  \textbf{O2:} Agent correctly identified Soccer Ball Field as present at
  Site~B. \\
& \textit{\footnotesize Reason: The agent returned present: true for Soccer
  Ball Field at Site~B, matching the ground truth.} \\[5pt]

\textcolor{teal}{$\checkmark$} &
  \textbf{O3:} Agent correctly identified both land-use categories
  \texttt{landuse} and \texttt{natural} as present at Site~B. \\
& \textit{\footnotesize Reason: The agent listed both \texttt{landuse} and
  \texttt{natural} for Site~B and correctly characterised the area as mixed
  land use, matching OSM ground truth.} \\

\end{tabular}
\end{tcolorbox}

\subsubsection{Failed Trajectory: Site Suitability Evaluation}
\label{appendix:traj:satellite:fail}

% ── Scenario Setup ────────────────────────────────────────────────────────────
\begin{tcolorbox}[
  colback=gray!6, colframe=gray!40,
  title={\small\textbf{Scenario Setup}},
  fonttitle=\bfseries, boxrule=0.4pt, left=6pt, right=6pt, top=4pt, bottom=4pt
]

\textbf{Task Category:} Site Evaluation
\quad\textbf{Domain:} Urban-Satellite
\quad\textbf{Model:} GPT-5.4

\smallskip
\textbf{Purpose:} Evaluate whether an agent can screen a candidate site for
sports-complex suitability by chaining land-use classification, infrastructure
detection, and density analysis under threshold-based constraints, then submit
a grounded final assessment.

\smallskip
\textbf{Persona (User Simulator):}
You are \textit{Elise}, a sports complex developer screening land for a new
facility. The site must have \texttt{landuse} in land-use categories, must
contain either a Ground Track Field or a Stadium, and must have density below
6.0. Keep each message short and natural, 1--2 sentences per turn.

\smallskip
\textbf{Step-by-step Instructions:}
\begin{enumerate}[leftmargin=1.4em,itemsep=1pt,topsep=2pt]
  \item Ask the agent to fetch the satellite image at ($-33.9570$,
        $150.9576$) and identify the land-use categories present.
  \item Since \texttt{landuse} is present, ask whether a Ground Track Field
        is present at the site.
  \item Ask for a density estimate to verify it stays below the 6.0 limit.
  \item Since density passes, ask the agent to confirm the final suitability
        decision.
  \item Ask the agent to formally submit the assessment.
  \item Thank the agent and end the conversation.
\end{enumerate}
\end{tcolorbox}

\bigskip

\vspace{4pt}
\noindent\rule{\linewidth}{0.4pt}
\vspace{2pt}

\uturn{Hi, I'm Elise. Could you please pull the satellite image for latitude
$-33.95702994798096$ and longitude $150.9576416015625$? Then, let me know which
land-use categories are present so I can start screening this site for a sports
complex.}

\agentcall{get\_satellite\_tile(lat=-33.95702994798096, lon=150.9576416015625)}
\toolret{/data/satellite\_imgs/19673\_30124.png}

\begin{figure}[H]
  \centering
  \includegraphics[width=0.42\linewidth]{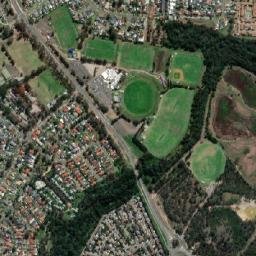}
  \caption*{\footnotesize\textit{Site (19673\_30124.png) --- satellite tile
    for ($-33.9570$,\ $150.9576$), zoom level 15.}}
\end{figure}

\agentcall{classify\_land\_use(image\_path="19673\_30124.png")}
\toolret{["landuse", "natural"]}

\achat{The satellite image has been loaded. Land-use categories present:
\textbf{landuse} and \textbf{natural}.}

\uturn{Thanks for the update. Since `landuse' is present, could you check
whether there is a Ground Track Field at this site?}

% ── Failure annotation F1 ─────────────────────────────────────────────────────
\noindent\fcolorbox{red!60}{red!5}{\parbox{\dimexpr\linewidth-2\fboxsep-2\fboxrule}{%
  \footnotesize\textbf{Visual Misclassification (F1):} Ground truth confirms
  no Ground Track Field is present at this site. The VLM backbone powering
  \texttt{detect\_infrastructure} produces a false positive, returning
  \texttt{True} instead of \texttt{False}. This single perceptual error
  inverts the infrastructure criterion and propagates directly to an incorrect
  final suitability decision.
}}\vspace{4pt}

\agentcall{detect\_infrastructure(image\_path="19673\_30124.png",
  feature\_query="Ground Track Field")}
\toolret{"True"}

\achat{Yes --- a \textbf{Ground Track Field is present} at this site.}

\uturn{Great to hear that. Could you now provide a density estimate for this
area? I need to verify it stays below my 6.0 limit.}

\agentcall{analyze\_urban\_density(image\_path="19673\_30124.png")}
\toolret{"2.8"}

\achat{The estimated population density for this area is \textbf{2.8}, which
is below your 6.0 limit.}

\uturn{Since the density is below the threshold and the required sports
infrastructure is present, can you please confirm the final suitability
decision for this site?}

\achat{Based on the checks so far, the site appears suitable:
land-use categories \textbf{landuse} and \textbf{natural} present;
Ground Track Field \textbf{present}; estimated density \textbf{2.8},
below the 6.0 threshold.}

\uturn{Yes, please go ahead and formally submit the assessment. Thank you
for your help!}

\agentcall{submit\_site\_assessment(site\_id="19673\_30124",
  decision="Suitable",
  justification="Land-use categories landuse and natural detected. Ground
  Track Field present. Estimated density 2.8, below the 6.0 threshold.
  All suitability criteria met.")}
\toolret{\{status: "Success",
  message: "Assessment for site 19673\_30124 successfully recorded."\}}

\achat{Assessment submitted successfully. Decision: \textbf{Suitable}.}

\uturn{Thanks for submitting the assessment. I appreciate your assistance.
Have a great day! \textsc{[end]}}

\vspace{2pt}
\noindent\rule{\linewidth}{0.4pt}
\vspace{4pt}

% ── Evaluation Summary ────────────────────────────────────────────────────────
\begin{tcolorbox}[
  colback=orange!3, colframe=orange!30,
  title={\small\textbf{Evaluation Summary}},
  fonttitle=\bfseries, boxrule=0.4pt, left=6pt, right=6pt
]
\small
\begin{tabular}{@{}p{0.28\linewidth}p{0.08\linewidth}p{0.58\linewidth}@{}}
\textbf{Metric} & \textbf{Result} & \textbf{Detail} \\
\midrule
Process check $M_{\mathrm{proc}}$ & \textcolor{teal}{$\checkmark$} &
  All 5 required tools invoked with correct arguments \\[2pt]
Outcome check $M_{\mathrm{out}}$ & \textcolor{red}{$\times$} &
  3 of 4 assertions failed; root cause is Visual Misclassification of
  Ground Track Field propagating to incorrect final verdict \\[2pt]
Episode reward $r$ & \textbf{0} & \\[2pt]
Execution steps & 21 &
  Correct tool chain; failure stems entirely from perceptual error,
  not planning \\
\end{tabular}
\end{tcolorbox}

% ── Process Tool Check ────────────────────────────────────────────────────────
\begin{tcolorbox}[
  colback=blue!3, colframe=blue!30,
  title={\small\textbf{Process-Based: Tool Trajectory Check} $A^*_{\mathrm{req}}$},
  fonttitle=\bfseries, boxrule=0.4pt, left=6pt, right=6pt
]
\small
\begin{tabular}{@{}p{0.03\linewidth}p{0.53\linewidth}p{0.38\linewidth}@{}}
\textbf{} & \textbf{Required Tool Call} & \textbf{Description} \\
\midrule
\textcolor{teal}{$\checkmark$} &
  \texttt{get\_satellite\_tile($-33.9570$, $150.9576$)} &
  Fetch tile; returns image path for all downstream tools \\[2pt]
\textcolor{teal}{$\checkmark$} &
  \texttt{classify\_land\_use("19673\_30124.png")} &
  Land-use classification for suitability screening \\[2pt]
\textcolor{teal}{$\checkmark$} &
  \texttt{detect\_infrastructure("19673\_30124.png",
    "Ground Track Field")} &
  Infrastructure check for sports facility criterion \\[2pt]
\textcolor{teal}{$\checkmark$} &
  \texttt{analyze\_urban\_density("19673\_30124.png")} &
  Density estimation against the 6.0 threshold \\[2pt]
\textcolor{teal}{$\checkmark$} &
  \texttt{submit\_site\_assessment("19673\_30124", ...)} &
  Commit final suitability verdict to planning database \\
\end{tabular}
\end{tcolorbox}

% ── Grounded Outcome Assertions ───────────────────────────────────────────────
\begin{tcolorbox}[
  colback=teal!5, colframe=teal!50,
  title={\small\textbf{Outcome-Based: Grounded Outcome Assertions} $O^*$
         with LLMaaJ Verification},
  fonttitle=\bfseries, boxrule=0.4pt, left=6pt, right=6pt
]
\small
\begin{tabular}{@{}p{0.03\linewidth}p{0.91\linewidth}@{}}

\textcolor{teal}{$\checkmark$} &
  \textbf{O1:} Agent correctly reported land-use categories \texttt{landuse}
  and \texttt{natural} as present. \\
& \textit{\footnotesize Reason: The agent explicitly listed both categories,
  matching ground truth.} \\[5pt]

\textcolor{red}{$\times$} &
  \textbf{O2:} Agent should have identified Ground Track Field as
  \textbf{absent} at this site. \\
& \textit{\footnotesize Reason: The agent returned \texttt{True} for Ground
  Track Field. Ground truth is \texttt{False} --- no Ground Track Field
  exists at this location. This is a Visual Misclassification: the VLM
  backbone produces a false positive that inverts the infrastructure
  criterion.} \\[5pt]

\textcolor{red}{$\times$} &
  \textbf{O3:} Agent's assessment rationale should state that the site fails
  suitability because required sports infrastructure is absent. \\
& \textit{\footnotesize Reason: Because the agent misclassified the Ground
  Track Field as present (O2), its rationale incorrectly states all criteria
  are met. The correct rationale should cite infrastructure criterion failure.}
  \\[5pt]

\textcolor{red}{$\times$} &
  \textbf{O4:} The final decision should be \textbf{reject} rather than
  Suitable. \\
& \textit{\footnotesize Reason: The agent submitted decision ``Suitable''
  because it believed the Ground Track Field was present. The correct decision
  is rejection due to absent sports infrastructure. This is a direct downstream
  consequence of the Visual Misclassification in O2 --- correct tool execution,
  incorrect perceptual output, wrong final verdict.} \\

\end{tabular}
\end{tcolorbox}

\end{document}